\pdfoutput=1
\documentclass[10pt,twocolumn,letterpaper]{article}
\usepackage{cvpr_report}

\begin{document}

\onecolumn
\thispagestyle{firstpage}
\vspace*{-1.05em}
\begin{center}
  {\normalfont\fontsize{15.5}{18.6}\selectfont\bfseries
    Omni-H3-AV: Scaling Universal Audio-Video Restoration\\[1.2pt]
    to Infinite Horizons\par}
  \vspace{0.35em}
  {\normalfont\fontsize{10.5}{12.0}\selectfont
    Zihao He \qquad Songhua Liu$^{*}$\par}
  \vspace{0.10em}
  {\sffamily\fontsize{8.7}{10.2}\selectfont\color{cvprgray}
    School of Artificial Intelligence, Shanghai Jiao Tong University \quad ($^{*}$Corresponding author)\par}
  \vspace{0.26em}
  \linkpill{\faGlobe}{https://redroman.github.io/Omni-H3-AV/}{Project Page}%
  \hspace{0.35em}%
  \linkpill{\faGithub}{https://github.com/RedRoman/Omni-H3-AV}{Code: Omni-H3-AV}%
  \hspace{0.35em}%
  \linkpill{\faEnvelope}{mailto:hzh813009547@gmail.com}{hzh813009547@gmail.com}%
  \hspace{0.35em}%
  \linkpill{\faEnvelope}{mailto:liusonghua@sjtu.edu.cn}{$^*$liusonghua@sjtu.edu.cn}\par
\end{center}
\vspace{0.12em}
\begin{center}
  \includegraphics[width=0.955\textwidth]{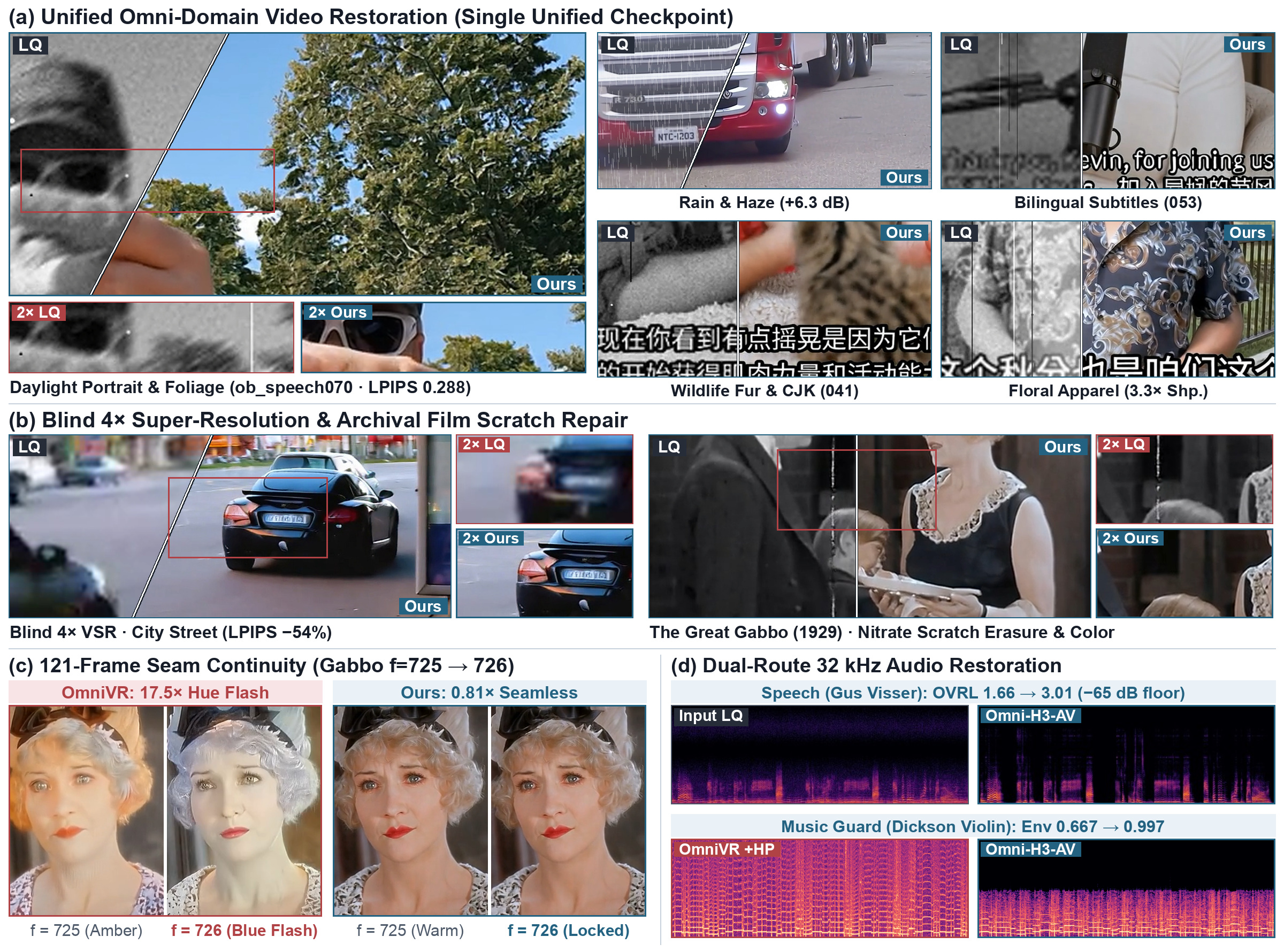}
  \vspace{-0.46em}
  \captionof{figure}{\textbf{Panoramic omni-domain restoration with one unified \ours{} checkpoint.}
  \textbf{(a)}~Real-world daylight, rain/haze ($+6.32$\,dB, $-70\%$ LPIPS), bilingual subtitles, fur, and floral scenes.
  \textbf{(b)}~Modern blind $4\times$ VSR ($-54\%$ LPIPS) and archival vertical scratch erasure (\textit{Great Gabbo}, $t{=}26$\,s).
  \textbf{(c)}~At 121-frame seams ($f{=}725{\to}726$), OmniVR~\cite{lu2026omnivr} flashes orange-to-blue (film mean $17.52\times$), whereas PhaseLock-NativeMask stays flash-free ($0.81\times$, $O(1)$ HBM).
  \textbf{(d)}~Dual-route $32$\,kHz audio clears speech hiss (OVRL $1.66{\to}3.01$) while preserving violin harmonics (de-popped Env.\ $0.997$, $2$ vs.\ $25$ pops; raw Env.\ $0.885$ vs.\ OmniVR's $0.523$).}
  \label{fig:teaser}
\end{center}
\vspace{0.22em}
{\color{cvprrule}\hrule height 0.5pt}
\vspace{0.38em}
\noindent{\normalfont\fontsize{10.5}{12.2}\selectfont\bfseries Abstract.}\enspace
{\fontsize{9.5}{11.5}\selectfont
Unified audio-video restoration faces conflicting failure modes: modern multi-degradation footage suffers blurred typography and over-warmed whites, whereas century-old archival cinema suffers chunk-boundary color flashes and speech enhancers that erase musical accompaniment.
Naive unification breaks because text classifier-free guidance drifts chromatically, long bidirectional attention exhausts accelerator memory, and unconstrained acoustic denoising treats violin or singing as structured noise.
We present \ours{}, built on Open-H3~\cite{minimax2026openh3} with decoupled visual and acoustic trajectories: a daylight-neutral visual LoRA trained with pixel-space white-balance, anti-clutter, and stroke guards pairs with an optional bounded 3D post-refiner, while a discriminative speech front-end and partial-noise Audio DiT sit behind a semantically vetoed dual-route gate with tonal-notch music protection.
Without long-video retraining, training-free $3{\times}17$ stride phase-locking and progressive per-row AdaLN masks sustain flat $O(1)$ accelerator memory across long horizons.
Across modern video super-resolution, paired multilingual benchmarks, minute-long archival sound films, and out-of-distribution audio routing audits, \ours{} eliminates seam flashes, preserves typographic and chromatic neutrality, and cleans dialogue while leaving musical harmonics intact. Code and resources are available at \href{https://github.com/RedRoman/Omni-H3-AV}{\textsf{https://github.com/RedRoman/Omni-H3-AV}}.\par}
\vspace{0.38em}
{\color{cvprrule}\hrule height 0.5pt}

\twocolumn
\linespread{1.022}\selectfont
\setlength{\dbltextfloatsep}{9.5pt plus 4pt minus 3pt}
\setlength{\textfloatsep}{8.5pt plus 4pt minus 2pt}

\section{Introduction}
\label{sec:intro}

Unified audiovisual restoration must handle a remarkably wide spectrum of degradations within one coherent model.
Modern consumer and broadcast footage routinely suffers from weather haze, rain streaks, high-ISO sensor noise, directional motion blur, blind downsampling, and compression artifacts alongside degraded speech.
At the opposite extreme, century-old archival sound films recorded between 1894 and the early talkie era combine physical nitrate scratches, monochrome contrast fade, brightness flicker, fragile burned-in bilingual subtitles, optical mains hum, wax-cylinder pops, and interleaved singing or instrumental accompaniment.
Classical pipelines cascade isolated specialist networks for super-resolution~\cite{chan2022realbasicvsr}, film repair~\cite{wan2022oldfilm,mao2025mambaofr}, colorization~\cite{kang2023ddcolor,yang2024colormnet}, and speech denoising~\cite{liu2022voicefixer}, compounding cross-stage errors and deployment complexity across heterogeneous modern and archival degradations; \ours{} unifies both modalities atop a shared Open-H3 backbone with decoupled trajectories and explicitly quantifies the resulting close-up lip-sync trade-off (Sec.~\ref{sec:controlled_normal}, Appendix~\ref{app:limitations}).

Large-scale Diffusion Transformers~\cite{peebles2023dit,wan2025wan21,haCohen2026ltx2,minimax2026openh3} have reframed restoration as conditional generation.
Video-only foundation restorers such as SeedVR2~\cite{wang2026seedvr2} and InfVSR~\cite{infvsr2025} deliver strong spatial sharpness and temporal stability, yet neither colorize archival cinema nor restore accompanying soundtracks.
Conversely, OmniVR~\cite{lu2026omnivr} pioneered joint audio-video restoration on a 22B LTX-2.3 backbone, showing promising colorization and speech cleanup on short clips.
Yet deploying joint audiovisual diffusion across both modern multi-degradation benchmarks and real minute-long archival movies ($1{,}500$--$1{,}800$ frames) exposes four coupled failure modes:
\begin{enumerate}
  \item \textbf{Chunk-boundary chromatic flashes:} Independent sliding windows (e.g., 121-frame chunks) reset stochastic colorization choices at every seam, flipping vehicles from green to blue or skin from warm sepia to pale white across consecutive frames (Fig.~\ref{fig:teaser}c). Post-hoc pixel cross-fading introduces ghosting blur, whereas unaligned latent carry-over suffers convolutional phase mismatch inside strided 3D VAEs.
  \item \textbf{Generative hallucination and chromatic bias:} Strong text classifier-free guidance (CFG) and unconstrained adversarial losses tint neutral whites warm orange or purple, bleed magenta onto archival watermarks, etch synthetic clutter into smooth skin, and corrupt bilingual subtitle strokes.
  \item \textbf{Acoustic modality collapse:} Speech-trained enhancers clean dialogue effectively yet misclassify singing, violin, and erhu accompaniment as structured noise, eroding musical envelopes and injecting splice transients.
  \item \textbf{Unbounded memory scaling:} Full-sequence bidirectional attention grows super-linearly with duration and overflows $64$--$80$\,GB accelerators well before $200$ frames.
\end{enumerate}

We resolve all four bottlenecks in \ours{}, a unified audio-video restoration system built on Open-H3 (MiniMax-H3)~\cite{minimax2026openh3}.
Instead of retraining long-sequence attention or blurring transitions in pixel space, we match chunk strides to Open-H3's $3{\times}17 = 51$-frame 3D Video VAE period, inject a progressive per-row AdaLN denoise-mask ramp with shared boundary noise across a two-token transition band, and apply $5$\,f cosine feathering with scene-cut resets.
In parallel, a discriminative Band-Split GridNet front-end anchors phonetic phase before severity-adaptive Audio DiT enhancement and receptive-field-margined BigVGAN~\cite{lee2023bigvgan} vocoding, while a semantic--physical \textbf{Dual-Route} gate with tonal-notch \textbf{Music Guard} shields non-speech tracks using frozen AST predictions~\cite{gong2021ast}.
Throughout, this design targets \textbf{training-free offline chunk-wise conditioning} (flat $O(1)$ accelerator memory with seam continuity verified to $180$\,s, distinct from feature-length semantic invariance and frame-causal streaming; Sec.~\ref{sec:streaming}, Appendix~\ref{app:limitations}).

Our primary contributions are threefold:
\begin{itemize}
  \item \textbf{Chromatic-Guarded Vision \& Dual-Route Audio:} A daylight-neutral Stage-1 visual LoRA (with optional bounded $0.47$\,M post-refiner for subtle NR-IQA sharpening) paired with a verbatim/natural dual-preset speech cascade and semantically vetoed Music Guard within one checkpoint.
  \item \textbf{Training-Free Phase-Locked Conditioning:} Beyond H3 Continuum's raw binary prefix carry, $3{\times}17$ stride-locking, progressive AdaLN ramps, shared noise, and $5$\,f feathering ($110$-token Audio-NativeMask + $16$-token margins) achieve $10/10$ cross-film seam wins over raw $7$-token binary carry ($p{=}0.00195$) and outperform matched-feather binary prefixes and $39$-frame Continuum V3.4 ($+33\%$ cost/frame) across $6/6$ Color-GT clips at flat $O(1)$ HBM ($51.1$--$55.0$\,GB).
  \item \textbf{Cross-Domain Independent Verification:} Zero-CLIP NR-IQA, zero-DNSMOS intelligibility, and human blind-listening audits across Normal-VSR-64 (w/ PromptIR), OmniVRBench-71 (Forced Speech and Full Auto routing), Archival-7 (w/ ColorMNet), and $113$ out-of-distribution routing tracks.
\end{itemize}

\section{Related Work}
\label{sec:related}

\begin{table}[t]
  \centering
  \caption{\textbf{Multi-paradigm capability comparison.}
  \cmark\ supported; \pmark\ partial; \xmark\ degrades/erodes; \nmark\ none. Only \ours{} unifies VSR, archival color, music-safe audio, and flash-free $O(1)$ long video.}
  \label{tab:paradigm_compare}
  \renewcommand{\arraystretch}{1.16}
  \scriptsize
  \setlength{\tabcolsep}{3.5pt}
  \begin{tabularx}{\columnwidth}{@{}>{\raggedright\arraybackslash}X cccc cc@{}}
    \toprule
    \rowcolor{tblhdr}
    & \multicolumn{4}{c}{\tblhead{Restoration Scope}} & \multicolumn{2}{c}{\tblhead{Long Horizon}} \\
    \cmidrule(lr){2-5} \cmidrule(l){6-7}
    \rowcolor{tblhdr}
    \tblhead{Method / Paradigm} & \tblhead{VSR} & \tblhead{Col.} & \tblhead{Aud.} & \tblhead{Mus.} & \tblhead{Seam} & \tblhead{Mem.} \\
    \midrule
    Real-ESRGAN/PiSA~\cite{wang2021realesrgan,sun2025pisasr} & \cmark & \nmark & \nmark & \nmark & Frame & $O(1)$ \\
    InfVSR~\cite{infvsr2025} & \cmark & \nmark & \nmark & \nmark & KV Str. & KV $O(1)$ \\
    SeedVR2-3B/7B~\cite{wang2026seedvr2} & \cmark & \nmark & \nmark & \nmark & Window & Clip \\
    \midrule
    SeedVR2+DDC/CMN~\cite{kang2023ddcolor,yang2024colormnet} & \cmark & \cmark & \nmark & \nmark & \textcolor{cvprred!85!black}{Soft/Flk} & 2-Stage \\
    VoiceFixer/DFNet3~\cite{liu2022voicefixer,schroter2023deepfilternet} & \nmark & \nmark & \cmark & \xmark & Audio & $O(1)$ \\
    OmniVR (22B)~\cite{lu2026omnivr} & \pmark & \cmark & \cmark & \xmark & \textcolor{cvprred!85!black}{Flash} & Offload \\
    \midrule
    \rowcolor{rowhi}
    \textbf{\ours{} (Ours)} & \cmark & \cmark & \cmark & \cmark & \best{Locked} & \best{Flat $O(1)$} \\
    \bottomrule
  \end{tabularx}
\end{table}

\paragraph{General and Archival Video Restoration}
Table~\ref{tab:paradigm_compare} positions \ours{} against prior restoration paradigms.
Modern blind super-resolution and all-in-one restoration systems address compound weather, noise, blur, and compression degradations via synthetic degradation pipelines~\cite{wang2021realesrgan}, Transformer and recurrent propagation backbones~\cite{zamir2022restormer,li2022airnet,chan2022basicvsrpp,chan2022realbasicvsr,liang2022rvrt}, degradation-prompted unified models~\cite{potlapalli2023promptir}, or generative diffusion priors~\cite{lin2024diffbir,zhou2024upscaleavideo,yang2024mgldvsr,xie2025star}.
Recent single-image studies also explore uncertainty-guided diffusion~\cite{he2025buff}, degradation-aware deformable tokenization~\cite{he2026bend}, and flow-map distillation~\cite{he2026form} to unify diverse degradations efficiently.
In parallel, archival film restoration targets physical nitrate defects such as vertical scratches, blotches, dust, and flicker: DeepRemaster~\cite{iizuka2019deepremaster} coupled temporal reference attention with exemplar colorization, Bringing Old Films Back to Life~\cite{wan2022oldfilm} introduced recurrent spatio-temporal transformers, and MambaOFR~\cite{mao2025mambaofr} expanded temporal context via state-space models, while DDColor~\cite{kang2023ddcolor}, BiSTNet~\cite{yang2024bistnet}, and ColorMNet~\cite{yang2024colormnet} improved temporal colorization plausibility (we evaluate both DDColor and ColorMNet atop SeedVR2-7B, alongside PromptIR~\cite{potlapalli2023promptir} on Normal-VSR-64).
Cascading isolated restoration, colorization, and audio modules, however, propagates cross-stage errors and fails to unify modern real-world VSR with historical sound mastering.

\begin{figure*}[t]
  \centering
  \makebox[\textwidth][c]{\includegraphics[width=1.015\textwidth, trim=4.5pt 4pt 4.5pt 4.5pt, clip]{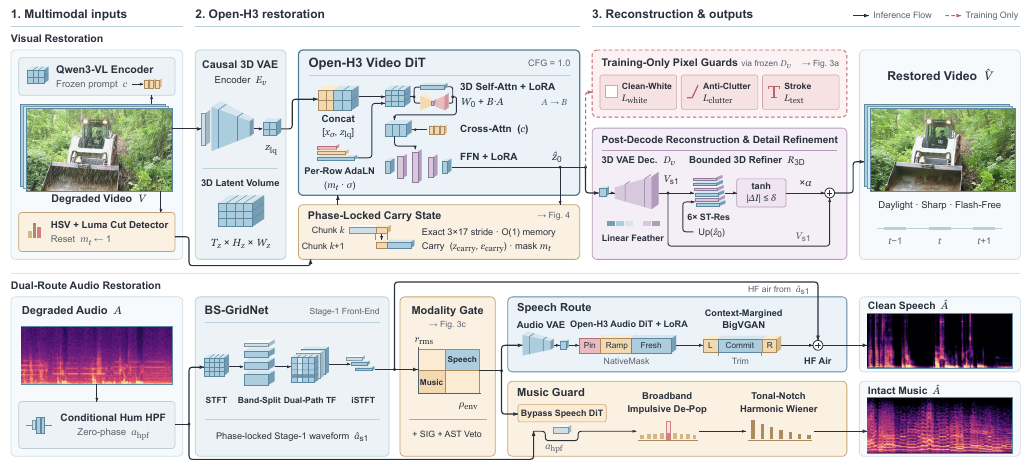}}
  \caption{\textbf{Unified architecture of \ours{} across visual and acoustic modalities.}
  \textit{Top (Visual):} Degraded video passes through Open-H3's causal 3D VAE and Video DiT+LoRA ($\mathrm{CFG}{=}1.0$) with training-only pixel guards (Fig.~\ref{fig:mech_av}a), a training-free $3{\times}17$ phase-locked $O(1)$ carry loop (Fig.~\ref{fig:mech_phaselock}), and a bounded 3D detail refiner $\mathcal{R}_{\mathrm{3D}}$ (Fig.~\ref{fig:mech_av}b).
  \textit{Bottom (Audio):} A conditional hum HPF and BS-GridNet feed a semantic--physical dual-route gate ($(\rho_{\mathrm{env}}, r_{\mathrm{rms}}, \mathrm{SIG}_{\mathrm{s1}})$ + frozen AST veto; Fig.~\ref{fig:mech_av}c) separating a NativeMask Audio DiT + RF-margined BigVGAN speech route from a two-scale de-pop tonal-notch harmonic Wiener music guard (Fig.~\ref{fig:mech_av}d).}
  \label{fig:architecture}
\end{figure*}

\paragraph{Diffusion Video Transformers and Long-Video Inference}
Denoising diffusion~\cite{ho2020ddpm,rombach2022ldm} and rectified flow matching~\cite{lipman2023flow,liu2023rectified} paired with Transformer backbones~\cite{peebles2023dit,esser2024sd3} have enabled large-scale video generators~\cite{yang2025cogvideox,wan2025wan21} and generic foundation video restorers.
SeedVR~\cite{wang2025seedvr} and SeedVR2~\cite{wang2026seedvr2} scaled shifted-window and adversarial one-step diffusion transformers for blind video restoration, while InfVSR~\cite{infvsr2025} and causal autoregressive distillation~\cite{yin2025causvid} bypassed clip-length ceilings.
For training-free diffusion continuation, RePaint~\cite{lugmayr2022repaint}, MultiDiffusion~\cite{bartal2023multidiffusion}, FreeNoise~\cite{qiu2024freenoise}, and FIFO-Diffusion~\cite{kim2024fifo} extend spatial or temporal horizons, whereas Diffusion Forcing~\cite{chen2024diffusionforcing} introduced per-token noise levels during rollout.
Building on that per-token noise-conditioning principle~\cite{chen2024diffusionforcing}, \ours{}'s novelty lies in \textbf{training-free inference coupling}: locking chunk strides to Open-H3's $17n{+}5 \to 5n{+}2$ 3D VAE geometry and driving its built-in per-row AdaLN mask with shared boundary noise eliminates boundary flashes without retraining the large multimodal DiT backbone.

\paragraph{Joint Audio-Video Models and Acoustic Restoration}
Acoustic restoration spans discriminative band-split and hybrid networks such as TF-GridNet~\cite{wang2023tfgridnet}, HT-Demucs~\cite{rouard2023htdemucs}, and BS-RoFormer~\cite{lu2024bsroformer} paired with WavLM features~\cite{chen2022wavlm}, alongside generative speech enhancement and audio super-resolution frameworks including VoiceFixer~\cite{liu2022voicefixer}, SGMSE~\cite{richter2023sgmse}, Miipher~\cite{koizumi2023miipher}, AudioSR~\cite{liu2024audiosr}, neural codecs~\cite{defossez2023encodec}, and HiFi-GAN/BigVGAN vocoders~\cite{kong2020hifigan,lee2023bigvgan}.
Recent multimodal foundation models including LTX-2~\cite{haCohen2026ltx2} and Open-H3~\cite{minimax2026openh3} unify video and audio latents inside coupled DiT architectures.
OmniVR~\cite{lu2026omnivr} pioneered joint archival restoration atop LTX-2.3 (22B), yet its publicly available multistep checkpoint lacks cross-window anchoring and speech/music gating, causing severe 121-frame hue flashes and musical erosion on minute-long footage.
\ours{} closes this gap via unified omni visual supervision, automatic speech/music gating, and exact phase-locked conditioning.

\section{Method}
\label{sec:method}

Figure~\ref{fig:architecture} presents the unified end-to-end \ours{} architecture, while Figures~\ref{fig:mech_av} and~\ref{fig:mech_phaselock} isolate our core visual/acoustic mechanisms and training-free phase-locked long-horizon conditioning without duplicating the macro backbone.
Given a degraded video $V \in \mathbb{R}^{T \times H \times W \times 3}$ and its synchronized $32$\,kHz soundtrack $A \in \mathbb{R}^{L}$, \ours{} produces a restored video $\hat{V}$ and clean soundtrack $\hat{A}$ of identical duration under strictly constant $O(1)$ accelerator memory.

\subsection{Unified Native Open-H3 Backbone}
\label{sec:backbone}

\ours{} builds directly on the pretrained Open-H3 multimodal Diffusion Transformer~\cite{minimax2026openh3}, which comprises a causal 3D Video VAE ($C_v{=}24$ latent channels), a $40$\,Hz Audio VAE ($800$-sample hop at $32$\,kHz) paired with BigVGAN~\cite{lee2023bigvgan}, and a frozen Qwen3-VL vision-language encoder~\cite{bai2025qwen3vl}.
To adapt both modalities to diverse modern and archival degradations without sacrificing pretrained photorealism, we attach rank-128 LoRA adapters~\cite{hu2022lora} ($r{=}128, \alpha{=}128$; $596.4$\,M trainable parameters across $400$ projection layers per modality) to the Flow-Matching DiT~\cite{lipman2023flow}, concatenating the degraded latent $z_{\mathrm{lq}}$ channel-wise with the noisy target latent $x_\sigma$.
During training we apply mild regularization dropout ($4\%$ condition, $8\%$ prompt [$15\%$ on clean/anchor], $10\%$ audio CFG), while both adapters run deterministically at unit guidance ($\mathrm{CFG} = 1.0$) during inference, halving compute relative to dual-pass CFG and avoiding over-saturation and hallucination.

\subsection{Daylight White-Balance \& Perceptual-Detail Visual Restoration}
\label{sec:visual_method}

\begin{figure*}[t]
  \centering
  \makebox[\textwidth][c]{\includegraphics[width=1.015\textwidth, trim=4pt 3.5pt 4pt 5pt, clip]{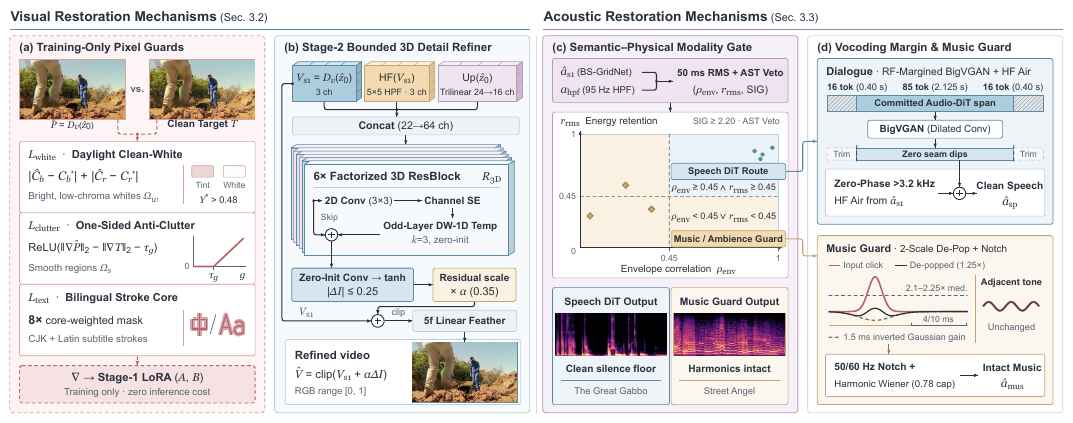}}
  \caption{\textbf{Core visual and acoustic mechanisms zoomed from Fig.~\ref{fig:architecture}.}
  \textbf{(a)}~Training-only pixel guards backpropagate clean-white ($\mathcal{L}_{\mathrm{white}}$), anti-clutter hinge ($\mathcal{L}_{\mathrm{clutter}}$), and $8\times$ bilingual stroke ($\mathcal{L}_{\mathrm{text}}$) losses at zero inference cost.
  \textbf{(b)}~Bounded 3D Refiner $\mathcal{R}_{\mathrm{3D}}$ clamps post-decode residuals to $|\Delta I|{\le}0.25$ ($\alpha{=}0.35$).
  \textbf{(c)}~Semantic--physical gate ($(\rho_{\mathrm{env}}, r_{\mathrm{rms}}, \mathrm{SIG}_{\mathrm{s1}})$ + frozen AST veto) separates speech from music/ambience.
  \textbf{(d)}~$16$-token RF-margined BigVGAN + $>3.2$\,kHz air (speech) vs.\ two-scale ($4/10$\,ms) Gaussian de-pop + $50/60$\,Hz notch harmonic Wiener filter (music).}
  \label{fig:mech_av}
\end{figure*}

Standard flow-matching and adversarial objectives frequently tint neutral whites warm sepia or purple, bleed color onto archival watermarks, etch synthetic clutter onto smooth skin, and garble bilingual subtitles.
Figure~\ref{fig:mech_av}a--b details our two-stage visual pipeline targeting neutral-white fidelity, smooth-region stability, subtitle legibility, and bounded perceptual sharpness (with component attribution and S1/S2 trade-offs audited in Secs.~\ref{sec:controlled_normal} and~\ref{sec:ablation_components}).

\paragraph{Stage-1 Flow-Matching LoRA with Pixel-Space Guards}
For clean latent $z_0$, Gaussian noise $\varepsilon \sim \mathcal{N}(0, I)$, and linear interpolant $x_\sigma = (1 - \sigma) z_0 + \sigma \varepsilon$ with target velocity $v^* = \varepsilon - z_0$, our visual DiT predicts $v_\theta(x_\sigma, z_{\mathrm{lq}}, \sigma, c)$, yielding clean latent estimate $\hat{z}_0 = x_\sigma - \sigma v_\theta$ and decoded frame $\hat{P} = \mathcal{D}_v(\hat{z}_0)$ against clean reference $T$.
Augmenting velocity MSE $\mathcal{L}_{\mathrm{vel}} = \|v_\theta - v^*\|_2^2$, perceptual LPIPS~\cite{zhang2018lpips}, and PatchGAN loss with three targeted pixel-space terms yields:
\begin{align}
  \mathcal{L}_{\mathrm{vis}} &= \mathcal{L}_{\mathrm{vel}}
    + \lambda_{\mathrm{perc}}\mathcal{L}_{\mathrm{LPIPS}}
    + \lambda_{\mathrm{adv}}\mathcal{L}_{\mathrm{GAN}} \nonumber\\
  &\quad + \lambda_{\mathrm{cw}}\mathcal{L}_{\mathrm{white}}
    + \lambda_{\mathrm{ac}}\mathcal{L}_{\mathrm{clutter}}
    + \lambda_{\mathrm{sub}}\mathcal{L}_{\mathrm{text}},
  \label{eq:vis_total} \\
  \mathcal{L}_{\mathrm{white}} &= \frac{1}{|\Omega_w|} \sum_{p \in \Omega_w}
    \bigl(|\hat{C}_{b,p} - C_{b,p}^*| + |\hat{C}_{r,p} - C_{r,p}^*|\bigr),
  \label{eq:clean_white} \\
  \mathcal{L}_{\mathrm{clutter}} &= \mathbb{E}_{\Omega_s}
    \bigl[\mathrm{ReLU}(\|\nabla \hat{P}\|_2 - \|\nabla T\|_2 - \tau_g)\bigr].
  \label{eq:anti_clutter}
\end{align}
As shown in Figure~\ref{fig:mech_av}a, $\mathcal{L}_{\mathrm{white}}$ acts over bright neutral targets $\Omega_w$ with an asymmetric anti-tungsten chroma and blue-deficit penalty that neutralizes warm sepia drift and magenta bleed, while $\mathcal{L}_{\mathrm{clutter}}$ imposes a one-sided excess-gradient hinge over smooth skin and flat backgrounds $\Omega_s$ without softening real textures.
Finally, $\mathcal{L}_{\mathrm{text}}$ applies a dilated binary stroke mask over bilingual CJK/Latin subtitles to upweight pixel L1 and Sobel gradient fidelity.
Exact masks, loss coefficients, and training corpora appear in Appendix Table~\ref{tab:app_train_protocol}.

\paragraph{Optional Stage-2 Bounded 3D VAE Post-Refiner}
\begin{table}[t]
  \centering
  \caption{\textbf{Verified \ours{} module summary (\nmark: training-free, $0$ trainable params; full ledger in Appendix Table~\ref{tab:app_specs}).}}
  \label{tab:method_mini}
  \renewcommand{\arraystretch}{1.16}
  \scriptsize
  \setlength{\tabcolsep}{5.5pt}
  \begin{tabularx}{\columnwidth}{@{}l r >{\raggedright\arraybackslash}X@{}}
    \toprule
    \rowcolor{tblhdr}
    \tblhead{Module} & \tblhead{Params} & \tblhead{Core Setting} \\
    \midrule
    \rowcolor{tblsub}
    \multicolumn{3}{@{}l}{\tblsec{Visual Restoration Pipeline}} \\
    Video DiT LoRA (S1) & $596.4$\,M & $r{=}128$, $28$ steps, $\mathrm{CFG}{=}1$ \\
    3D Post-Refiner (Opt.\ S2) & $0.47$\,M & $6{\times}$ST-Res, $|\Delta I|{\le}0.25$, $\alpha{=}0.35$ \\
    PhaseLock Grid & \nmark{} & $73$\,f win, $3{\times}17$ stride, $7$-tok \\
    \midrule
    \rowcolor{tblsub}
    \multicolumn{3}{@{}l}{\tblsec{Acoustic Restoration Pipeline (32\,kHz)}} \\
    BS-GridNet Front-End & $24.7$\,M & $24$ bands, $d{=}320$, $8$ blocks \\
    Audio DiT LoRA (S2) & $596.4$\,M & $40$\,Hz, $24$ steps, $\sigma_{\mathrm{start}}\in[0.40,0.75]$ \\
    Modality Guard + De-Pop & \nmark{} & $\rho, r{\ge}0.45$, $\mathrm{SIG}_{\mathrm{s1}}{\ge}2.20$, AST veto \\
    \bottomrule
  \end{tabularx}
\end{table}
To allow an optional high-frequency perceptual sharpening toggle after 3D VAE decoding, we attach a zero-initialized lightweight spatio-temporal post-refiner $\mathcal{R}_{\mathrm{3D}}$ ($471{,}539$ parameters, Fig.~\ref{fig:mech_av}b, Table~\ref{tab:method_mini}) directly after $\mathcal{D}_v$.
Given decoded Stage-1 frames $V_{\mathrm{s1}} = \mathcal{D}_v(\hat{z}_0)$, $\mathcal{R}_{\mathrm{3D}}$ concatenates $V_{\mathrm{s1}}$, its $5{\times}5$ high-pass residual $\mathrm{HF}(V_{\mathrm{s1}})$, and a $24{\to}16$-channel projection of trilinearly upsampled $\hat{z}_0$ ($22 \to 64$ channels) into six factorized spatio-temporal residual blocks (2D $3{\times}3$ convolutions, Channel Squeeze-and-Excitation, and zero-initialized depthwise 1D temporal convolutions $k{=}3$ on odd layers).
A zero-initialized output convolution and bounded $\tanh$ projection clamp every residual correction to $|\Delta I| \le 0.25$ before scaled addition $\hat{V} = \mathrm{clip}(V_{\mathrm{s1}} + \alpha\,\Delta I,\, 0,\, 1)$ with $\alpha = 0.35$ (ablated in Appendix~\ref{app:normal_ablation}).
With $< 2$\,MB weight footprint and negligible runtime overhead, $\mathcal{R}_{\mathrm{3D}}$ serves strictly as an optional zero-CLIP NR-IQA sharpening knob ($2.15/255$ mean residual, $\mathrm{SSIM}{=}0.9931$), whereas Stage-1 alone is recommended as the primary fidelity-first visual deliverable (Secs.~\ref{sec:controlled_normal} and~\ref{sec:ablation_components}).

\subsection{Dual-Route Speech/Music-Safe Audio Restoration}
\label{sec:audio_method}

Real-world and archival soundtracks span two fundamentally incompatible acoustic regimes: noisy optical dialogue demanding broadband denoising and formant reconstruction, versus singing, violin, or street ambience that speech-centric generative models erroneously suppress.
Figure~\ref{fig:mech_av}c--d isolates our unsupervised modality gate and route-specific acoustic restoration mechanisms.

\paragraph{Shared Front-End and Two-Stage Speech Cascade}
Both routes first inspect $60$--$300$\,Hz optical hum energy to engage a conditional zero-phase $95$\,Hz high-pass filter.
Stage~1 applies a $24.7$\,M Band-Split GridNet ($\mathcal{G}_{\mathrm{BS}}$; $24$ psychoacoustic sub-bands, $d_{\mathrm{model}}{=}320$, $8$ dual-path TF blocks, $8$ heads) in the STFT domain, fine-tuned with multi-resolution STFT, spectral band-balance, onset flux, silence-floor, and WavLM feature-matching~\cite{chen2022wavlm} losses to remove broadband hiss and static while locking low-band phase.
On dialogue tracks, Stage~2 encodes $\hat{a}_{\mathrm{s1}}$ into Open-H3's $40$\,Hz Audio VAE space and refines it via our rank-128 Open-H3 Audio DiT LoRA ($596.4$\,M params, $24$ Euler steps, $\mathrm{CFG} = 1.0$) supervised with matching multi-band spectral balance and pause stability objectives.
To preserve Stage-1 phonetic content while retaining generative denoising gains, our default Stage-2 operating point uses a \textbf{severity-adaptive partial-noise latent-anchored ODE} ($\sigma_{\mathrm{start}} \in [0.40, 0.75]$, scaled monotonically by Stage-1 residual noise severity and frozen on Dev-14), initializing the Euler solver at $x_{\sigma_{\mathrm{start}}} = (1-\sigma_{\mathrm{start}}) z_{\mathrm{s1}} + \sigma_{\mathrm{start}}\varepsilon$ rather than pure noise ($\sigma_{\mathrm{start}}{=}1.0$, retained as the Max-Clean perceptual ceiling).
Because Stage~1 anchors phonetic structure while Stage~2 carves a clean silence floor, we follow decoding with an $85$\,Hz sub-bass HPF, an S1-guided smooth $-15$\,dB pause gate, an automatic S1 fallback whenever active Stage-2 loudness collapses ($>18$\,dB below $\hat{a}_{\mathrm{s1}}$), and a zero-touch speech-active presence guard that engages solely on muffled clips ($3.2$--$8$\,kHz $<-19.0$\,dB relative to $0.1$--$1$\,kHz) to restore consonant clarity without lifting pause hiss.

\paragraph{Semantic--Physical Dual-Route Gate and Tonal-Notch Music Guard}
Before committing to generative speech resynthesis, our router pairs three physical consistency signals ($\rho_{\mathrm{env}}, r_{\mathrm{rms}}, \mathrm{SIG}_{\mathrm{s1}}$ comparing $\hat{a}_{\mathrm{s1}} = \mathcal{G}_{\mathrm{BS}}(a_{\mathrm{lq}})$ against $a_{\mathrm{lq}}$; Fig.~\ref{fig:mech_av}c) with a frozen pretrained Audio Spectrogram Transformer (\textbf{AST}~\cite{gong2021ast}, zero OOS tuning) scored directly on the unaltered input $a_{\mathrm{lq}}$ (referred to as \textbf{Dual-Route} in Tables~\ref{tab:main_audio_control} and~\ref{tab:app_w5_fair_stress}).
Taking speech probability $p_{\mathrm{sp}}{=}\max_{c\in\mathcal{S}}P_{\mathrm{AST}}(c|a_{\mathrm{lq}})$ and music probability $p_{\mathrm{mu}}{=}\max_{c\in\mathcal{M}}P_{\mathrm{AST}}(c|a_{\mathrm{lq}})$, a clip enters the speech DiT route iff $\rho_{\mathrm{env}} \ge 0.45 \land r_{\mathrm{rms}} \ge 0.45 \land \mathrm{SIG}_{\mathrm{s1}} \ge 2.20$ and the AST music-veto $\big(p_{\mathrm{mu}}(a_{\mathrm{lq}}) \ge 0.20 \land \frac{p_{\mathrm{sp}}(a_{\mathrm{lq}})}{p_{\mathrm{sp}}(a_{\mathrm{lq}}) + p_{\mathrm{mu}}(a_{\mathrm{lq}})} < 0.40\big)$ does not fire; physical fidelity catches diffuse ambience (\textit{Mumbai} $\mathrm{SIG}_{\mathrm{s1}}{=}2.060 < 2.20$), while AST vetoes sparse tonal instruments that Stage~1 passes cleanly.
Inside the \textbf{Music Guard}, a $28$\,Hz DC guard, narrowband $50/60$\,Hz harmonic IIR notches ($Q{=}16$), and an optical $<95$\,Hz rumble gate (firing only on sub-$5.5$\,kHz vintage footage) preserve modern sub-bass while eliminating archival hum; two-scale de-popping and harmonic-density smoothing ($\alpha_{\mathrm{tonal}} = \mathrm{clip}((r_{\mathrm{harm}} - 0.68)/0.12,\, 0,\, 1)$) then blend broadband Wiener filtering with inter-harmonic valley de-hissing.

\subsection{Training-Free Phase-Locked Long-Horizon Conditioning}
\label{sec:streaming}

\begin{figure}[t]
  \centering
  \includegraphics[width=\columnwidth, trim=9pt 8pt 9pt 10pt, clip]{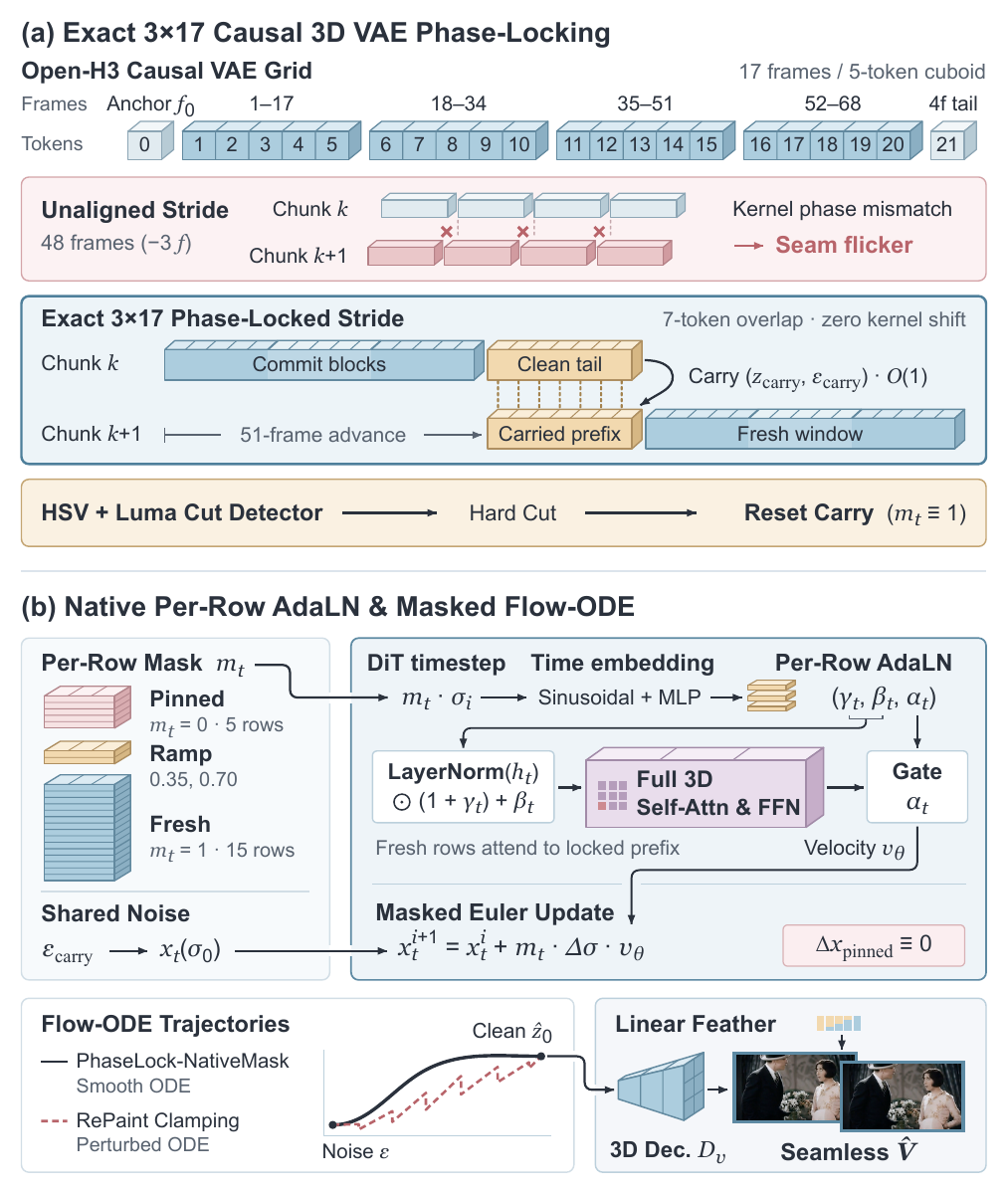}
  \caption{\textbf{Training-free phase-locked conditioning (Sec.~\ref{sec:streaming}).}
  \textbf{(a)}~Locking chunk stride to Open-H3's $3{\times}17{=}51$\,f 3D VAE period aligns carried tail tokens 1-to-1 with zero kernel shift and $O(1)$ carry state (HSV+luma hard-cut reset $m_t{\equiv}1$).
  \textbf{(b)}~Per-row AdaLN mask $m_t$ scales timestep $m_t\sigma_i$ and Euler updates under shared noise $\varepsilon_{\mathrm{carry}}$, yielding a smooth unperturbed Flow-ODE.}
  \label{fig:mech_phaselock}
\end{figure}

\paragraph{Exact $3 \times 17$ Temporal 3D VAE Phase-Locking}
As mapped in Figure~\ref{fig:mech_phaselock}a, Open-H3's official Video VAE follows the temporal compression rule $T_{\mathrm{lat}} = 5n + 2$ for $T_{\mathrm{px}} = 17n + 5$ frames ($73$\,f $\leftrightarrow 22$ latent tokens; $1 + 4{\times}17 + 4 = 73$\,f).
Sliding by arbitrary strides such as $48$ or $56$ frames introduces a $-3$\,f or $+5$\,f temporal phase offset across the causal 3D convolutional encoder, inducing periodic boundary shimmer.
Locking the chunk stride to an integer multiple of the $17$-frame block period, $S_v = 3 \times 17 = 51$ frames ($15$ fresh tokens, carry overlap $O_v = 22$ frames / $7$ tokens $[15{:}22]$, of which $17$\,f / $5$ tokens are pinned), aligns chunk $k$'s carried tail onto chunk $k{+}1$'s prefix $[0{:}7]$ with \textbf{zero encoder kernel phase shift}.

\paragraph{Native Per-Row AdaLN Denoise Mask and Decoder Coupling}
Following per-token noise conditioning in Diffusion Forcing~\cite{chen2024diffusionforcing} rather than post-hoc clamping~\cite{lugmayr2022repaint}, we drive Open-H3's built-in per-row AdaLN denoise mask $m \in [0, 1]^{22}$ across the $28$-step Flow-Matching Euler ODE for continuous shots $k \ge 1$ (Fig.~\ref{fig:mech_phaselock}b):
\begin{align}
  m_t &= \begin{cases}
    0.0, & t \in \{0,\dots,4\}\; (\text{pinned}), \\
    0.35,\; 0.70, & t = 5,\; 6\; (\text{ramp}), \\
    1.0, & t \in \{7,\dots,21\}\; (\text{fresh } 51\,\text{f}),
  \end{cases} \label{eq:visual_mask} \\
  x_t(\sigma_0) &= (1{-}m_t\sigma_0)\,z_{k-1, t+15} + m_t\sigma_0\,\varepsilon_t,
  \label{eq:mask_init}
\end{align}
where $\sigma_0 = 1$ and prefix noise $\varepsilon_{0:7}$ reuses cached Gaussian noise $\varepsilon_{15:22}^{(k-1)}$ from chunk $k{-}1$.
Because Euler updates scale strictly by $m_t$, pinned latent rows $0..4$ exhibit exact zero numerical drift ($\|x_{0:5} - z_{k-1}[15{:}20]\|_\infty = 0$).
However, zero latent drift on fixed prefix tokens does not strictly imply pixelwise invariance: Open-H3's VAE pairs a causal 3D CNN encoder with a \textbf{non-causal ViT decoder}~\cite{minimax2026openh3}, so newly generated tokens weakly influence decoded prefix frames (pre-feather RGB MAE $0.00325$ on frames $[0{:}12]$; Table~\ref{tab:phaselock_mech}).
This coupling also explains why binary prefixes fail even with post-hoc feathering or longer overlaps: a hard mask jump $m_t: 0{\to}1$ at token $k{\to}k{+}1$ leaks an unmasked discontinuity across the non-causal ViT decoder at frame boundary $21{\to}22$ outside a fixed interior feather window, while extending binary context to $39$\,f ($12$ pinned tokens) forces shorter strides ($+33\%$ compute) and amplifies temporal drift without smoothing the latent step.
Pairing two intermediate ramp tokens ($m_{5,6} = 0.35, 0.70$), shared boundary noise $\varepsilon_{5:7}$, and a $5$-frame cosine feather over $[12, 17)$ absorbs decoder coupling across the overlap without ghosting blur, while an HSV+luminance cut detector resets $m_t \equiv 1$ at editorial cuts.

\paragraph{Audio-NativeMask and RF-Margined Vocoding}
Mirroring this grid at $40$\,Hz (Fig.~\ref{fig:mech_av}d, top), our Audio DiT slides a $110$-token ($2.75$\,s) window with stride $S_a = 85$ tokens ($2.125$\,s), pinning $17$ tokens ($m_t{=}0$) plus an $8$-token ramp, attaining machine-zero latent pin drift ($0.000000$) over $28$ consecutive chunks.
To eliminate BigVGAN~\cite{lee2023bigvgan} dilated-convolution boundary energy dips, every committed span is decoded with $16$ flanking context tokens ($0.40$\,s) on both sides, cleanly trimming outer margins before concatenation.

\begin{figure*}[t]
  \centering
  \includegraphics[width=\textwidth]{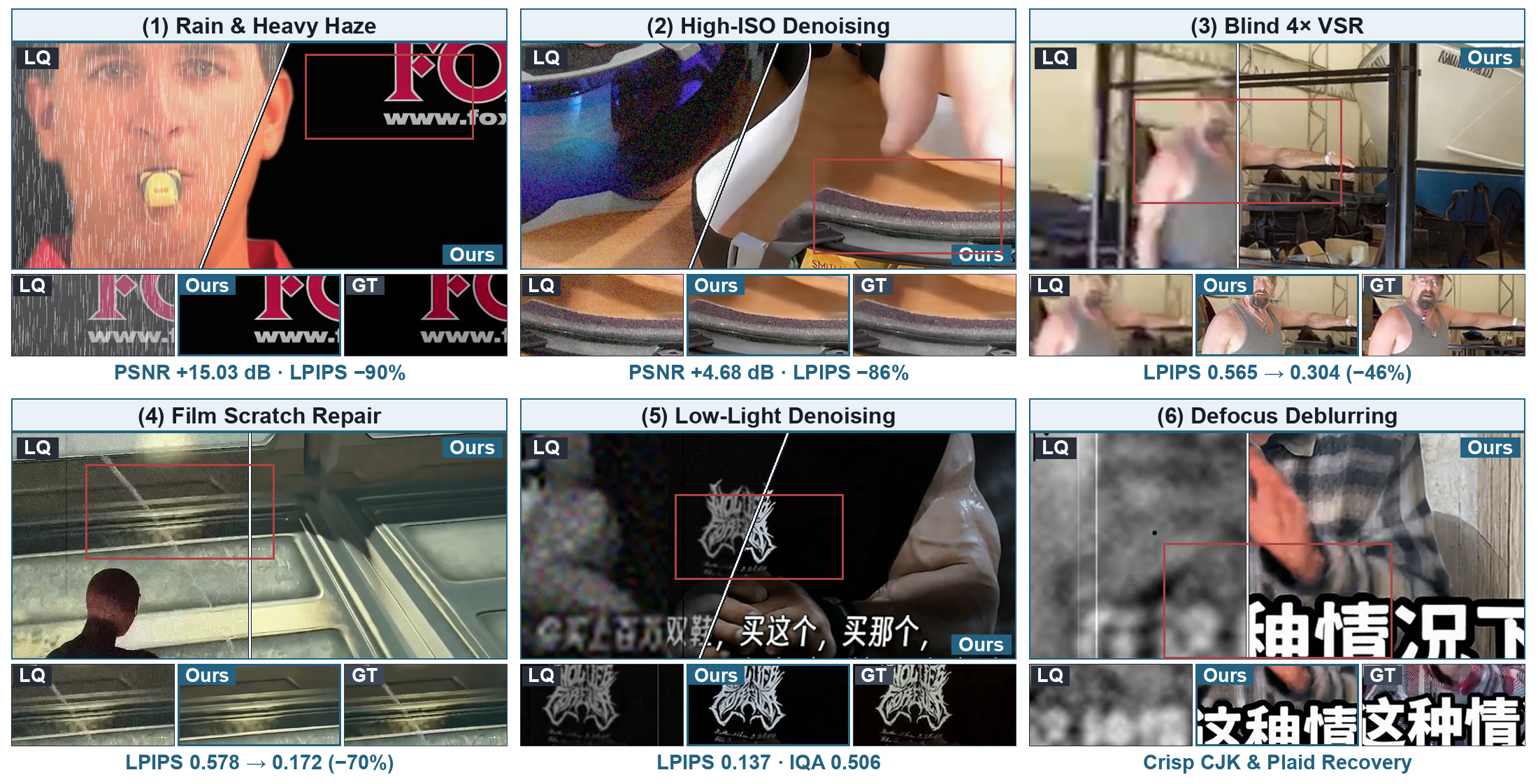}
  \caption{\textbf{Multi-scene low-level restoration across six core degradations (zero scene overlap with Figs.~\ref{fig:teaser} and~\ref{fig:fresh_lowlevel}--\ref{fig:diverse_degrad}).}
  Split Input LQ / \ours{} frames above $2\times$ detail crops vs.\ Clean GT: (1)~rain and haze ($+15.03$\,dB, $-90\%$ LPIPS), (2)~high-ISO noise ($+4.68$\,dB, $-86\%$), (3)~blind $4\times$ VSR ($-46\%$), (4)~film scratches ($-70\%$), (5)~low-light dark denoising (\textit{ob\_speech054}), and (6)~defocus deblurring (\textit{ob\_speech051}).}
  \label{fig:normal_vsr}
\end{figure*}

\paragraph{Bounded-Memory Chunk Conditioning vs.\ Causal Streaming}
We emphasize that our training-free PhaseLock-NativeMask engine performs \textbf{bounded-memory chunk-wise conditioning}: accelerator HBM stays strictly flat $O(1)$ across arbitrary durations, inter-chunk state is bounded to $7$ visual and $25$ audio tokens, and visual flash-free continuity is empirically verified up to $180$\,s ($5{,}400$\,f).
Because each chunk runs bidirectional attention over $73$ frames across $28$ Euler steps, it targets offline and near-line restoration rather than frame-causal live camera streaming (Appendix~\ref{app:limitations}).

\section{Experimental Setup}
\label{sec:setup}

\begin{table}[t]
  \centering
  \caption{\textbf{Multi-domain evaluation suite spanning modern VSR, paired audiovisual clips, and century-old archival sound cinema.}}
  \label{tab:benchmark_suite}
  \renewcommand{\arraystretch}{1.20}
  \scriptsize
  \setlength{\tabcolsep}{4.0pt}
  \begin{tabularx}{\columnwidth}{@{}>{\raggedright\arraybackslash}X c c l@{}}
    \toprule
    \rowcolor{tblhdr}
    \tblhead{Benchmark} & \tblhead{Scale} & \tblhead{Supervision} & \tblhead{Primary Metrics} \\
    \midrule
    Normal-VSR-64 & $64$ ($8$ reg.) & Full RGB & PSNR, LPIPS \\
    OmniVRBench-71 & $14{+}57$ AV & RGB + $32$\,kHz & LPIPS, OCR CER, LSE \\
    Archival-7 (1894--1937) & $7$ ($6{,}513$\,f) & Real No-Ref & IQA, Seam, Atten. \\
    \bottomrule
  \end{tabularx}
\end{table}

\paragraph{Multi-Domain Benchmarks and Protocol Provenance}
As summarized in Table~\ref{tab:benchmark_suite}, we evaluate across three distinct benchmark suites spanning multi-degradation VSR synthesis on real videos, controlled paired audiovisual degradations overlaid on real scenes, and unreferenced real-captured archival sound cinema:
(i)~\textbf{Normal-VSR-64}: $64$ full-reference clips synthesized from eight real-world source videos under eight degradation operators (weather/rain/haze, high-ISO noise, $4\times$ blind VSR, compound $1\times$, time-varying blur/noise, motion blur, synthetic old film, HEVC/JPEG; Appendix~\ref{app:train_protocol} reports the $40$-clip strictly disjoint $5$-source check rather than $64$ independent scenes);
(ii)~\textbf{OmniVRBench-71}: all $71$ paired audiovisual scenes with controlled degradations overlaid onto clean RGB and $32$\,kHz speech ground truth, partitioned into \textbf{Dev-14} (calibrating and freezing $\alpha{=}0.35$ and Stage-2 audio blend) and strictly frozen \textbf{Holdout-57}; and
(iii)~\textbf{Archival-7 ($6{,}513$ frames, 1894--1937)}: four 14\,s shorts (\textit{Dickson}, \textit{Gus Visser}, \textit{Lambchops}, \textit{Finding His Voice}) plus three 60\,s unreferenced real-captured reels (\textit{Great Gabbo} $1{,}800$\,f, \textit{Mumbai Street} $1{,}800$\,f, \textit{Street Angel} $1{,}500$\,f singing/erhu + CJK subtitles).
Our three-condition physical gate ($0.45, 0.45, 2.20$), frozen AST semantic veto~\cite{gong2021ast}, and Music Guard ($r_{\mathrm{lo}}{=}0.68, r_{\mathrm{hi}}{=}0.80$) were calibrated on Archival-7 (never on Holdout-57 or OOS) and stress-tested on synthetic mixtures (Appendix~\ref{app:metrics}).

\begin{figure*}[t]
  \centering
  \includegraphics[width=0.93\textwidth]{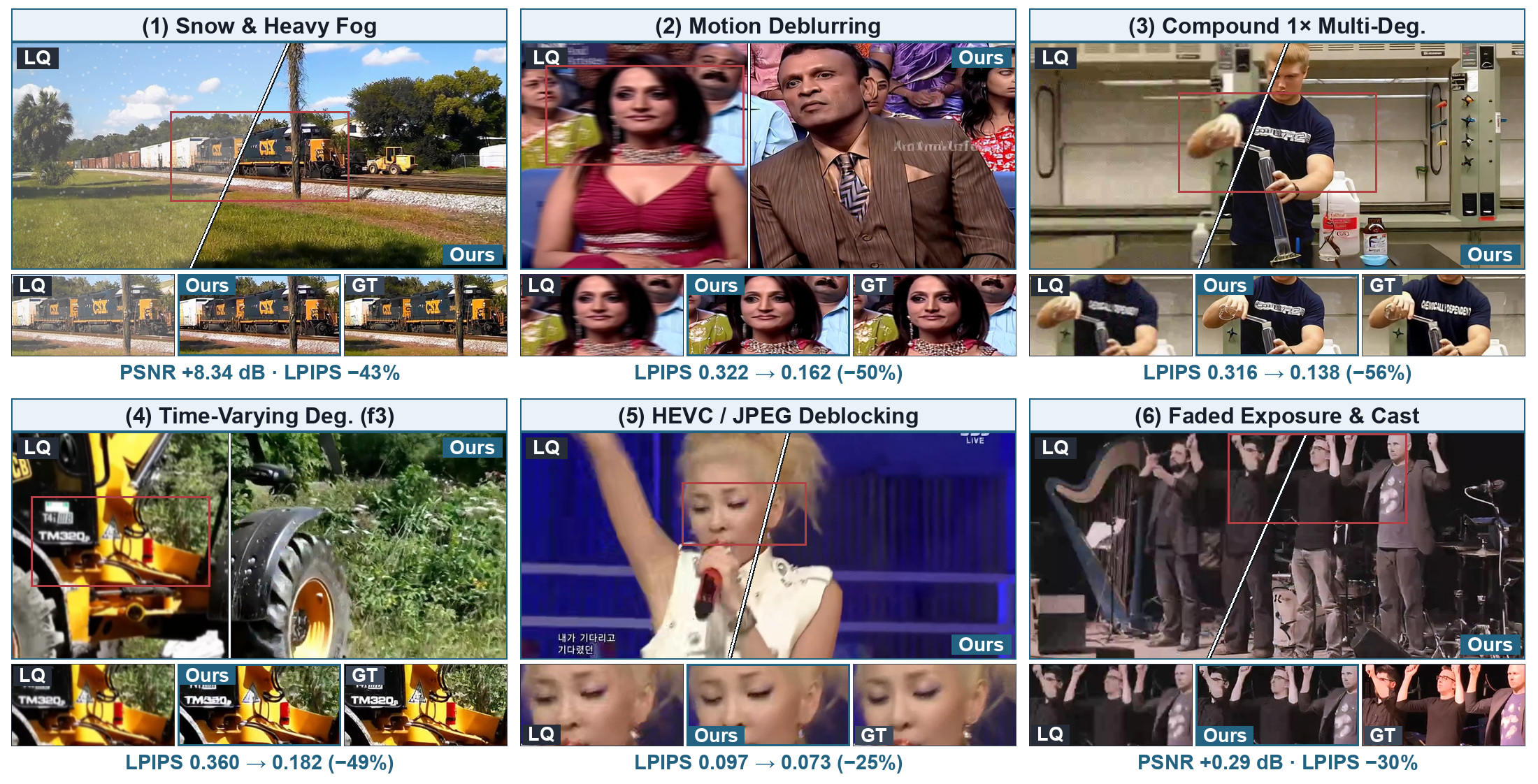}
  \caption{\textbf{Six additional held-out degradations completing all $12$ visual regimes in the main text (zero overlap with Figs.~\ref{fig:teaser}, \ref{fig:normal_vsr}, \ref{fig:omnibench14}, or Appendix Figs.~\ref{fig:app_lowlevel}--\ref{fig:diverse_degrad}).}
  Unified \ours{} checkpoint across: (1)~snow and fog ($+8.34$\,dB, $-43\%$ LPIPS), (2)~motion blur ($-50\%$), (3)~compound $1\times$ ($-56\%$), (4)~time-varying degradation ($f{=}3$ blur $-49\%$), (5)~HEVC/JPEG deblocking ($-25\%$), and (6)~faded exposure/cast ($+0.29$\,dB, $-30\%$).}
  \label{fig:fresh_lowlevel}
  \vspace{0.36em}
  \captionof{table}{\textbf{Multi-baseline video restoration on Normal-VSR-64 ($8$ real sources $\times$ $8$ synthetic ops; full matrix in Appendix Table~\ref{tab:app_normal_vsr}).}
  Unified \ours{}-S1 sweeps all \textbf{$7/7$ degraded regimes in LPIPS} and matches PromptIR on near-clean HEVC ($0.0520$ vs.\ $0.0519$) while leading overall PSNR ($28.21$\,dB; $28.45$\,dB / $0.1132$ LPIPS on the strictly disjoint $40$-clip subset vs.\ PromptIR $27.25$\,dB / $0.2990$).}
  \label{tab:normal_vsr_main}
  \renewcommand{\arraystretch}{1.18}
  \scriptsize
  \setlength{\tabcolsep}{6.0pt}
  \begin{tabularx}{\textwidth}{@{}>{\raggedright\arraybackslash}X ccccc cc@{}}
    \toprule
    \rowcolor{tblhdr}
    & \tblhead{Weather/Rain} & \tblhead{Sensor Noise} & \tblhead{4$\times$ Blind VSR} & \tblhead{Motion Blur} & \tblhead{Archival Film} & \multicolumn{2}{c}{\tblhead{Overall Mean (64 Clips)}} \\
    \cmidrule(lr){2-6} \cmidrule(l){7-8}
    \rowcolor{tblhdr}
    \tblhead{Method (PSNR\,$\uparrow$ / LPIPS\,$\downarrow$)} & \tblhead{PSNR / LPIPS} & \tblhead{PSNR / LPIPS} & \tblhead{PSNR / LPIPS} & \tblhead{PSNR / LPIPS} & \tblhead{PSNR / LPIPS} & \tblhead{PSNR\,$\uparrow$} & \tblhead{LPIPS\,$\downarrow$} \\
    \midrule
    \rowcolor{tblsub}
    Input Degraded LQ & 15.13 / 0.5763 & 24.58 / 0.5789 & 24.16 / 0.4304 & 28.58 / 0.1608 & 26.43 / 0.2754 & 26.79 & 0.3398 \\
    \midrule
    Real-ESRGAN~\cite{wang2021realesrgan} & 15.06 / 0.6129 & \best{31.95} / \second{0.1094} & 24.95 / 0.2833 & 27.86 / 0.1358 & 26.49 / 0.1788 & 27.62 & 0.2065 \\
    PromptIR~\cite{potlapalli2023promptir} & 18.03 / 0.4080 & \second{31.28} / 0.2810 & 23.72 / 0.4291 & 28.04 / 0.1664 & \best{26.88} / 0.2713 & \second{27.80} & 0.2650 \\
    PiSA-SR~\cite{sun2025pisasr} & 14.33 / 0.5943 & 25.00 / 0.2589 & 24.39 / 0.2264 & 24.85 / 0.2197 & 23.91 / 0.2458 & 23.73 & 0.2681 \\
    InfVSR~\cite{infvsr2025} & 14.65 / 0.5222 & 26.28 / 0.1497 & 25.13 / 0.1944 & 25.71 / 0.1613 & 24.73 / 0.1886 & 24.89 & 0.2034 \\
    SeedVR2-3B~\cite{wang2026seedvr2} & 14.64 / 0.5895 & 25.84 / 0.1761 & \best{25.85} / \second{0.1808} & 26.73 / 0.1809 & 25.13 / 0.1836 & 25.24 & 0.2142 \\
    \midrule
    \rowcolor{rowhi}
    \ours{}-S1 (LoRA Only) & \best{22.54} / \best{0.1478} & 27.79 / \best{0.1072} & \second{25.68} / \best{0.1769} & \best{29.72} / \best{0.0926} & \second{26.82} / \best{0.1101} & \best{28.21} & \best{0.1105} \\
    \rowcolor{rowhi}
    \ours{} (S1+S2, $\alpha{=}0.35$) & \second{22.23} / \second{0.1601} & 27.03 / 0.1187 & 25.28 / 0.1838 & \second{28.80} / \second{0.1037} & 26.55 / \second{0.1197} & 27.54 & \second{0.1202} \\
    \bottomrule
  \end{tabularx}
\end{figure*}

\paragraph{Baselines and Fair Disclosure}
To benchmark comprehensively across restoration paradigms under identical inputs, we evaluate eight visual and four acoustic external baselines spanning frame-wise CNN/diffusion restorers, all-in-one multi-degradation transformers, streaming and one-step video transformers, frame-wise and temporal colorization cascades, specialist speech enhancers, and joint AV diffusion:
(i)~\textbf{Visual baselines:} \textbf{Real-ESRGAN}~\cite{wang2021realesrgan} (frame-wise GAN restorer), \textbf{PromptIR}~\cite{potlapalli2023promptir} (all-in-one multi-degradation transformer evaluated across all eight Normal-VSR-64 regimes), \textbf{PiSA-SR}~\cite{sun2025pisasr} (CVPR 2025 one-step pixel/semantic diffusion SR), \textbf{InfVSR}~\cite{infvsr2025} (causal streaming video-only VSR), \textbf{SeedVR2-3B} and \textbf{SeedVR2-7B-Sharp}~\cite{wang2026seedvr2} (ICLR 2026 one-step video diffusion transformers), both a frame-wise cascade \textbf{SeedVR2-7B + DDColor}~\cite{wang2026seedvr2,kang2023ddcolor} and a shot-reseeded temporal colorization cascade \textbf{SeedVR2-7B + DDColor(ref) + ColorMNet}~\cite{yang2024colormnet} (re-seeded at documented editorial cuts via official DINOv2 propagation weights), and \textbf{OmniVR}~\cite{lu2026omnivr} ($22$\,B LTX-2.3 joint AV restorer);
(ii)~\textbf{Acoustic baselines:} \textbf{Demucs-DNS64}~\cite{defossez2020demucs} (time-domain speech denoiser), \textbf{DeepFilterNet3}~\cite{schroter2023deepfilternet} (low-complexity deep-filtering denoiser), \textbf{VoiceFixer}~\cite{liu2022voicefixer} (two-stage generative neural speech restoration), and \textbf{OmniVR} in both raw (\textbf{OmniVR Raw}) and official denoiser (\textbf{OmniVR +HP200}) modes.
For full transparency, we disclose each baseline's scope and weight provenance: image-wise models lack temporal attention; monochrome video restorers do not colorize or restore audio; and our Normal-VSR-64 baselines benchmark both general VSR defaults and all-in-one PromptIR under one checkpoint. For OmniVR~\cite{lu2026omnivr}, our paired OmniVRBench-14/71 evaluations compare directly against the authors' officially released paired-track checkpoint (\textit{step\_02400}, with negative prompting), whereas our unreferenced Archival-7 evaluations use their official real-track multistep checkpoint (\textit{step\_01800}), since their 4-step Flash weights and automatic cross-window anchoring described in~\cite{lu2026omnivr} remain publicly unreleased. Our performance and long-horizon boundary claims apply specifically to these evaluated public weights.
All baselines execute under official weights and settings on NVIDIA A100-80GB GPUs (OmniVR: $15$ Euler steps, $\mathrm{CFG}{=}3.0$, condition noise $0.5$, $121$-frame windows); \ours{} runs on Huawei Ascend 910B3 NPUs ($64$\,GB HBM) with $28$ Euler steps at $\mathrm{CFG} = 1.0$.

\begin{figure*}[t]
  \centering
  \includegraphics[width=0.93\textwidth]{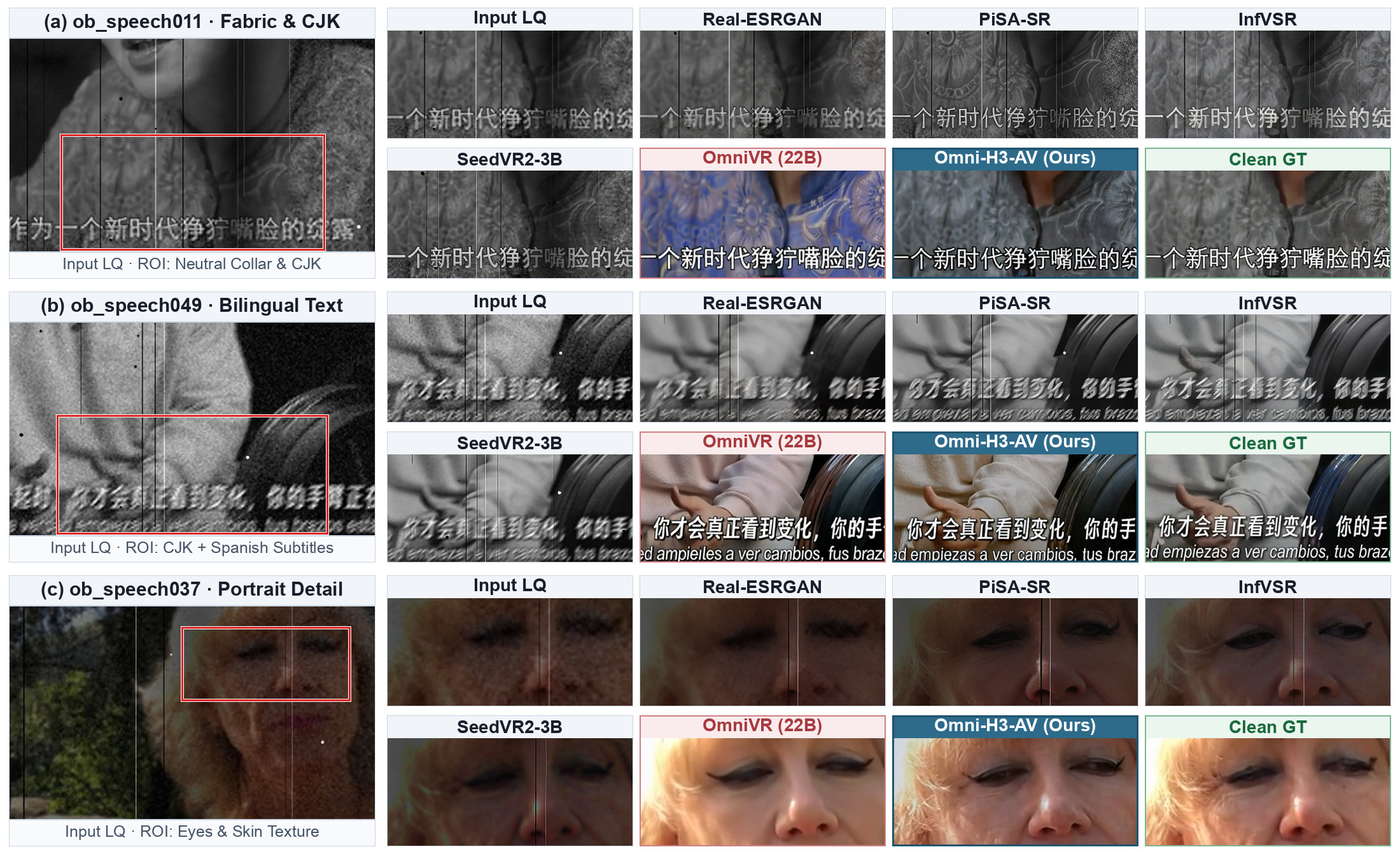}
  \caption{\textbf{Eight-method paired ground-truth comparison on OmniVRBench-14 (zero overlap with Figs.~\ref{fig:teaser}, \ref{fig:normal_vsr}--\ref{fig:fresh_lowlevel}, and~\ref{fig:diverse_degrad}).}
  B\&W/SR baselines leave scratches and blur text; OmniVR~\cite{lu2026omnivr} bleeds purple on neutral fabric (\textit{011}), garbles Spanish ``\textit{empiezas}'' (\textit{049}), and oversmooths skin (\textit{037}); \ours{} matches Clean GT neutrality, typography, and detail.}
  \label{fig:omnibench14}
  \vspace{0.32em}
  \captionof{table}{\textbf{Eight-method paired reference evaluation on OmniVRBench Dev-14 ($14$ clips w/ Clean RGB + $32$\,kHz GT; OmniVR uses official \textit{step\_02400}).}
  \ours{} leads visual LPIPS ($0.3429$, $11/14$ wins vs.\ OmniVR) and unified CLIP-IQA ($0.4229$), while S1$\to$S2 (Max-Clean) leads all DNSMOS metrics (OVRL $3.113$, $+10.65$\,dB SI-SDR vs.\ OmniVR; frozen Default reaches $2.845$ / $+2.18$\,dB); full Dev-14 vs.\ frozen Holdout-57 splits appear in Table~\ref{tab:holdout71_direct}.}
  \label{tab:controlled_normal}
  \renewcommand{\arraystretch}{1.15}
  \scriptsize
  \setlength{\tabcolsep}{2.9pt}
  \begin{tabularx}{\textwidth}{@{}>{\raggedright\arraybackslash}X ccccc !{\tcolrule} >{\raggedright\arraybackslash}X ccccc@{}}
    \toprule
    \rowcolor{tblhdr}
    \multicolumn{6}{c!{\tcolrule}}{\tblhead{(a) OmniVRBench-14 Visual (14 Clips w/ Clean GT)}} & \multicolumn{6}{c}{\tblhead{(b) OmniVRBench-14 Audio (14 Clips w/ Clean GT)}} \\
    \cmidrule(lr){1-6} \cmidrule(lr){7-12}
    \rowcolor{tblhdr}
    \tblhead{Method} & \tblhead{PSNR\,$\uparrow$} & \tblhead{LPIPS\,$\downarrow$} & \tblhead{IQA\,$\uparrow$} & \tblhead{Sharp\,$\uparrow$} & \tblhead{Sem\,$\uparrow$} & \tblhead{Method} & \tblhead{SIG\,$\uparrow$} & \tblhead{BAK\,$\uparrow$} & \tblhead{OVRL\,$\uparrow$} & \tblhead{LSD\,$\downarrow$} & \tblhead{SI-SDR\,$\uparrow$} \\
    \midrule
    \cellcolor{tblsub}Input LQ (14 clips) & \cellcolor{tblsub}13.93 & \cellcolor{tblsub}0.7104 & \cellcolor{tblsub}0.1517 & \cellcolor{tblsub}0.2863 & \cellcolor{tblsub}0.7174 & \cellcolor{tblsub}Clean GT (Ref.) & \cellcolor{tblsub}3.435 & \cellcolor{tblsub}3.269 & \cellcolor{tblsub}2.750 & \cellcolor{tblsub}0.00 & \cellcolor{tblsub}$+\infty$ \\
    Real-ESRGAN~\cite{wang2021realesrgan}$^{\dagger}$ & 13.91 & 0.6650 & 0.3991 & \second{0.6554} & 0.7287 & \cellcolor{tblsub}Input LQ (14 clips) & \cellcolor{tblsub}1.907 & \cellcolor{tblsub}1.396 & \cellcolor{tblsub}1.379 & \cellcolor{tblsub}28.82 & \cellcolor{tblsub}$-0.02$ \\
    PiSA-SR~\cite{sun2025pisasr}$^{\dagger}$ & 13.69 & 0.6172 & \best{0.4522} & \best{0.7532} & 0.7402 & Demucs-DNS64~\cite{defossez2020demucs} & 2.907 & \second{3.878} & 2.615 & 18.17 & \best{$+4.80$} \\
    InfVSR~\cite{infvsr2025} & 13.92 & 0.5307 & 0.4021 & 0.5321 & 0.7776 & DeepFilterNet3~\cite{schroter2023deepfilternet} & 2.766 & 3.753 & 2.502 & 16.93 & $+3.52$ \\
    SeedVR2-3B~\cite{wang2026seedvr2} & 13.97 & 0.6456 & 0.2467 & 0.3431 & 0.7819 & VoiceFixer~\cite{liu2022voicefixer} & \second{3.293} & 3.781 & \second{2.894} & \second{15.16} & $-12.48$ \\
    OmniVR (22B)~\cite{lu2026omnivr} & \best{15.23} & 0.3821 & 0.3223 & 0.2777 & \best{0.9138} & OmniVR (22B)~\cite{lu2026omnivr} & 3.169 & 3.737 & 2.793 & 18.10 & $-13.86$ \\
    \midrule
    \ours{}-S1 (LoRA) & \second{14.49} & \best{0.3429} & 0.4064 & 0.4302 & \second{0.9086} & Audio-S1 (BS-Grid) & 2.949 & 3.687 & 2.563 & \best{15.11} & \second{$+3.95$} \\
    \cellcolor{rowhi}\ours{} (S1+S2) & \cellcolor{rowhi}14.27 & \cellcolor{rowhi}\second{0.3462} & \cellcolor{rowhi}\second{0.4229} & \cellcolor{rowhi}0.4993 & \cellcolor{rowhi}0.9033 & Audio-S2 (Direct DiT) & 3.086 & 3.026 & 2.563 & 20.05 & $-5.33$ \\
    \multicolumn{6}{l!{\tcolrule}}{\scriptsize\color{cvprgray}\textit{$^{\dagger}$Img-wise B\&W SR inflates no-ref Sharp/IQA despite severe LPIPS/Sem failure.}} & \cellcolor{rowhi}\ours{} (S1$\to$S2) & \cellcolor{rowhi}\best{3.451} & \cellcolor{rowhi}\best{3.969} & \cellcolor{rowhi}\best{3.113} & \cellcolor{rowhi}17.08 & \cellcolor{rowhi}$-3.21$ \\
    \bottomrule
  \end{tabularx}
\end{figure*}

\paragraph{Evaluation Metrics}
Visual quality is quantified by full-reference \textbf{PSNR}, \textbf{SSIM}, \textbf{MS-SSIM}~\cite{wang2003msssim}, and \textbf{LPIPS}~\cite{zhang2018lpips}; no-reference \textbf{CLIP-IQA}, \textbf{Sharp}~\cite{wang2023clipiqa}, \textbf{NIQE}~\cite{mittal2013niqe}, and \textbf{SemLQ}; plus five strictly zero-CLIP learned NR-IQA evaluators (\textbf{MUSIQ}~\cite{ke2021musiq}, \textbf{MANIQA}~\cite{yang2022maniqa}, \textbf{HyperIQA}~\cite{su2020hyperiqa}, \textbf{DBCNN}~\cite{zhang2020dbcnn}, and \textbf{PaQ-2-PiQ}~\cite{ying2020paq2piq}) to preclude optimization coupling with our CLIP-IQA training term.
White-balance, smooth-region, OCR, and Stage-2 residual audits use Apple Vision bilingual \textbf{Subtitle OCR CER} ($\downarrow$) on bottom caption strips, neutral-white \textbf{White $\Delta C_b C_r$} ($\downarrow$) inside $\Omega_w$, smooth-region \textbf{False-Edge \%} ($\downarrow$, fraction of $\Omega_s$ with $\|\nabla\hat{P}\|_2 > \|\nabla T\|_2 + 0.04$), lossless $|S_1{+}S_2{-}S_1|$ residual quantiles, and self-supervised \textbf{DINOv2}~\cite{oquab2024dinov2} semantic preservation globally and inside GT-anchored \textbf{S3FD}~\cite{zhang2017s3fd} face crops.
Long-video seam continuity compares non-cut seam transition means against shot-interior means via \textbf{Seam $\Delta F$}, \textbf{Seam $\Delta C_b C_r$} (evaluated on both native seams and the union $\mathcal{B}_{\mathrm{OVR}} \cup \mathcal{B}_{\mathrm{Ours}}$, supplemented with pooled $334$-transition absolute jumps $\Delta C_b C_r$ / CIELAB $\Delta E^*_{ab}$ and 95\% bootstrap CIs), \textbf{Seam Shp.}, global \textbf{Drift}, and \textbf{Max $\Delta C$} (Appendix~\ref{app:metrics}).
Acoustic restoration is measured via \textbf{DNSMOS P.835}~\cite{reddy2022dnsmos}, independent multidimensional \textbf{NISQA~v2}~\cite{mittag2021nisqa}, Whisper-large-v3-turbo~\cite{radford2023whisper} multilingual \textbf{ASR CER/WER} (against Clean-GT Whisper pseudo-reference transcripts, language forced identically across arms), WavLM~\cite{chen2022wavlm} \textbf{Speaker Similarity}, lag-aligned \textbf{STOI}~\cite{taal2011stoi}, \textbf{ESTOI}~\cite{jensen2016estoi}, \textbf{FwSegSNR}~\cite{hu2008fwsegsnr}, and \textbf{LSD}, zero-lag and cross-correlation \textbf{Lag-Aligned SI-SDR} ($\pm 128$\,ms), $50$\,ms RMS envelope correlation (\textbf{Env.\ Corr.}), $5$\,ms impulsive \textbf{Pops}, non-passthrough attenuation (dB), and \textbf{SyncNet-v2} lip-sync (\textbf{LSE-C} / \textbf{LSE-D})~\cite{Chung2016OutOfTime}.

\section{Main Results}
\label{sec:results}

\subsection{Real-World VSR \& Full 71-Clip OmniVRBench}
\label{sec:controlled_normal}

Tables~\ref{tab:normal_vsr_main}--\ref{tab:holdout71_direct}, Figures~\ref{fig:normal_vsr}--\ref{fig:omnibench14}, and Appendix Figure~\ref{fig:diverse_degrad} verify that \ours{} operates as a genuine omni-domain restorer across modern real-world VSR and paired full-reference audiovisual scenes.

\paragraph{Modern Multi-Degradation Generalization (Normal-VSR-64 \& Unseen Clips)}
Across all eight degradations in Normal-VSR-64 (Table~\ref{tab:normal_vsr_main} and Appendix Table~\ref{tab:app_normal_vsr}), \ours{}-S1 delivers its primary cross-task advantage in perceptual quality: it sweeps \textbf{$7/7$ genuinely degraded regimes in LPIPS} ($0.1105$ overall, $-58.3\%$ vs.\ PromptIR~\cite{potlapalli2023promptir}) and matches PromptIR on near-clean HEVC compression.
By contrast, the $+0.41$\,dB overall PSNR margin over PromptIR ($28.21$ vs.\ $27.80$\,dB) stems largely from severe weather/rain ($+4.51$\,dB), while both tie across the remaining seven tasks ($29.02$ vs.\ $29.20$\,dB; 3D VAE encoding caps near-clean HEVC at $33.46$ vs.\ $36.59$\,dB LQ).
Evaluating strictly on the disjoint $5$-source split ($40$ clips; Appendix~\ref{app:train_protocol}) yields an even wider lead over PromptIR ($28.45$ vs.\ $27.25$\,dB; $0.1132$ vs.\ $0.2990$ LPIPS), ruling out source overlap.
Figures~\ref{fig:normal_vsr}--\ref{fig:fresh_lowlevel} visually cover all twelve visual regimes in the main text alongside six held-out scenes in Appendix Figure~\ref{fig:app_lowlevel}.

\begin{figure*}[t]
  \centering
  \includegraphics[width=0.94\textwidth]{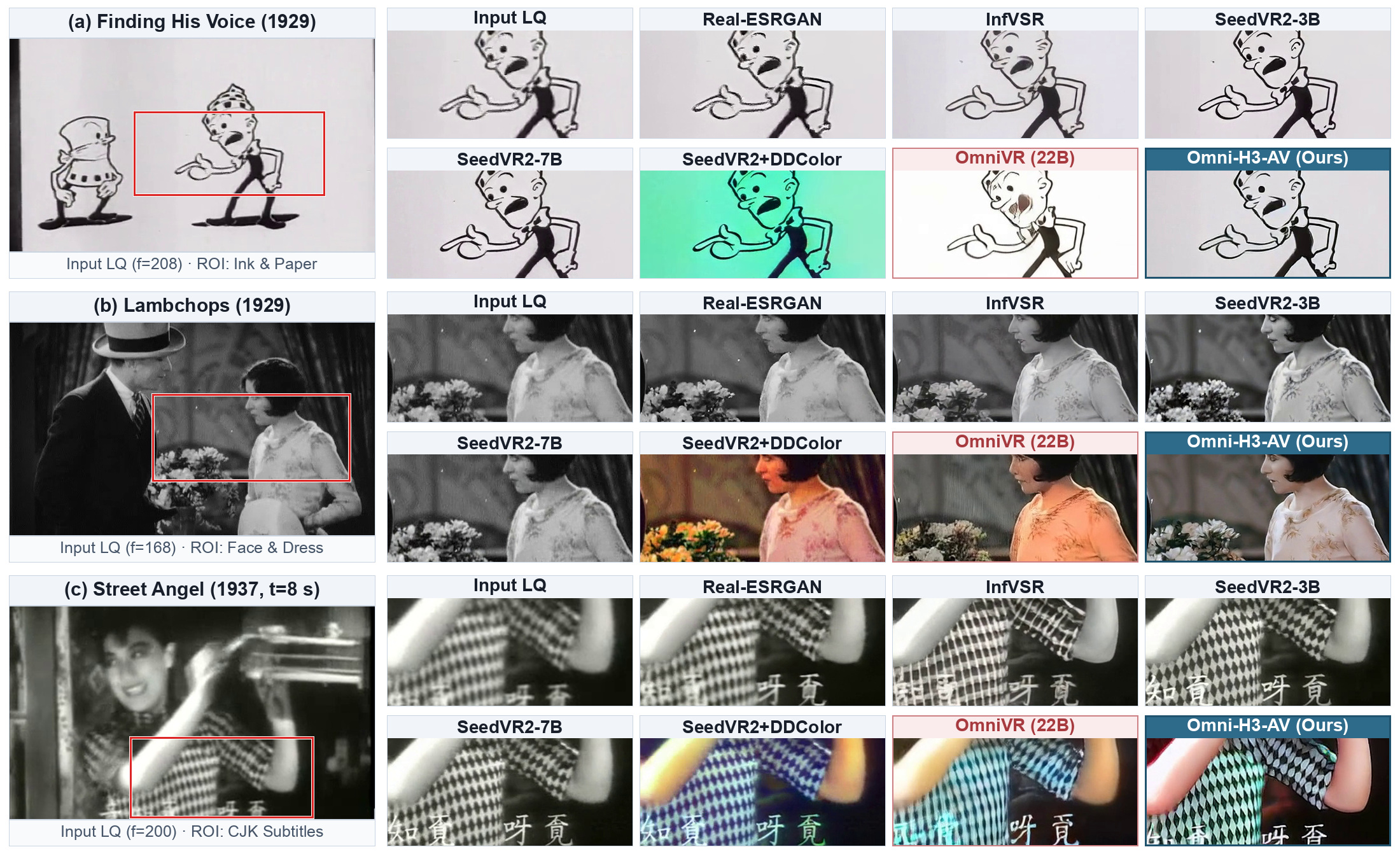}
  \caption{\textbf{Eight-method comparison across three archival styles: 2D ink animation, stage talkie, and subtitled cinema (zero overlap with Fig.~\ref{fig:teaser}).}
  Monochrome baselines stay grayscale; SeedVR2+DDColor~\cite{kang2023ddcolor} floods \textit{Finding His Voice} green and tints \textit{Street Angel}; OmniVR~\cite{lu2026omnivr} washes cartoon paper, casts orange on \textit{Lambchops}, and garbles CJK text; \ours{} keeps clean paper, natural skin/fabric, and legible characters.}
  \label{fig:qual_sota}
\end{figure*}

\begin{table*}[t]
  \centering
  \caption{\textbf{Dev-14 vs.\ strictly frozen Holdout-57 and Full-71 evaluation on OmniVRBench ($n{=}71$) with white-balance/OCR, Forced-Speech acoustic metrics (Full Auto Dual-Route in Table~\ref{tab:app_w4_audio}), SyncNet-v2~\cite{Chung2016OutOfTime}, and $3$-rater blind listening ($144$ ratings).}
  On unseen Holdout-57 ($1\times$ $832{\times}480$ crops), \ours{}-S1 leads LPIPS ($0.3685$ vs.\ $0.3705$) and smooth false edges while optional Stage-2 trades slight pixel fidelity ($0.3725$) for higher zero-CLIP MUSIQ ($68.66$ vs.\ $63.06$ public OmniVR), cutting neutral-white bias $38.8\%$ (aligned $22$B OmniVR leads PSNR and OCR CER); Forced-Speech Default outperforms OmniVR in OVRL, Clean-GT Whisper CER, STOI, and SI-SDR, while Full Auto Dual-Route further protects severe clips on Holdout-57 ($0.568$ CER, $+1.32$\,dB).}
  \label{tab:holdout71_direct}
  \renewcommand{\arraystretch}{1.06}
  \scriptsize
  \setlength{\tabcolsep}{1.8pt}
  \begin{tabularx}{\textwidth}{@{}>{\raggedright\arraybackslash}X cccc cc lcc@{}}
    \toprule
    \rowcolor{tblhdr}
    & \multicolumn{4}{c}{\tblhead{Visual \& White-Balance / OCR}} & \multicolumn{2}{c}{\tblhead{Audio (Forced Sp.)}} & \multicolumn{3}{c}{\tblhead{SyncNet-v2 (All $16$ / Active $3$)}} \\
    \cmidrule(lr){2-5} \cmidrule(lr){6-7} \cmidrule(l){8-10}
    \rowcolor{tblhdr}
    \tblhead{Split \& Method} & \tblhead{PSNR/LPIPS} & \tblhead{IQA/MUSIQ} & \tblhead{White/FEdge\%} & \tblhead{OCR\,$\downarrow$} & \tblhead{OVRL/NISQA} & \tblhead{SDR/STOI} & \tblhead{Subset} & \tblhead{LSE-C\,$\uparrow$} & \tblhead{LSE-D\,$\downarrow$} \\
    \midrule
    \rowcolor{tblsub}
    \textbf{Dev-14 ($n{=}14$)} & & & ($n{=}14$) & ($n{=}7/25$\,f) & & & Clean GT & $1.556/4.002$ & $10.33/9.21$ \\
    Input LQ & $13.93/0.7104$ & $0.152/38.61$ & $0.0232/11.6\%$ & $0.5074$ & $1.379/1.352$ & $-0.02/0.708$ & Input LQ & $1.093/2.504$ & $9.38/10.14$ \\
    OmniVR (22B) & \best{15.23}/$0.3821$ & $0.322/65.88$ & $0.0478$/\best{$16.7\%$} & \best{0.1507} & $2.793$/\second{3.375} & $-13.87/0.704$ & OmniVR & \best{1.536}/\best{3.569} & \second{11.04}/\best{10.45} \\
    \ours{}-S1 / Audio-S1 & \second{14.49}/\best{0.3429} & \second{0.406}/\second{69.76} & \second{0.0341}/\second{$16.8\%$} & \second{0.2050} & $2.563/2.180$ & \best{$+3.95$}/\best{$0.789$} & Ours S1/Aud & $1.417/2.434$ & $11.12/11.01$ \\
    \rowcolor{rowhi}
    \ours{} Default & $14.27$/\second{0.3462} & \best{0.423}/\best{70.44} & \best{0.0340}/$17.6\%$ & $0.2089$ & \second{$2.845$}/$3.084$ & \second{$+2.18$}/\second{$0.770$} & Ours Default & $1.451/2.282$ & \best{11.01}/$10.78$ \\
    \ours{} Max-Clean & --- & --- & --- & --- & \best{3.113}/\best{4.350} & $-3.21/0.733$ & Max-Clean & \second{1.510}/$2.079$ & $11.09$/\second{10.75} \\
    \midrule
    \rowcolor{tblsub}
    \textbf{Holdout-57 ($n{=}57$)} & & & ($n{=}57$) & ($n{=}27/98$\,f) & & & \multicolumn{3}{c}{\tblhead{3-Rater Blind Audio (16 Clips, 144 R.)}} \\
    Input LQ & $15.02/0.7279$ & $0.122/36.41$ & $0.0254/11.9\%$ & $0.8441$ & $1.417/1.333$ & $+0.01/0.734$ & OmniVR & \multicolumn{2}{l}{Nat \best{$4.10$}, Fid \best{$4.02$}, Err $16.7\%$} \\
    OmniVR (22B) & \best{15.44}/\second{0.3705} & $0.342/63.06$ & $0.0634/17.8\%$ & \best{0.5047} & $2.509$/\second{2.916} & $-13.59/0.676$ & Audio-S1 & \multicolumn{2}{l}{Nat $3.42$, Fid $3.54$, Err \best{$4.2\%$}} \\
    \ours{}-S1 / Audio-S1 & \second{15.16}/\best{0.3685} & \second{0.455}/\second{67.69} & \best{0.0388}/\best{17.6\%} & $0.5271$ & $2.543/2.119$ & \best{$+3.49$}/\best{$0.733$} & Ours Def. & \multicolumn{2}{l}{Nat \second{$3.81$}, Fid \second{$3.71$}, Err \second{$8.3\%$}} \\
    \rowcolor{rowhi}
    \ours{} Default & $14.89$/$0.3725$ & \best{0.470}/\best{68.66} & \second{0.0389}/$18.6\%$ & \second{0.5226} & \second{$2.762$}/$2.847$ & \second{$+0.80$}/\second{$0.689$} & Def.\ vs.\ Aud & \multicolumn{2}{l}{Nat \best{$11$W/$2$L} ($p{=}0.025$); Fid $9$W/$4$L} \\
    \ours{} Max-Clean & --- & --- & --- & --- & \best{3.013}/\best{4.151} & $-5.27/0.612$ & Def.\ vs.\ OVR & \multicolumn{2}{l}{No sig.\ MOS gap ($p{\ge}0.26$); $4$ vs.\ $8$ Err} \\
    \midrule
    \rowcolor{tblsub}
    \textbf{Full-71 ($n{=}71$)} & & & ($n{=}71$) & ($n{=}34/123$\,f) & & & \multicolumn{3}{c}{\tblhead{71-Clip Win Rates vs.\ OmniVR}} \\
    OmniVR (22B) & \best{15.40}/$0.3728$ & $0.338/63.62$ & $0.0603/17.6\%$ & \best{0.4328} & $2.565$/\second{3.007} & $-13.64/0.682$ & Visual & \multicolumn{2}{l}{$44/71$ LPIPS (S1); $59/71$ MUSIQ} \\
    \ours{}-S1 / Audio-S1 & \second{15.03}/\best{0.3635} & \second{0.445}/\second{68.10} & \best{0.0379}/\best{17.5\%} & $0.4616$ & $2.547/2.131$ & \best{$+3.58$}/\best{$0.744$} & White Err & \multicolumn{2}{l}{$55/71$ (S1); $57/71$ (Full)} \\
    \rowcolor{rowhi}
    \ours{} Default & $14.77$/\second{0.3673} & \best{0.461}/\best{69.01} & \second{0.0380}/$18.4\%$ & \second{0.4588} & \second{$2.778$}/$2.893$ & \second{$+1.07$}/\second{$0.705$} & Aud Def. & \multicolumn{2}{l}{$45/71$ OVRL; $71/71$ SDR; $43/71$ STOI} \\
    \ours{} Max-Clean & --- & --- & --- & --- & \best{3.032}/\best{4.190} & $-4.86/0.636$ & Max-Clean & \multicolumn{2}{l}{\best{60/71} OVRL ($49/57$ Holdout-57)} \\
    \bottomrule
  \end{tabularx}
\end{table*}

\paragraph{Paired Ground-Truth Joint AV Evaluation (Dev-14 \& Frozen Holdout-57)}
Under strictly frozen Dev-14 thresholds (Tables~\ref{tab:controlled_normal}--\ref{tab:holdout71_direct}), visual \ours{}-S1 outperforms public OmniVR on unseen \textbf{Holdout-57} in LPIPS ($0.3685$ vs.\ $0.3705$), CLIP-IQA ($0.455$ vs.\ $0.342$), zero-CLIP MUSIQ ($67.69$ vs.\ $63.06$), neutral-white error ($-38.8\%$), and smooth false edges ($17.6\%$ vs.\ $17.8\%$), while aligned $22$B OmniVR leads PSNR ($15.44$ vs.\ $15.16$\,dB) and subtitle Vision OCR CER ($0.5047$ vs.\ $0.5226$).
Adding the optional 3D refiner $\mathcal{R}_{\mathrm{3D}}$ ($\alpha{=}0.35$) raises Holdout-57 MUSIQ further to $68.66$ ($p{=}2.8{\times}10^{-7}$ vs.\ OmniVR) while muting semantic/pixel displacement ($2.15/255$ mean across $340.3$\,M px, $\mathrm{SSIM}{=}0.9931$, face-crop DINOv2 $p{=}0.167$; Appendix Table~\ref{tab:app_w3_zero_clip_safety}b).
We therefore recommend Stage-1 for strict fidelity and keep $\mathcal{R}_{\mathrm{3D}}$ optional.
An exact resolution audit of official OmniVR MP4s also explains the $71.17$ vs.\ $63.62$ MUSIQ gap: $3\times$ downscaling to $640{\times}480$ artificially boosts MUSIQ by $+10.23$ on $71/71$ clips, whereas \ours{} leads at matched $1\times$ crops at both $832{\times}480$ and $640{\times}480$ (Table~\ref{tab:app_w3_zero_clip_safety}c).

On $32$\,kHz audio, Tables~\ref{tab:holdout71_direct} and~\ref{tab:main_audio_control} benchmark the \textbf{Forced Speech Branch}, while Appendix Table~\ref{tab:app_w4_audio} adds the end-to-end \textbf{Full Auto Dual-Route} evaluation on Holdout-57 ($50$ speech + $7$ Music Guard).
We expose two clear presets: \textbf{Audio-S1} acts as the \textbf{verbatim-fidelity preset} (closest in CER and STOI to noisy LQ with $+3.58$\,dB SI-SDR), whereas \textbf{Default} ($\sigma_{\mathrm{start}}\in[0.40,0.75]$) targets natural speech without Max-Clean's ($\sigma_{\mathrm{start}}{=}1.0$) generative drift, surpassing OmniVR across proxy Clean-GT Whisper CER ($0.596$ vs.\ $0.642$), STOI, ESTOI, FwSegSNR, OVRL, and lag-aligned SI-SDR ($+1.07$ vs.\ $-13.64$\,dB, $71/71$).
Note that Default's proxy Whisper CER remains higher than raw LQ ($0.511$) and Audio-S1 ($0.552$).
In our $3$-rater double-blind study ($16$ clips, $144$ ratings), Default significantly beats Audio-S1 on naturalness ($3.81$ vs.\ $3.42$, $p{=}0.025$) and ties OmniVR statistically ($4.10$, $p{\ge}0.257$, establishing neither superiority nor equivalence), while matching Audio-S1 on trained \texttt{en}+\texttt{zh} severe errors ($2.4\%$ vs.\ OmniVR $16.7\%$).
Routing the seven harsh/ambiguous Holdout-57 speech clips to Music Guard under Full Auto cuts end-to-end CER ($0.650{\to}0.568$) and lifts STOI ($0.689{\to}0.719$) at lower OVRL ($2.586$; Table~\ref{tab:app_w4_audio}).

\subsection{Head-to-Head Comparison on Real Archival Cinema}
\label{sec:sota_7films}

\begin{figure*}[t]
  \centering
  \includegraphics[width=0.90\textwidth]{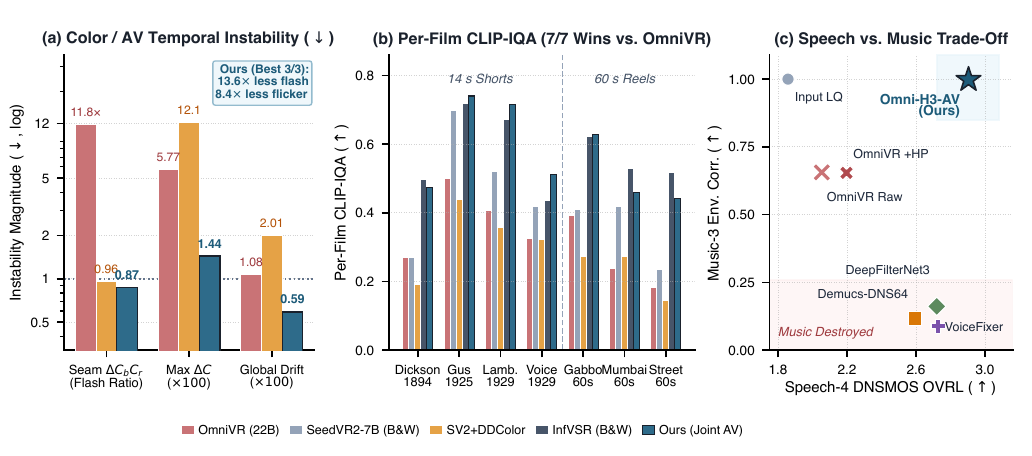}
  \caption{\textbf{Quantitative multi-baseline summary across all seven archival sound movies ($6{,}513$ frames).}
  \textbf{(a)}~Color/AV temporal instability ($\downarrow$, log): \ours{} leads all $3/3$ metrics ($13.6\times$ less chunk flash than OmniVR; $8.4\times$ less flicker than SV2+DDColor).
  \textbf{(b)}~Per-film CLIP-IQA ($7/7$ wins vs.\ OmniVR, SeedVR2-7B, SV2+DDColor).
  \textbf{(c)}~Audio dual-regime Pareto: speech denoisers destroy music ($0.09$--$0.16$), whereas \ours{} hits the upper-right corner (OVRL $2.904$, de-popped Env.\ $0.998$, raw $0.960$).}
  \label{fig:quant_sota}
  \vspace{0.34em}
  \captionof{table}{\textbf{Visual quality and long-video stability across seven real archival movies ($6{,}513$ frames, 1894--1937).}
  Shaded rows: B\&W-only baselines. Best color/joint AV in \best{navy bold}; global best in \gbest{green}.}
  \label{tab:sota_visual}
  \renewcommand{\arraystretch}{1.16}
  \scriptsize
  \setlength{\tabcolsep}{4.6pt}
  \begin{tabularx}{\textwidth}{@{}>{\raggedright\arraybackslash}X l cccc ccccc@{}}
    \toprule
    \rowcolor{tblhdr}
    & & \multicolumn{4}{c}{\tblhead{Perceptual Quality (7-Film Mean)}} & \multicolumn{5}{c}{\tblhead{Long-Horizon Boundary \& Chromatic Stability}} \\
    \cmidrule(lr){3-6} \cmidrule(l){7-11}
    \rowcolor{tblhdr}
    \tblhead{Method} & \tblhead{Modality} & \tblhead{IQA\,$\uparrow$} & \tblhead{Sharp\,$\uparrow$} & \tblhead{SemLQ\,$\uparrow$} & \tblhead{NIQE\,$\downarrow$} & \tblhead{Seam $\Delta F$} & \tblhead{Seam $\Delta C_b C_r$} & \tblhead{Seam Shp.} & \tblhead{Drift\,$\downarrow$} & \tblhead{Max $\Delta C$\,$\downarrow$} \\
    \midrule
    Input LQ & B\&W + Audio & 0.3196 & 0.2819 & 1.0000 & 11.56 & 1.000 & 1.000 & 1.000 & 0.0002 & 0.0012 \\
    \midrule
    \rowcolor{tblsub}
    Real-ESRGAN~\cite{wang2021realesrgan} & Img (B\&W) & 0.4550 & 0.5014 & 0.9461 & \gbest{10.53} & 0.969 & 0.979 & 0.988 & 0.0003 & \gbest{0.0013} \\
    \rowcolor{tblsub}
    InfVSR~\cite{infvsr2025} & Video (B\&W) & \gbest{0.5697} & \gbest{0.6606} & 0.9334 & 11.68 & \gbest{0.919} & \gbest{0.771} & \second{0.994} & 0.0008 & 0.0062 \\
    \rowcolor{tblsub}
    SeedVR2-3B~\cite{wang2026seedvr2} & Video (B\&W) & 0.5387 & 0.5901 & \second{0.9467} & \second{11.33} & 1.014 & 1.028 & 1.045 & \gbest{0.0002} & 0.0016 \\
    \rowcolor{tblsub}
    SeedVR2-7B~\cite{wang2026seedvr2} & Video (B\&W) & 0.4240 & 0.4482 & \gbest{0.9703} & 11.40 & 1.014 & 1.053 & \gbest{1.005} & \gbest{0.0002} & \second{0.0015} \\
    \midrule
    SeedVR2+DDColor~\cite{kang2023ddcolor} & Cascade Col & 0.2854 & 0.1399 & \best{0.8712} & 11.46 & \second{0.962} & \second{0.963} & 1.023 & 0.0201 & 0.1214 \\
    SeedVR2+ColorMNet~\cite{yang2024colormnet} & Temp.\ Col & 0.2599 & 0.1641 & \second{0.8642} & 11.60 & 1.010 & 0.989 & \best{1.010} & \second{0.0065} & \second{0.0455} \\
    OmniVR (22B)~\cite{lu2026omnivr} & Joint AV + Col & \second{0.3309} & \second{0.2653} & 0.8377 & \best{11.44} & 1.887 & 11.813 & 1.077 & 0.0108 & 0.0577 \\
    \rowcolor{rowhi}
    \ours{} (Ours) & Joint AV + Col & \best{0.5667} & \best{0.6354} & 0.8624 & 11.88 & \best{0.928} & \best{0.867} & \second{0.979} & \best{0.0059} & \best{0.0144} \\
    \bottomrule
  \end{tabularx}
\end{figure*}

\begin{figure*}[t]
  \centering
  \includegraphics[width=0.87\textwidth]{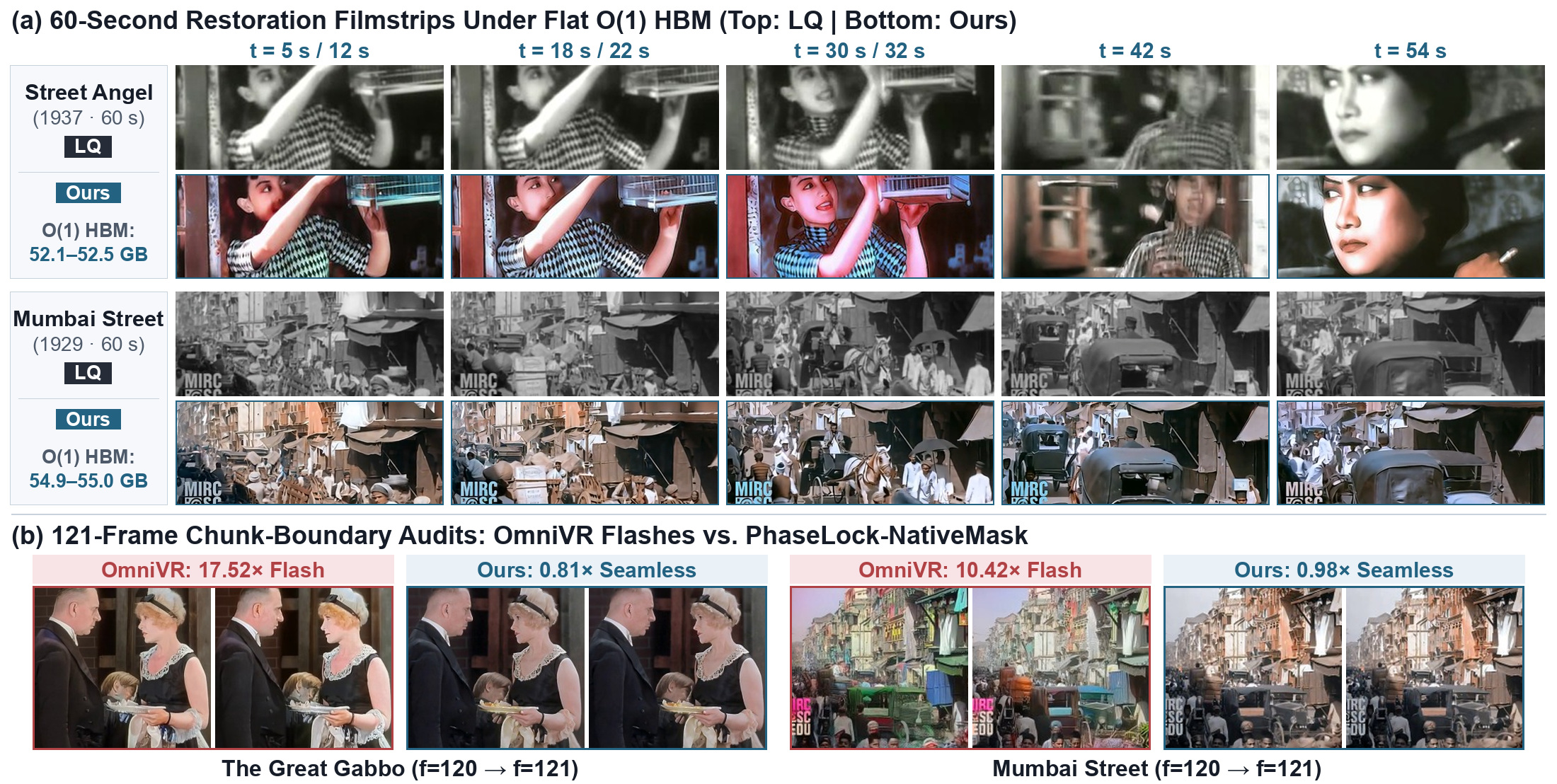}
  \caption{\textbf{60-second restoration filmstrips and same-timestamp chunk-boundary comparisons (distinct from Fig.~\ref{fig:teaser}c).}
  \textbf{(a)}~Minute-long timelines ($29$--$35$ chunks) under flat $O(1)$ HBM ($52.1$--$55.0$\,GB) with stable identity and neutral watermark.
  \textbf{(b)}~Same-timestamp check at OmniVR's $121$-frame seam ($f{=}120{\to}121$): OmniVR flashes $17.52\times$ (\textit{Gabbo}, film mean) and $10.42\times$ (\textit{Mumbai}); native/union seam metrics appear in Appendix Table~\ref{tab:app_seam_indices}.}
  \label{fig:longvideo}
  \vspace{0.22em}
  \includegraphics[width=0.87\textwidth]{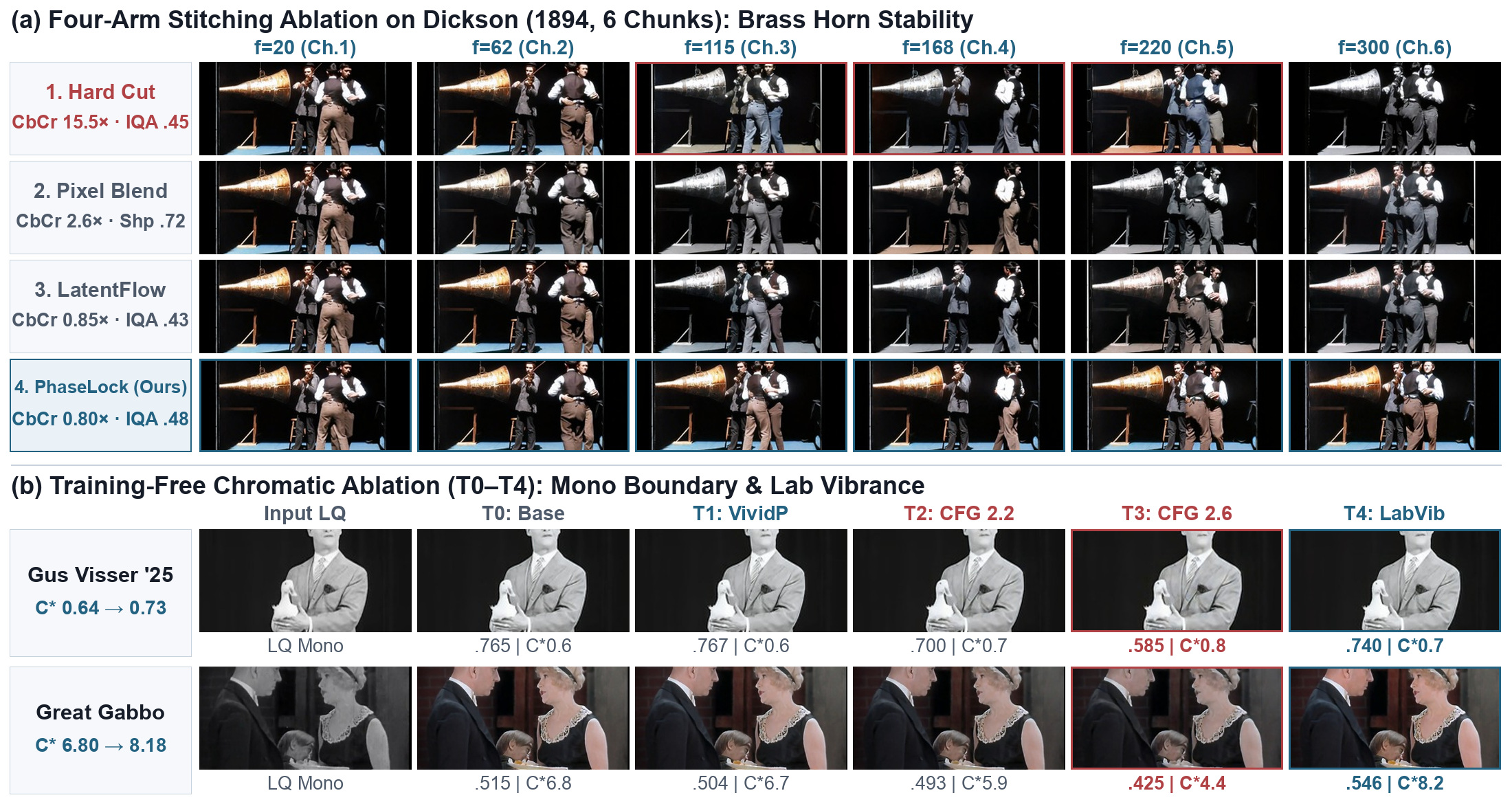}
  \caption{\textbf{Visual ablations for long-horizon stitching and chromatic modulation (distinct from Figs.~\ref{fig:teaser}--\ref{fig:longvideo}).}
  \textbf{(a)}~\textit{Dickson (1894)} 6-chunk strip: Hard Cut flips horn hue ($15.5\times$); Pixel Blend blurs overlaps; LatentFlow drifts gray; PhaseLock locks bronze and sharpness ($0.80\times$, IQA $0.480$).
  \textbf{(b)}~Chromatic arms (T0--T4): sharp \textit{Gus Visser} anchors monochrome ($C^*{\approx}0.64$), while Lab vibrance (T4) enriches \textit{Great Gabbo} ($C^* 6.80{\to}8.18$, IQA $0.546$).}
  \label{fig:ablation_vis}
\end{figure*}

\begin{figure*}[t]
  \centering
  \includegraphics[width=\textwidth]{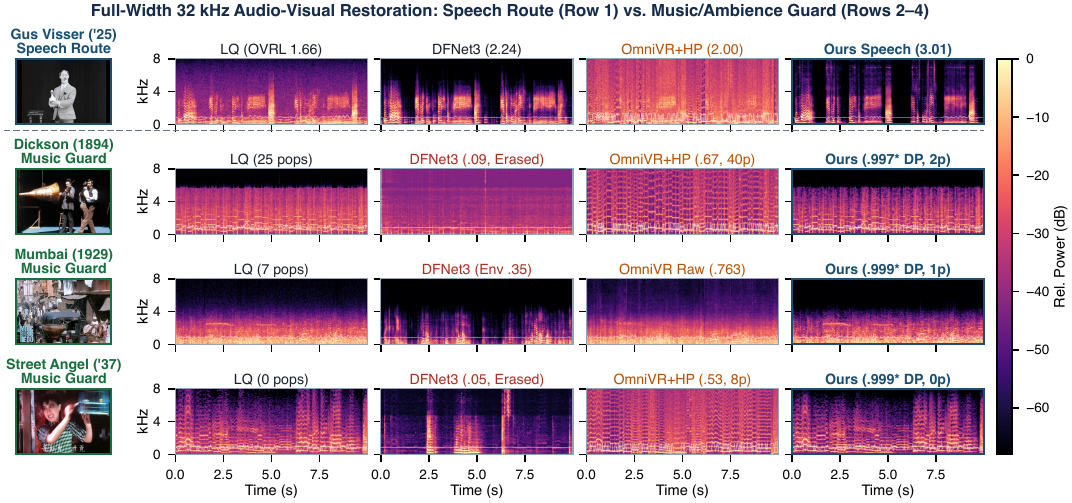}
  \caption{\textbf{Full-width 32\,kHz audio-visual comparison across dialogue and music/ambience (distinct from Fig.~\ref{fig:teaser}d and Appendix Figs.~\ref{fig:app_audio_paired}--\ref{fig:app_audio_micro}).}
  Comparing Input LQ, speech-only DeepFilterNet3, public OmniVR, and \ours{} across \textit{Gus Visser} (Speech Route: OVRL $1.66{\to}3.01$) and three Music Guard tracks (\textit{Dickson}, \textit{Mumbai}, \textit{Street Angel}): DeepFilterNet3 erases musical harmonics ($\mathrm{Env} \le 0.35$) and OmniVR smears broadband energy or pops, whereas Music Guard holds $0.997$--$0.999$ de-popped ($^*$) envelope fidelity ($0$--$2$ pops; full $6$-system matrix in Fig.~\ref{fig:app_audio_6sys}).}
  \label{fig:av_paired}
  \vspace{0.20em}
  \captionof{table}{\textbf{Joint audio restoration across seven archival soundtracks, stratified by Speech ($4$) and Music/Ambience ($3$; per-film \& non-passthrough ledger in Appendix Tables~\ref{tab:app_audio}--\ref{tab:app_music_nonpass}).}
  \ours{} leads all Speech-4 DNSMOS metrics while our Music Guard cuts Music-3 pops $10.7\times$ ($10.7{\to}1.0$) and holds $0.960$ raw ($0.998$ de-popped) envelope fidelity where speech denoisers collapse to $0.089$--$0.162$.}
  \label{tab:sota_audio}
  \renewcommand{\arraystretch}{1.08}
  \scriptsize
  \setlength{\tabcolsep}{4.6pt}
  \begin{tabularx}{\textwidth}{@{}>{\raggedright\arraybackslash}X l cccc cc ccc@{}}
    \toprule
    \rowcolor{tblhdr}
    & & \multicolumn{4}{c}{\tblhead{Speech Subset (4 Films)}} & \multicolumn{2}{c}{\tblhead{Music / Amb. (3)}} & \multicolumn{3}{c}{\tblhead{All 7 Films Mean}} \\
    \cmidrule(lr){3-6} \cmidrule(lr){7-8} \cmidrule(l){9-11}
    \rowcolor{tblhdr}
    \tblhead{Method} & \tblhead{Audio Route} & \tblhead{SIG\,$\uparrow$} & \tblhead{BAK\,$\uparrow$} & \tblhead{OVRL\,$\uparrow$} & \tblhead{Env.\,$\uparrow$} & \tblhead{Env.\,$\uparrow$} & \tblhead{Pops\,$\downarrow$} & \tblhead{OVRL\,$\uparrow$} & \tblhead{Env.\,$\uparrow$} & \tblhead{Pops\,$\downarrow$} \\
    \midrule
    \rowcolor{tblsub}
    Input Archival LQ & Raw Optical & 2.407 & 1.946 & 1.858 & 1.000 & 1.000 & 10.7 & 1.528 & 1.000 & 8.6 \\
    \midrule
    Demucs-DNS64~\cite{defossez2020demucs} & Speech-Only & 2.920 & \second{3.712} & 2.593 & \best{0.947} & 0.117 & 157.0 & 2.096 & 0.591 & 87.1 \\
    DeepFilterNet3~\cite{schroter2023deepfilternet} & Speech-Only & \second{3.182} & 3.602 & 2.720 & \second{0.886} & 0.162 & 20.3 & \best{2.286} & 0.576 & 18.9 \\
    VoiceFixer~\cite{liu2022voicefixer} & Speech-Only & 3.152 & 3.568 & \second{2.728} & 0.831 & 0.089 & 11.7 & \second{2.172} & 0.513 & \second{12.0} \\
    \midrule
    OmniVR Raw~\cite{lu2026omnivr} & Joint AV (Raw) & 2.652 & 2.236 & 2.054 & 0.808 & \second{0.656} & \second{11.3} & 1.697 & \second{0.743} & 14.9 \\
    OmniVR +HP200~\cite{lu2026omnivr} & Joint AV (+HP) & 2.700 & 3.083 & 2.197 & 0.793 & 0.654 & 43.3 & 1.882 & 0.733 & 33.9 \\
    \rowcolor{rowhi}
    \ours{} (Unified) & Dual-Route (Gated) & \best{3.237} & \best{3.885} & \best{2.904} & 0.836 & \best{0.960} & \best{1.0} & 2.119 & \best{0.889} & \best{11.7} \\
    \bottomrule
  \end{tabularx}
\end{figure*}

Tables~\ref{tab:sota_visual}--\ref{tab:sota_audio} and Figures~\ref{fig:qual_sota}--\ref{fig:longvideo} report head-to-head comparisons against evaluated public baselines across all $6{,}513$ archival frames (1894--1937).

\paragraph{Visual Perceptual Quality and Cross-Style Fidelity}
Across all seven archival movies ($6{,}513$ frames; Table~\ref{tab:sota_visual}, Fig.~\ref{fig:quant_sota}b), \ours{} raises CLIP-IQA by $+71.3\%$ over public OmniVR~\cite{lu2026omnivr} and wins $7/7$ films cleanly.
Cascading monochrome VSR with frame-wise DDColor~\cite{kang2023ddcolor} trades sharpness for severe chromatic flicker, while shot-reseeded temporal ColorMNet~\cite{yang2024colormnet} dampens drift at the cost of soft textures; independently, all five zero-CLIP NR-IQA metrics confirm \ours{} leads both cascades and OmniVR (MUSIQ $68.95$ vs.\ $46.77$ / $62.03$; Appendix Table~\ref{tab:app_w3_zero_clip_safety}).
Even compared against monochrome-only restorers, \ours{} surpasses Real-ESRGAN and SeedVR2-3B/7B while matching streaming InfVSR~\cite{infvsr2025} within $0.003$ CLIP-IQA ($4/7$ films) despite simultaneously colorizing footage and restoring audio.
Figure~\ref{fig:qual_sota} illustrates how competing archival colorizers diverge across heterogeneous film styles, while grayscale-only restorers naturally retain higher SemLQ and lower NIQE ($10.53$--$11.44$ vs.\ $11.88$).
Specifically, on 2D cel animation (\textit{Finding His Voice}), DDColor bleeds green across clean white paper and OmniVR washes ink brown, whereas daylight-neutral supervision keeps animation backgrounds unstained; on sharp early talkies (\textit{Gus Visser}, \textit{Lambchops}), smooth-region anti-clutter conditioning preserves dark stage velvet and skin folds without waxiness; and on multi-shot subtitled cinema (\textit{Street Angel}), stroke-aware supervision avoids character distortion under motion.

\paragraph{Dual-Route Speech Clarity, Fair-Router Control, \& Music Guard}
On archival soundtracks (Table~\ref{tab:sota_audio}, Fig.~\ref{fig:av_paired}), \ours{} lifts Speech-4 DNSMOS OVRL from $1.858$ to $2.904$ while Music Guard protects all three music/ambience tracks ($0.998$ de-popped Env., $1.0$ vs.\ $10.7$ pops) where speech denoisers collapse envelopes below $0.17$.
Across $113$ out-of-distribution routing tracks ($56$ unseen music + the $57$ Holdout-57 speech clips; Appendix Table~\ref{tab:app_w5_fair_stress}), our semantic--physical gate attains $91.2\%$ routing accuracy without test tuning, suppressing speech-enhancer music damage to lift pooled $56$-music SI-SDR over LQ passthrough ($+8.21$ vs.\ $+7.81$\,dB, $p{=}0.028$)—rescuing OOS-FMA from legacy physical-gate collapse ($+2.11{\to}+7.72$\,dB, tying LQ $+7.85$\,dB while improving LSD on $30/30$ clips) and handling $+6/0$\,dB dialogue+BGM and $30$\,s regime switches under $4$\,s windowed routing ($0.901$ Env.).

\paragraph{Long-Video Temporal \& Boundary Stability (Native vs.\ Common Union Seams)}
Minute-long strips in Figure~\ref{fig:longvideo} verify consistent palette and neutral watermarks across $29$--$35$ chunks, alongside same-timestamp comparisons at OmniVR's $121$-frame seams.
Across native seams, \ours{} cuts mean Seam $\Delta C_b C_r$ by $13.6\times$ relative to public OmniVR ($0.867{\times}$ vs.\ $11.813{\times}$); evaluated strictly on the common union set $\mathcal{B}_{\mathrm{OVR}} \cup \mathcal{B}_{\mathrm{Ours}}$ ($334$ transitions; Appendix Table~\ref{tab:app_seam_indices}), \ours{} still reduces union chroma jumps $4.4\times$ ($6/7$ films), cuts Max $\Delta C$ $4.0\times$, and halves global drift ($0.0059$ vs.\ $0.0108$).
Under $7$-film cluster bootstrap resampling of those $334$ union transitions (cross-film generalization), \ours{} ($8{\times}8$ $\Delta C_b C_r$ $0.287$, CI $[0.148, 0.482]$) remains separated from OmniVR ($[1.087, 2.976]$) and SeedVR2+DDColor ($[3.261, 8.633]$), while showing mild cross-film interval overlap with ColorMNet ($0.470$, cluster CI $[0.327, 0.743]$; pooled transition CIs remain disjoint).

\subsection{Constant-Memory Scaling and Runtime}
\label{sec:scaling}

Figure~\ref{fig:quant_stream}b and Table~\ref{tab:scaling_mini} report per-chunk accelerator footprint across minute-long reels.
Whereas full-sequence bidirectional DiTs overflow $64$\,GB HBM past ${\sim}140$ frames, \ours{} holds strictly flat $O(1)$ HBM across $1{,}800$ frames ($54.89$--$54.99$\,GB at $832{\times}480$, $40.67$\,GB for $32$\,kHz audio with zero pin drift).
In wall-clock runtime across $6{,}513$ frames, one-step and causal monochrome models execute fastest on A100-80GB ($9.9$--$36.4$\,min), public multistep OmniVR requires $50.5$\,min ($2.15$\,fps with CPU offload), and our $28$-step pipeline averages $0.28 / 0.19$\,fps on one Ascend 910B3 NPU ($182 / 270$\,s per $51$\,f chunk, Appendix Table~\ref{tab:app_compute}).

\begin{table}[t]
  \centering
  \caption{\textbf{Peak HBM and runtime scaling across $60$\,s archival reels ($^{\dagger}$with CPU offload; full ledger in Appendix Table~\ref{tab:app_compute}).}}
  \label{tab:scaling_mini}
  \renewcommand{\arraystretch}{1.20}
  \scriptsize
  \setlength{\tabcolsep}{4.0pt}
  \begin{tabularx}{\columnwidth}{@{}>{\raggedright\arraybackslash}X c c l@{}}
    \toprule
    \rowcolor{tblhdr}
    \tblhead{System / Mode} & \tblhead{Throughput} & \tblhead{HBM (GB)} & \tblhead{Scaling} \\
    \midrule
    Full-Seq DiT & \nmark{} & $>64$ & \textcolor{cvprred!85!black}{OOM $>140$\,f} \\
    InfVSR (B\&W) & $11.0$\,fps & $7.8$--$9.7$ & KV Cache \\
    SeedVR2-7B & $2.98$\,fps & $54.7$--$57.6$ & Windowed \\
    OmniVR (22B) & $2.15$\,fps & $36.9^{\dagger}$ & \textcolor{cvprred!85!black}{$121$\,f Flash} \\
    \midrule
    \rowcolor{rowhi}
    \textbf{\ours{} Video} & $0.28 / 0.19$\,fps & $51.1$--$55.0$ & \best{Flat $O(1)$} \\
    \rowcolor{rowhi}
    \textbf{\ours{} Audio} & $242$\,s / $60$\,s & $40.67$ & \best{$0.00$ Drift} \\
    \bottomrule
  \end{tabularx}
\end{table}

\paragraph{Unified Multi-Domain Mastering Behavior}
Evaluating one unified checkpoint across modern degradations, bilingual talking-head speech, hand-drawn animation, and minute-long cinema shows how \ours{}'s visual and acoustic guards compose cleanly offline (without claiming cross-modal lip-sync synergy).
First, unit-guidance daylight neutralization ($\mathcal{L}_{\mathrm{white}}$) prevents warm/magenta casts across both modern photography and neutral animation paper (Figs.~\ref{fig:normal_vsr}, \ref{fig:qual_sota}).
Second, optional 3D post-refinement ($\mathcal{R}_{\mathrm{3D}}$, $\alpha{=}0.35$) provides a bounded zero-CLIP sharpening lever at a modest MSE trade-off ($-0.67$\,dB on Normal-VSR-64), leaving Stage-1 as the fidelity-first visual default.
Third, scene-cut detection paired with $3{\times}17$ locking resets editorial cuts cleanly while preserving flash-free pans, and the physical--semantic gate routes all seven historical tracks accurately ($4/4$ speech, $3/3$ music/ambience).

\section{Ablation Studies and Chromatic Analysis}
\label{sec:ablation}

\subsection{Long-Horizon Stitching \& Mechanism Attribution}
\label{sec:ablation_stream}

\begin{figure*}[!t]
  \centering
  \includegraphics[width=\textwidth]{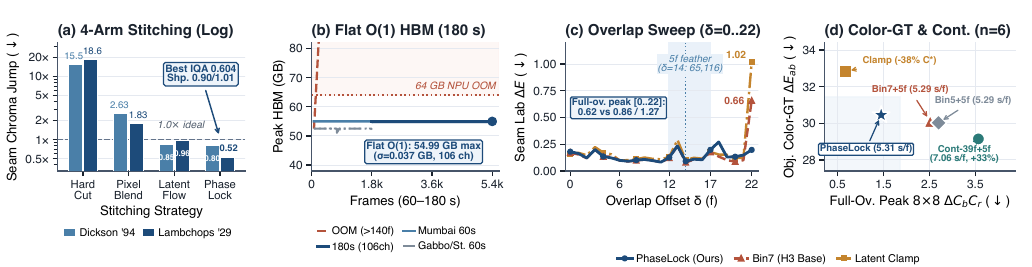}
  \caption{\textbf{Full-width quantitative stitching, $O(1)$ memory, offset-sweep, and controlled Color-GT / Continuum V3.4 verification.}
  \textbf{(a)}~Four-arm seam jump ($0.80/0.52\times$, IQA $0.604$).
  \textbf{(b)}~Flat HBM across $60$\,s and $180$\,s ($54.99$\,GB, $\sigma{=}0.037$\,GB).
  \textbf{(c)}~Overlap $\Delta E$ sweep ($n{=}12$): Bin7/Clamp spike at $\delta{=}22$ ($0.66/1.02$) vs.\ PhaseLock (${\le}0.27$).
  \textbf{(d)}~$6$-video controlled Color-GT ($n{=}6$, identical weights): PhaseLock hits the Pareto knee at $5.31$\,s/f vs.\ Bin7+5f, Bin5+5f, Cont-39f+5f ($7.06$\,s/f, $+33\%$), \& Clamp.}
  \label{fig:quant_stream}
  \vspace{0.18em}
  \begin{minipage}[t]{0.478\textwidth}
    \centering
    \captionof{table}{\textbf{Long-horizon stitching, Color-GT ($n{=}6$), \& $180$\,s checks.} Top: $4$-arm (\textit{Dickson}/\textit{Lambchops}). Mid: Color-GT ($^\dagger$Clamp $-38\%$ $C^*$, $\mathrm{OvPk}\,(/C^*)$, global $C^*r$). Bot: $180$\,s.}
    \label{tab:stream_ablation}
    \renewcommand{\arraystretch}{0.90}
    \scriptsize
    \setlength{\tabcolsep}{1.2pt}
    \begin{tabularx}{\linewidth}{@{}>{\raggedright\arraybackslash}X c c c c@{}}
      \toprule
      \rowcolor{tblhdr}
      \tblhead{Strategy (RGB)} & \tblhead{IQA\,$\uparrow$} & \tblhead{Seam $\Delta C_b C_r$} & \tblhead{Drift ($\times 10^{-3}$)} & \tblhead{Shp.} \\
      \midrule
      Hard Cut & \second{0.45} / \second{0.69} & 15.5 / 18.6$\times$ & 4.9 / 5.0 & 1.09 / 1.13 \\
      Pixel Blend & \second{0.45} / 0.68 & 2.63 / 1.83$\times$ & 6.1 / 4.4 & 0.72 / 0.84 \\
      LatentFlow & 0.43 / \second{0.69} & \second{0.85} / \second{0.96$\times$} & \second{4.8} / \second{4.0} & \best{0.90} / \best{1.00} \\
      \rowcolor{rowhi}
      \textbf{PhaseLock} & \best{0.48} / \best{0.73} & \best{0.80} / \best{0.52$\times$} & \best{1.1} / \best{1.5} & \best{0.90} / \second{1.01} \\
      \midrule
      \rowcolor{tblhdr}
      \tblhead{Color-GT ($n{=}6$, s/f)} & \tblhead{$C^*$\,$\uparrow$} & \tblhead{OvPk\,$(/C^*)$} & \tblhead{Obj.\,GT\,$\downarrow$} & \tblhead{Flow / $C^*r$} \\
      \midrule
      Bin7 Raw ($5.31$) & $6.01$ & $2.55\,(.51)$ & $30.11$ & $2.95 / .36$ \\
      Bin7+5f @12 ($5.29$) & $6.01$ & $2.52\,(.51)$ & $30.11$ & $2.83 / .36$ \\
      Bin5+5f @12 ($5.29$) & \second{$6.25$} & $2.70\,(.41)$ & \second{$30.02$} & $3.31 / \second{.40}$ \\
      Cont-39f+5f ($7.06$) & \best{$7.26$} & $3.57\,(.57)$ & \best{$29.15$} & $3.78 / .33$ \\
      Latent Clamp ($5.24$) & $3.40^\dagger$ & \best{$0.68\,(.22)^\dagger$} & $32.84$ & \best{$1.26^\dagger$}$ / .10$ \\
      \rowcolor{rowhi}
      \textbf{PhaseLock ($5.31$)} & $5.47$ & \second{$1.45\,(.27)$} & $30.45$ & \second{$2.17$}$ / \best{.42}$ \\
      \midrule
      \rowcolor{tblhdr}
      \tblhead{$180$\,s ($5.4\text{k}$\,f)} & \tblhead{HBM} & \tblhead{Seam / Mtch} & \tblhead{Re-Ent $\Delta E$} & \tblhead{Drift\,$\downarrow$} \\
      \midrule
      Cont.\ 180s (m1$\to$m3) & 54.99 & 0.96$\to$0.84 & --- & 0.0206 \\
      Re-Entry Raw & 54.99 & 0.84 / --- & 8.26 (7.35) & \second{0.0084} \\
      \rowcolor{rowhi}
      \textbf{Re-Ent + ShotMem} & 54.99 & 1.61 / \best{4/4} & \best{2.27 (2.20)} & \best{0.0063} \\
      \bottomrule
    \end{tabularx}
  \end{minipage}%
  \hfill
  \begin{minipage}[t]{0.498\textwidth}
    \centering
    \captionof{table}{\textbf{PhaseLock attribution, test units, \& cross-film summary ($832{\times}480$).} Top: $2$-film stride. Mid: $4$-film ($s{=}42$ / $4{\times}3$ seeds). Bot: per-subset independent films vs.\ Bin7 ($^\dagger$Clamp shrinks $C^*$).}
    \label{tab:phaselock_mech}
    \renewcommand{\arraystretch}{1.03}
    \scriptsize
    \setlength{\tabcolsep}{1.5pt}
    \begin{tabularx}{\linewidth}{@{}>{\raggedright\arraybackslash}X c c c c c@{}}
      \toprule
      \rowcolor{tblhdr}
      \tblhead{Arm (Stride / Mode)} & \tblhead{MAE\,$\downarrow$} & \tblhead{RGB / MP4 Ratio} & \tblhead{Drift\,$\downarrow$} & \tblhead{Shp.} & \tblhead{IQA\,$\uparrow$} \\
      \midrule
      $S_v{=}48$, Re-encode (2f) & $0.240$ & $2.106$ / $1.529$ & $0.00426$ & $0.955$ & $0.575$ \\
      $S_v{=}48$, Carry (2f) & $0.240$ & $1.059$ / $1.240$ & $0.00178$ & $0.678$ & $0.609$ \\
      $S_v{=}56$, Carry (2f) & $0.276$ & $7.470$ / $6.180$ & $0.00567$ & $0.580$ & $0.613$ \\
      \midrule
      \rowcolor{tblhdr}
      \tblhead{$S_v{=}51$: Ablation / $4{\times}3$} & \tblhead{Lab $\Delta E$} & \tblhead{RGB / MP4 Ratio} & \tblhead{Drift\,$\downarrow$} & \tblhead{$C^*$} & \tblhead{IQA\,$\uparrow$} \\
      \midrule
      Bin5 $[0]^5{+}[1]^{17}$ (s42) & $0.188$ & $0.872$ / $0.816$ & $0.00214$ & $3.90$ & $0.614$ \\
      No-Shared $\varepsilon$ (s42) & $0.098$ & $0.645$ / $0.899$ & $0.00287$ & $3.90$ & $0.610$ \\
      No-Ramp / No-Fth (s42) & $0.10 / .19$ & $0.70 / 0.82$ RGB & $0.002 / .003$ & $3.92$ & $0.612$ \\
      Bin7 $[0]^7{+}[1]^{15}$ (4f$\times$3) & $0.459$ & $3.964$ / $4.365$ & \best{$0.00308$} & $3.48$ & \best{$0.638$} \\
      Latent Clamp (4f$\times$3) & \second{$0.113$} & $0.615^\dagger$ / $0.716^\dagger$ & $0.00827$ & $3.84$ & $0.589$ \\
      \rowcolor{rowhi}
      \textbf{Full PhaseLock (4f$\times$3)} & \best{$0.092$} & \best{$0.707$} / \best{$0.921$} & \second{$0.00335$} & $3.47$ & \second{$0.629$} \\
      \midrule
      \rowcolor{tblhdr}
      \tblhead{Cross-Film vs.\ Bin7} & \tblhead{RGB Ratio} & \tblhead{MP4 Ratio} & \tblhead{Lab $\Delta E$} & \tblhead{Wins} & \tblhead{Sign $p$} \\
      \midrule
      Archival-4 ($4$f, $3$-sd.\ mn.) & $0.71 / 3.96$ & $0.92 / 4.37$ & $0.09 / 0.46$ & $4/4$ & $0.125$ \\
      Color-GT-6 ($6$f, seed $42$) & $0.79 / 4.63$ & $0.83 / 4.44$ & $0.34 / 1.15$ & $6/6$ & $0.031$ \\
      \rowcolor{rowhi}
      \textbf{Combined-10 Films} & \best{$0.76 / 4.37$} & \best{$0.87 / 4.41$} & \best{$0.24 / 0.87$} & \best{$10/10$} & \best{$0.002$} \\
      \bottomrule
    \end{tabularx}
  \end{minipage}
\end{figure*}

Table~\ref{tab:stream_ablation}, Fig.~\ref{fig:ablation_vis}a, and Fig.~\ref{fig:quant_stream}a isolate PhaseLock against three classical stitching strategies on \textit{Dickson} and \textit{Lambchops}: hard cuts flash $15.5{\times}$--$18.6{\times}$, pixel cross-fading blurs seams ($0.72/0.84$ sharpness), and post-hoc LatentFlow~\cite{lugmayr2022repaint} lowers perceptual quality with $3$--$4\times$ drift, whereas PhaseLock locks seams ($0.80{\times}/0.52{\times}$) while preserving sharpness.

\paragraph{Mechanism Attribution, Color-GT Dynamics, \& Test Units}
Tables~\ref{tab:stream_ablation}--\ref{tab:phaselock_mech} explicitly separate evaluation units: twelve archival pairs ($4$ films $\times$ $3$ seeds) probe within-film sampling stability ($4/4$ film wins, exact sign $p{=}0.125$), combining with six Color-GT videos yields $10/10$ independent-content wins ($p{=}0.00195$) against \textbf{raw} $7$-token binary carry (Bin7), while comparisons against \textbf{feathered} baselines apply strictly to Color-GT ($n{=}6$).
Mechanistically, stride locking ($\mathrm{MAE}{=}0$) and $5$\,f feathering explain mean seam reduction, whereas the $2$-token ramp specifically suppresses overlap-zone and moving-object peaks, and Shared Noise acts as a secondary stabilizer.
At matched archival chroma ($C^* 3.47/3.48$), PhaseLock cuts MP4 jumps $4.74\times$ ($7.55\times$ RGB) and full-overlap peak Lab $\Delta E$ to $0.618$ (vs.\ Bin7 $0.864$ and Clamp $1.268$, $p{\le}0.042$).

Under identical weights on Color-GT (Fig.~\ref{fig:quant_stream}d), PhaseLock outperforms raw Bin7 ($6/6$), matched-feather \textbf{Bin7+5f @12} (where hiding index $\delta{=}14$ leaves the $21{\to}22$ boundary unmasked, doubling global peak $1.97$ vs.\ $0.95$ and losing $6/6$ on $8{\times}8$ $2.52$ vs.\ $1.45$), matched \textbf{Bin5+5f @12} (removing only the $2$-tok ramp worsens $8{\times}8$ and object flow peaks on $6/6$, $p{=}0.031$), and \textbf{Continuum V3.4 $39$\,f} ($+33\%$ cost/frame $7.06$ vs.\ $5.31$\,s/f; even feathered Cont-39f+5f suffers $2.46\times$ higher $8{\times}8$ peak and $1.74\times$ higher object peak on $6/6$, $p{=}0.031$).
Because blind colorizers vary in saturation ($C^* 5.47$ vs.\ $6.01$--$7.26$), we further audit \textbf{chroma-normalized peaks} and \textbf{GT illumination/chroma trajectories} (Table~\ref{tab:stream_ablation}): normalizing by per-video output $C^*$, PhaseLock cuts $\mathrm{OvPk}_{8\times 8}/C^*$ nearly in half ($0.274$ vs.\ Bin7+5f $0.509$ and Cont-39f+5f $0.569$, $6/6$ $p{=}0.031$) and reduces $\mathrm{FlowPk}/C^*$ ($0.424$ vs.\ $0.537/0.570$).
Against Color-GT trajectories, PhaseLock achieves the strongest foreground illumination fidelity among non-desaturating arms ($L^*$ correlation $r{=}0.950$, std ratio $1.05\times$, lowest RMSE $1.10$ vs.\ Bin7+5f $0.945/1.15$ and Cont-39f+5f $0.928/1.22$, whereas Clamp reaches $0.975$ only by collapsing global $C^*$ correlation to $0.101$ and desaturating $37.9\%$).
Moreover, PhaseLock leads global $C^*$ correlation ($0.424$ vs.\ $0.356/0.335$), tracks foreground chroma amplitude near $1.17\times$ (vs.\ Cont-39f's $1.98\times$ overshoot and Clamp's $0.81\times$ over-damping), and reaches lowest whole-frame GT error ($16.53$) and object relative color drift ($5.21$ vs.\ $6.06/5.74$).
While unguided grayscale colorization yields near-zero $(a^*,b^*)$ vector correlation across all arms ($0.055$; $-0.060$ Clamp), PhaseLock stabilizes seams without flattening lighting or global chroma dynamics.

\paragraph{3-Minute Horizon \& Shot Re-Entry Verification}
Across a continuous $180$\,s reel ($5{,}400$\,f, $106$ chunks; Fig.~\ref{fig:quant_stream}b), PhaseLock sustains flat $54.99$\,GB HBM ($\sigma{=}0.037$\,GB) with stable \textit{Mumbai} seam ratios ($0.96{\to}0.84$), substantiating bounded memory rather than arbitrary-horizon semantic invariance.
On a nine-shot $180$\,s sequence containing ${>}100$\,s cutaways, ShotMem reduces re-entry color drift $3.64\times$ ($8.26{\to}2.27$, $4/4$ matches) at the cost of a small localized cut-boundary step ($0.84{\to}1.61$).

\subsection{Chromatic Fidelity vs.\ Vividness Analysis}
\label{sec:chromatic_analysis}

Table~\ref{tab:vivid_ablation} and Figure~\ref{fig:ablation_vis}b decouple saturation preferences from underlying daylight restoration quality across four historical reels.
While public OmniVR exhibits higher average archival chroma than our Stage-1 model ($C^* 7.43$ vs.\ $5.71$), that gap stems from strong classifier-free guidance ($\mathrm{CFG}{=}3.0$ vs.\ $1.0$), noisy conditioning, and the absence of white-balance regularization—yielding vivid casts alongside purple foliage and orange skin bleeds.
Crucially, simply raising inference CFG at test time on our $\mathrm{CFG}{=}1.0$-trained LoRA (T2/T3) proves counterproductive: pushing velocity estimates off-manifold degrades perceptual quality across all four films (dropping CLIP-IQA from $0.765$ to $0.585$ on \textit{Gus Visser} and $0.515$ to $0.425$ on \textit{Great Gabbo}) and doubles inference cost without genuine color richness.

By contrast, zero-cost training-free steering cleanly separates content types at $1.0\times$ inference cost.
Prompt-level guidance (\textbf{T1 VividPrompt}) cleans dark vignette tints on \textit{Lambchops} and \textit{Street Angel}, whereas deterministic perceptual \textbf{Lab Vibrance (T4)} boosts low-saturation reels markedly (\textit{Great Gabbo} $C^* 6.80{\to}8.18$, \textit{Street Angel} $8.11{\to}9.71$) while keeping PhaseLock seams below $0.481\times$.
Equally revealing, ultra-sharp monochrome film (\textit{Gus Visser}) remains anchored near $C^*{\approx}0.64$--$0.82$ across every arm: when clean silver-halide grain lacks spatial degradation cues, the generator conservatively preserves neutral luminance rather than fabricating ungrounded pigments, clarifying why saturation preference is better exposed as a deterministic post-decode control than baked into restoration weights.

\subsection{Visual Guards, Audio Pareto Points, \& OOS Routing}
\label{sec:ablation_components}

\begin{figure*}[!t]
  \centering
  \includegraphics[width=\textwidth]{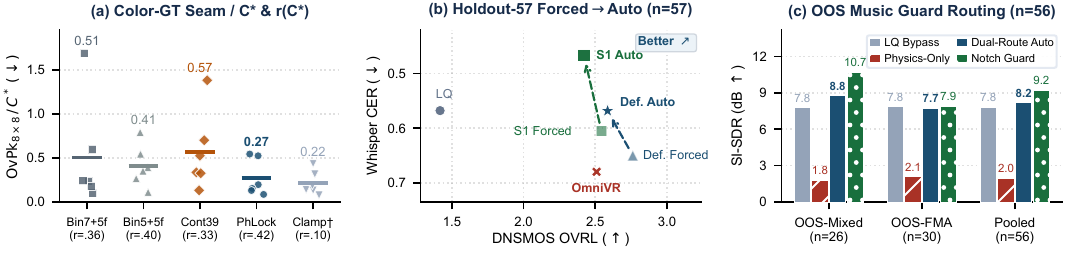}
  \captionsetup{skip=2.5pt}
  \caption{\textbf{Cross-domain synthesis across Color-GT stability, speech Pareto operating points, and unseen music protection.}
  \textbf{(a)}~Individual Color-GT ($n{=}6$) chroma-normalized seam peaks ($\mathrm{OvPk}_{8\times 8}/C^*$) and global $C^*$ trajectory correlation $r(C^*)$: PhaseLock eliminates extreme spikes without Clamp's desaturation collapse.
  \textbf{(b)}~Holdout-57 ($n{=}57$) Forced$\to$Auto dual-route trajectories lower Whisper CER and raise alignment.
  \textbf{(c)}~Out-of-distribution music SI-SDR across $56$ unseen tracks: Dual-Route prevents legacy physical-gate misroute drops.}
  \label{fig:dynamics_audio_pareto}
  \vspace{0.22em}
  \captionof{table}{\textbf{Training-free chromatic vividness ablation (T0--T4) across four archival movies.}
  Ad-hoc CFG (T2/T3) degrades a $\mathrm{CFG}{=}1.0$ model; zero-cost VividPrompt (T1) and Lab vibrance (T4) lift colorized reels, while sharp monochrome \textit{Gus Visser} stays at $C^*{\approx}0.64$--$0.82$.}
  \label{tab:vivid_ablation}
  \renewcommand{\arraystretch}{0.92}
  \scriptsize
  \setlength{\tabcolsep}{5.6pt}
  \begin{tabularx}{\textwidth}{@{}>{\raggedright\arraybackslash}X c cc cc cc cc@{}}
    \toprule
    \rowcolor{tblhdr}
    & & \multicolumn{2}{c}{\tblhead{Gus Visser (14\,s)}} & \multicolumn{2}{c}{\tblhead{Lambchops (14\,s)}} & \multicolumn{2}{c}{\tblhead{Great Gabbo (60\,s)}} & \multicolumn{2}{c}{\tblhead{Street Angel (60\,s)}} \\
    \cmidrule(lr){3-4} \cmidrule(lr){5-6} \cmidrule(lr){7-8} \cmidrule(l){9-10}
    \rowcolor{tblhdr}
    \tblhead{Training-Free Arm} & \tblhead{Cost} & \tblhead{IQA\,$\uparrow$} & \tblhead{Lab $C^*$} & \tblhead{IQA\,$\uparrow$} & \tblhead{Lab $C^*$} & \tblhead{IQA\,$\uparrow$} & \tblhead{Lab $C^*$} & \tblhead{IQA\,$\uparrow$} & \tblhead{Lab $C^*$} \\
    \midrule
    \rowcolor{tblsub}
    T0: Base \ours{} ($\mathrm{CFG}{=}1.0$) & $1.0\times$ & \second{0.765} & 0.64 & \second{0.676} & 4.21 & \second{0.515} & \second{6.80} & \second{0.419} & 8.11 \\
    \midrule
    \rowcolor{rowhi}
    T1: VividPrompt ($\mathrm{CFG}{=}1.0$) & $1.0\times$ & \best{0.767} & 0.64 & \best{0.686} & 4.62 & 0.504 & 6.65 & \best{0.422} & \second{8.64} \\
    T2: EarlyColorCFG ($2.2$, $0.92$) & $2.0\times$ & 0.700 & 0.65 & 0.663 & \best{5.16} & 0.493 & 5.91 & 0.392 & 7.76 \\
    T3: StrongColorCFG ($2.6$, $0.86$) & $2.0\times$ & 0.585 & \best{0.82} & 0.629 & \second{4.96} & 0.425 & 4.42 & 0.378 & 6.42 \\
    \rowcolor{rowhi}
    T4: Base + Perceptual Lab Vibrance & $1.0\times$ & 0.740 & \second{0.73} & 0.668 & \second{4.96} & \best{0.546} & \best{8.18} & 0.412 & \best{9.71} \\
    \bottomrule
  \end{tabularx}
  \vspace{0.14em}
  \begin{minipage}[t]{0.4825\textwidth}
    \centering
    \captionof{table}{\textbf{Dev-14 Pixel-Guard LOO attribution ($n{=}14$; Table~\ref{tab:app_s2_ablation}).}}
    \label{tab:main_visual_guards}
    \renewcommand{\arraystretch}{0.91}
    \scriptsize
    \setlength{\tabcolsep}{2.2pt}
    \begin{tabularx}{\linewidth}{@{}>{\raggedright\arraybackslash}X c c c c@{}}
      \toprule
      \rowcolor{tblhdr}
      \tblhead{Visual Arm} & \tblhead{IQA\,$\uparrow$} & \tblhead{White\,$\downarrow$} & \tblhead{Yellow\,$\downarrow$} & \tblhead{FEdge\%\,$\downarrow$} \\
      \midrule
      \rowcolor{tblsub}
      OmniVR (22B)~\cite{lu2026omnivr} & 0.3223 & 0.0478 & \nmark{} & 16.71\% \\
      Base-S1 (No Guards) & 0.3825 & 0.0548 & 0.0311 & \second{16.52\%} \\
      Base-S1 + $\mathcal{R}_{\mathrm{3D}}$ (0.35) & 0.4078 & 0.0535 & 0.0303 & 17.36\% \\
      \midrule
      $200$-st No-Guards (LOO) & \second{0.4330} & 0.0562 & 0.0313 & 18.05\% \\
      $200$-st w/o $\mathcal{L}_{\mathrm{white}}$ & 0.4258 & 0.0629 & 0.0350 & 17.00\% \\
      $200$-st w/o $\mathcal{L}_{\mathrm{clutter}}$ & \best{0.4372} & 0.0370 & 0.0143 & 17.37\% \\
      $200$-st w/o $\mathcal{L}_{\mathrm{text}}$ & 0.4113 & 0.0350 & 0.0146 & \best{16.19\%} \\
      \midrule
      \ours{}-S1 (Full Guards) & 0.4077 & \second{0.0343} & \second{0.0133} & 16.88\% \\
      \rowcolor{rowhi}
      \textbf{\ours{} (Full + S2)} & 0.4242 & \best{0.0341} & \best{0.0113} & 17.71\% \\
      \bottomrule
    \end{tabularx}
  \end{minipage}%
  \hfill
  \begin{minipage}[t]{0.4825\textwidth}
    \centering
    \captionof{table}{\textbf{Full-71 audio \& OOS guard (Tables~\ref{tab:app_w4_audio}--\ref{tab:app_w5_fair_stress}).}}
    \label{tab:main_audio_control}
    \renewcommand{\arraystretch}{1.04}
    \scriptsize
    \setlength{\tabcolsep}{2.0pt}
    \begin{tabularx}{\linewidth}{@{}>{\raggedright\arraybackslash}X c c c c@{}}
      \toprule
      \rowcolor{tblhdr}
      \tblhead{Full-71 Forced Speech} & \tblhead{OVRL/NISQA\,$\uparrow$} & \tblhead{CER\,$\downarrow$} & \tblhead{STOI\,$\uparrow$} & \tblhead{Al.\,SDR} \\
      \midrule
      OmniVR (Public 22B) & 2.565 / \second{3.007} & 0.642 & 0.682 & $-13.64$ \\
      Ours Audio-S1 (BS-Grid) & 2.547 / 2.131 & \best{0.552} & \best{0.744} & \best{+3.58} \\
      \rowcolor{rowhi}
      \textbf{Ours Default (S1$\to$S2)} & \second{2.778} / 2.893 & \second{0.596} & \second{0.705} & \second{+1.07} \\
      Ours Max-Clean & \best{3.032} / \best{4.190} & 0.773 & 0.636 & $-4.86$ \\
      \midrule
      \rowcolor{tblhdr}
      \tblhead{Music Guard Benchmark} & \tblhead{Sp-4\,$\uparrow$} & \tblhead{All-7\,$\uparrow$} & \tblhead{DP Env} & \tblhead{OOS (Mix/FMA)} \\
      \midrule
      VoiceFixer + Phys.\ Gate & \second{2.728} & \second{2.026} & 0.998 & --- \\
      OmniVR + Phys.\ Gate & 2.186 & 1.716 & 0.998 & --- \\
      \rowcolor{rowhi}
      \textbf{Ours Dual-Route (Auto)} & \best{2.904} & \best{2.126} & \best{0.998} & \best{$+8.77/+7.72$} \\
      \bottomrule
    \end{tabularx}
  \end{minipage}
\end{figure*}

\paragraph{Visual Guard Attribution \& S1--S2 Trade-off}
Matched leave-one-out retrains (Tables~\ref{tab:main_visual_guards}, \ref{tab:app_s2_ablation}) isolate what each pixel guard contributes: $\mathcal{L}_{\mathrm{white}}$ enforces neutral white balance (white casts nearly double without it) and $\mathcal{L}_{\mathrm{clutter}}$ suppresses false texture on smooth skin while aiding PSNR. Conversely, dropping $\mathcal{L}_{\mathrm{text}}$ improves lossless Dev-14 OCR CER at slightly lower sharpness, indicating that $\mathcal{L}_{\mathrm{text}}$ trades slight automated OCR sensitivity for visibly sharper stroke contrast while aligned $22$B OmniVR retains lower aggregate Vision OCR CER. Stage-1 already surpasses baselines in LPIPS and MUSIQ, leaving $\mathcal{R}_{\mathrm{3D}}$ optional.

\paragraph{Audio Operating Points, Routing Scope, \& Provenance}
Tables~\ref{tab:main_audio_control} and~\ref{tab:app_w4_audio} distinguish \textbf{module-level Forced Speech} from \textbf{system-level Full Auto Dual-Route} behavior.
Under Forced Speech, \textbf{Audio-S1} maximizes verbatim fidelity (lowest CER and highest aligned SI-SDR), Max-Clean maximizes no-reference cleanliness at higher hallucination risk, and \textbf{Default} balances both—outperforming OmniVR on Clean-GT Whisper CER, STOI, and SI-SDR while trailing raw LQ/Audio-S1 in proxy CER and proving statistically indistinguishable from OmniVR in blind naturalness ($3.81$ vs.\ $4.10$, $p{\ge}0.26$).
Under Full Auto Dual-Route on Holdout-57, redirecting seven noisy/ambiguous speech clips to Music Guard yields the true end-to-end deployed system outcome: end-to-end CER falls further and STOI/SI-SDR rise, because conservative protection avoids generative distortion on severe outlier inputs.
On non-speech audio, shared physical--semantic routing lifts pooled $56$-music SI-SDR ($+8.21$ vs.\ $+7.81$\,dB LQ, $p{=}0.028$) primarily by eliminating misroute damage on OOS-FMA and OOS-Mixed (Table~\ref{tab:app_w5_fair_stress}), with $0/71$ train-test overlap verified in Appendix~\ref{app:train_protocol}.

\paragraph{Cross-Domain Fidelity Boundaries \& Compute Trade-Offs}
Figure~\ref{fig:dynamics_audio_pareto} synthesizes the three primary cross-domain trade-offs governing deployment across visual and acoustic modalities.
First, on Color-GT sequences (Fig.~\ref{fig:dynamics_audio_pareto}a), normalizing seam peaks by per-clip output saturation confirms that PhaseLock halves local transition transients without dampening natural illumination changes or global chroma dynamics, separating true temporal consistency from flat-gray clamping.
At the same time, near-zero single-frame hue-vector correlation across every unguided arm underscores an intrinsic archival boundary: training-free chunk conditioning prevents temporal drift and preserves scene lighting, whereas predicting exact historical hues from monochrome luminance remains fundamentally ambiguous without external color prompts.
Second, across Holdout-57 speech and out-of-distribution music (Fig.~\ref{fig:dynamics_audio_pareto}b--c), cascading Stage-1 into the partial-noise Audio DiT trades modest verbatim alignment for audible smoothness, while semantic--physical dual routing intercepts harsh spoken outliers and non-speech tracks before generative resynthesis can corrupt harmonic envelopes.
Finally, comparing inference budgets across baselines highlights a clear fidelity--compute spectrum: fast one-step monochrome models excel on clean grayscale restoration, whereas unified audiovisual diffusion trades higher per-frame latency on single-device accelerators for constant $O(1)$ memory across multi-minute archival reels.
In practice, decoupling trajectories keeps overhead modular: disabling the optional 3D post-refiner saves post-decode pass cost when Stage-1 typography suffices, Audio-S1 and Music Guard add negligible compute relative to the video DiT backbone, and PhaseLock runs cleanly within fixed accelerator HBM without sliding-window memory leaks or boundary retraining across arbitrarily long sequences.
Even on severely degraded optical soundtracks with intermittent dropouts, routing via fast frozen AST embeddings and deterministic physical signals avoids costly second-pass resynthesis on musical passages while isolating generative Audio DiT refinement strictly to confirmed spoken segments.
Across benchmarks, residual errors cluster cleanly into three interpretable regimes: (1)~near-clean modern clips exhibit slight 3D VAE reconstruction ceilings in PSNR despite large LPIPS reductions on genuine weather, motion, and compression degradations; (2)~archival animation and clean monochrome talkies illustrate how pixel-space daylight guards prevent synthetic color bleeds while revealing ambiguity on low-noise silver-halide grain; and (3)~densely mixed dialogue-over-music tracks remain harder than isolated music or speech because single-channel routing cannot yet separate simultaneous speakers and instruments without dedicated source separation.
Crucially, because every visual guard, Stage-2 refiner blend, PhaseLock carry mask, ShotMem lookup, and audio routing threshold acts independently at its respective interface, practitioners can disable or retune any single module without invalidating the remaining restoration pipeline.
Quantitatively, $28$-step video denoising dominates runtime ($5.31$\,s/f on Ascend 910B3), whereas Continuum V3.4's $39$-frame overlap incurs $+33\%$ higher cost ($7.06$\,s/f) without preventing boundary spikes, and our Audio-S1/Music Guard cascade adds negligible compute overhead.
Directly coupling PhaseLock's $O(1)$ carry state with causal few-step distillation~\cite{yin2025causvid,wang2026seedvr2,infvsr2025} for sub-second streaming and hybrid-transformer separation~\cite{rouard2023htdemucs,lu2024bsroformer} for simultaneous dialogue-over-music tracks remains straightforward and promising.

\clearpage

\paragraph{Operating-Regime Guidance and Practical Trade-Offs}
Synthesizing all controlled ablations yields three actionable defaults: (i)~deploy visual Stage-1 alone when pixel fidelity, neutral white balance, and legible typography dominate, enabling $\mathcal{R}_{\mathrm{3D}}$ ($\alpha{=}0.35$) only when perceptual contrast is preferred; (ii)~choose Audio-S1 for transcription-critical dialogue versus Default for noise-suppressed naturalness, with Dual-Route shielding music and outlier inputs; and (iii)~apply PhaseLock alone inside continuous shots, reserving ShotMem for multi-cutaway narratives where re-entry color coherence justifies a small cut step.
Two qualitative boundaries remain open: crisp monochrome negatives conservatively anchor luminance ($C^*{\approx}0.64$), while decoupled audiovisual streams shield music ($0.998$ Env.) at lower close-up SyncNet scores ($2.282$ vs.\ $3.569$).

\paragraph{Evaluation Rigor, Provenance, \& Archival Stewardship}
To prevent optimization leakage and over-generalized claims, all refiner blends, acoustic cascade ratios, and gating thresholds were frozen on Dev-14 or archival development tracks prior to running unseen Holdout-57, Full-71, and out-of-distribution audio routing tests.
Every primary claim is cross-checked by independent zero-CLIP quality evaluators~\cite{ke2021musiq,yang2022maniqa,su2020hyperiqa,zhang2020dbcnn,ying2020paq2piq}, zero-DNSMOS speech intelligibility~\cite{taal2011stoi,jensen2016estoi,hu2008fwsegsnr,mittag2021nisqa}, native $1\times$ crop resolution audits, and disjoint test-unit reporting across $4\times 3$ seed stability, Combined-10 raw-prefix wins, and Color-GT ($n{=}6$) trajectories.
Training and evaluation provenance spans verified open corpora—RAISE~\cite{dangnguyen2015raise}, AISHELL-3~\cite{shi2021aishell3}, LibriTTS-R~\cite{koizumi2023librittsr}, CML-TTS~\cite{oliveira2023cmltts}, DNS-Noise~\cite{reddy2021dns}, AudioSet~\cite{gemmeke2017audioset}, and FMA~\cite{defferrard2017fma}—with zero benchmark overlap on OmniVRBench-71 and Archival-7 plus source-disjoint VSR controls.
Finally, for archival stewardship, exposing deterministic Audio-S1, luminance-preserving monochrome, and tonal-notch Music Guard presets ensures viewing masters remain distinguishable from original historical negatives and verbatim audio transcripts.

\section{Conclusion}
\label{sec:conclusion}

We introduced \ours{}, a unified audio-video restoration framework built on Open-H3~\cite{minimax2026openh3} that decouples daylight white-balance supervision, semantic--physical acoustic routing, and training-free $3{\times}17$ phase-locked conditioning.
Without long-video retraining, progressive AdaLN masks and short cosine feathering keep accelerator memory strictly constant across multi-minute reels, suppressing seam chroma flashes across independent archival films and outperforming feathered binary prefixes and longer-context baselines on color-ground-truth sequences while tracking scene illumination dynamics.
Across modern VSR, paired multilingual benchmarks, and unseen audio routing audits, \ours{} establishes a clean, reproducible baseline toward few-step causal distillation and speech-gated cross-modal lip synchronization.

\clearpage
\nobalance
\raggedbottom
\linespread{0.99}\selectfont
\setlength{\dbltextfloatsep}{8pt plus 10pt minus 4pt}
\setlength{\textfloatsep}{7pt plus 8pt minus 3pt}
{\fontsize{6.95}{7.85}\selectfont
\setlength{\bibsep}{0.92pt plus 0.15pt}
\bibliographystyle{plainnat}
\bibliography{references}

\begin{thebibliography}{83}
\providecommand{\natexlab}[1]{#1}
\providecommand{\url}[1]{\texttt{#1}}
\expandafter\ifx\csname urlstyle\endcsname\relax
  \providecommand{\doi}[1]{doi: #1}\else
  \providecommand{\doi}{doi: \begingroup \urlstyle{rm}\Url}\fi

\bibitem[Bai et~al.(2025)Bai, Cai, Chen, Chen, Chen, et~al.]{bai2025qwen3vl}
Shuai Bai, Yuxuan Cai, Ruizhe Chen, Keqin Chen, Xionghui Chen, et~al.
\newblock {Qwen3-VL} technical report.
\newblock \emph{arXiv preprint arXiv:2511.21631}, 2025.

\bibitem[Bar-Tal et~al.(2023)Bar-Tal, Yariv, Lipman, and
  Dekel]{bartal2023multidiffusion}
Omer Bar-Tal, Lior Yariv, Yaron Lipman, and Tali Dekel.
\newblock {MultiDiffusion}: Fusing diffusion paths for controlled image
  generation.
\newblock In \emph{International Conference on Machine Learning (ICML)}, pages
  1737--1752, 2023.

\bibitem[Chan et~al.(2022{\natexlab{a}})Chan, Zhou, Xu, and
  Loy]{chan2022basicvsrpp}
Kelvin C.~K. Chan, Shangchen Zhou, Xiangyu Xu, and Chen~Change Loy.
\newblock {BasicVSR++}: Improving video super-resolution with enhanced
  propagation and alignment.
\newblock In \emph{IEEE/CVF Conference on Computer Vision and Pattern
  Recognition (CVPR)}, 2022{\natexlab{a}}.

\bibitem[Chan et~al.(2022{\natexlab{b}})Chan, Zhou, Xu, and
  Loy]{chan2022realbasicvsr}
Kelvin C.~K. Chan, Shangchen Zhou, Xiangyu Xu, and Chen~Change Loy.
\newblock Investigating tradeoffs in real-world video super-resolution.
\newblock In \emph{IEEE/CVF Conference on Computer Vision and Pattern
  Recognition (CVPR)}, 2022{\natexlab{b}}.

\bibitem[Chen et~al.(2024)Chen, Mart{\'i}~Mons{\'o}, Du, Simchowitz, Tedrake,
  and Sitzmann]{chen2024diffusionforcing}
Boyuan Chen, Diego Mart{\'i}~Mons{\'o}, Yilun Du, Max Simchowitz, Russ Tedrake,
  and Vincent Sitzmann.
\newblock Diffusion forcing: Next-token prediction meets full-sequence
  diffusion.
\newblock In \emph{Advances in Neural Information Processing Systems
  (NeurIPS)}, 2024.

\bibitem[Chen et~al.(2022)Chen, Wang, Chen, Wu, Liu, Chen, Li, Kanda, Yoshioka,
  Xiao, et~al.]{chen2022wavlm}
Sanyuan Chen, Chengyi Wang, Zhengyang Chen, Yu~Wu, Shujie Liu, Zhuo Chen, Jinyu
  Li, Naoyuki Kanda, Takuya Yoshioka, Xiong Xiao, et~al.
\newblock {WavLM}: Large-scale self-supervised pre-training for full stack
  speech processing.
\newblock \emph{IEEE Journal of Selected Topics in Signal Processing}, 2022.

\bibitem[Chung and Zisserman(2017)]{Chung2016OutOfTime}
Joon~Son Chung and Andrew Zisserman.
\newblock Out of time: Automated lip sync in the wild.
\newblock In \emph{Computer Vision -- ACCV 2016 Workshops}, pages 251--263.
  Springer, 2017.
\newblock \doi{10.1007/978-3-319-54427-4_19}.

\bibitem[Dang-Nguyen et~al.(2015)Dang-Nguyen, Pasquini, Conotter, and
  Boato]{dangnguyen2015raise}
Duc-Tien Dang-Nguyen, Cecilia Pasquini, Valentina Conotter, and Giulia Boato.
\newblock {RAISE}: A raw images dataset for digital image forensics.
\newblock In \emph{ACM Multimedia Systems Conference (MMSys)}, 2015.
\newblock \doi{10.1145/2713168.2713194}.

\bibitem[Defferrard et~al.(2017)Defferrard, Benzi, Vandergheynst, and
  Bresson]{defferrard2017fma}
Micha{\"e}l Defferrard, Kirell Benzi, Pierre Vandergheynst, and Xavier Bresson.
\newblock {FMA}: A dataset for music analysis.
\newblock In \emph{International Society for Music Information Retrieval
  Conference (ISMIR)}, 2017.

\bibitem[D{\'e}fossez et~al.(2020)D{\'e}fossez, Synnaeve, and
  Adi]{defossez2020demucs}
Alexandre D{\'e}fossez, Gabriel Synnaeve, and Yossi Adi.
\newblock Real time speech enhancement in the waveform domain.
\newblock In \emph{Interspeech}, 2020.

\bibitem[D{\'e}fossez et~al.(2023)D{\'e}fossez, Copet, Synnaeve, and
  Adi]{defossez2023encodec}
Alexandre D{\'e}fossez, Jade Copet, Gabriel Synnaeve, and Yossi Adi.
\newblock High fidelity neural audio compression.
\newblock \emph{Transactions on Machine Learning Research (TMLR)}, 2023.

\bibitem[Ding et~al.(2022)Ding, Ma, Wang, and Simoncelli]{ding2022dists}
Keyan Ding, Kede Ma, Shiqi Wang, and Eero~P. Simoncelli.
\newblock Image quality assessment: Unifying structure and texture similarity.
\newblock \emph{IEEE Transactions on Pattern Analysis and Machine Intelligence
  (TPAMI)}, 2022.

\bibitem[Esser et~al.(2024)Esser, Kulal, Blattmann, Entezari, M{\"u}ller,
  Saini, Levi, Lorenz, Sauer, Boesel, Podell, Dockhorn, English, Lacey,
  Goodwin, Marek, and Rombach]{esser2024sd3}
Patrick Esser, Sumith Kulal, Andreas Blattmann, Rahim Entezari, Jonas
  M{\"u}ller, Harry Saini, Yam Levi, Dominik Lorenz, Axel Sauer, Frederic
  Boesel, Dustin Podell, Tim Dockhorn, Zion English, Kyle Lacey, Alex Goodwin,
  Yannik Marek, and Robin Rombach.
\newblock Scaling rectified flow transformers for high-resolution image
  synthesis.
\newblock In \emph{International Conference on Machine Learning (ICML)}, 2024.

\bibitem[Gemmeke et~al.(2017)Gemmeke, Ellis, Freedman, Jansen, Lawrence, Moore,
  Plakal, and Ritter]{gemmeke2017audioset}
Jort~F. Gemmeke, Daniel P.~W. Ellis, Dylan Freedman, Aren Jansen, Wade
  Lawrence, R.~Channing Moore, Manoj Plakal, and Marvin Ritter.
\newblock Audio set: An ontology and human-labeled dataset for audio events.
\newblock In \emph{IEEE International Conference on Acoustics, Speech and
  Signal Processing (ICASSP)}, 2017.
\newblock \doi{10.1109/ICASSP.2017.7952261}.

\bibitem[Gong et~al.(2021)Gong, Chung, and Glass]{gong2021ast}
Yuan Gong, Yu-An Chung, and James Glass.
\newblock {AST}: Audio spectrogram transformer.
\newblock In \emph{Interspeech}, pages 571--575, 2021.
\newblock \doi{10.21437/Interspeech.2021-698}.

\bibitem[HaCohen et~al.(2026)HaCohen, Brazowski, Chiprut, Bitterman, Kvochko,
  Berkowitz, et~al.]{haCohen2026ltx2}
Yoav HaCohen, Benny Brazowski, Nisan Chiprut, Yaki Bitterman, Andrew Kvochko,
  Avishai Berkowitz, et~al.
\newblock {LTX-2}: Efficient joint audio-visual foundation model.
\newblock \emph{arXiv preprint arXiv:2601.03233}, 2026.

\bibitem[He and Liu(2026)]{he2026form}
Zihao He and Songhua Liu.
\newblock Flow-map distillation on relation manifolds for image restoration.
\newblock In \emph{ACM International Conference on Multimedia (ACM MM)}, 2026.

\bibitem[He et~al.(2025)He, Zhang, Hu, Shen, and Zhang]{he2025buff}
Zihao He, Shengchuan Zhang, Runze Hu, Yunhang Shen, and Yan Zhang.
\newblock {BUFF}: Bayesian uncertainty guided diffusion probabilistic model for
  single image super-resolution.
\newblock In \emph{AAAI Conference on Artificial Intelligence (AAAI)}, 2025.

\bibitem[He et~al.(2026)He, Wu, Wang, and Liu]{he2026bend}
Zihao He, Yunfeng Wu, Xinchao Wang, and Songhua Liu.
\newblock Bend the basics: Degradation-aware deformable tokenization for
  all-in-one image restoration.
\newblock In \emph{International Conference on Machine Learning (ICML)}, 2026.

\bibitem[Ho et~al.(2020)Ho, Jain, and Abbeel]{ho2020ddpm}
Jonathan Ho, Ajay Jain, and Pieter Abbeel.
\newblock Denoising diffusion probabilistic models.
\newblock In \emph{Advances in Neural Information Processing Systems
  (NeurIPS)}, 2020.

\bibitem[Hu et~al.(2022)Hu, Shen, Wallis, Allen-Zhu, Li, Wang, Wang, and
  Chen]{hu2022lora}
Edward~J. Hu, Yelong Shen, Phillip Wallis, Zeyuan Allen-Zhu, Yuanzhi Li, Shean
  Wang, Lu~Wang, and Weizhu Chen.
\newblock {LoRA}: Low-rank adaptation of large language models.
\newblock In \emph{International Conference on Learning Representations
  (ICLR)}, 2022.

\bibitem[Hu and Loizou(2008)]{hu2008fwsegsnr}
Yi~Hu and Philipos~C. Loizou.
\newblock Evaluation of objective quality measures for speech enhancement.
\newblock \emph{IEEE Transactions on Audio, Speech, and Language Processing},
  16\penalty0 (1):\penalty0 229--238, 2008.
\newblock \doi{10.1109/TASL.2007.911054}.

\bibitem[Iizuka and Simo-Serra(2019)]{iizuka2019deepremaster}
Satoshi Iizuka and Edgar Simo-Serra.
\newblock {DeepRemaster}: Temporal source-reference attention networks for
  comprehensive video enhancement.
\newblock \emph{ACM Transactions on Graphics (SIGGRAPH Asia)}, 2019.

\bibitem[Jensen and Taal(2016)]{jensen2016estoi}
Jesper Jensen and Cees~H. Taal.
\newblock An algorithm for predicting the intelligibility of speech masked by
  modulated noise maskers.
\newblock \emph{IEEE/ACM Transactions on Audio, Speech, and Language
  Processing}, 24\penalty0 (11):\penalty0 2009--2022, 2016.
\newblock \doi{10.1109/TASLP.2016.2585878}.

\bibitem[Kang et~al.(2023)Kang, Yang, Ouyang, Ren, Li, and
  Xie]{kang2023ddcolor}
Xiaoyang Kang, Tao Yang, Wenqi Ouyang, Peiran Ren, Lingzhi Li, and Xuansong
  Xie.
\newblock {DDColor}: Towards photo-realistic image colorization via dual
  decoders.
\newblock In \emph{IEEE/CVF International Conference on Computer Vision
  (ICCV)}, 2023.

\bibitem[Ke et~al.(2021)Ke, Wang, Wang, Milanfar, and Yang]{ke2021musiq}
Junjie Ke, Qifei Wang, Yilin Wang, Peyman Milanfar, and Feng Yang.
\newblock {MUSIQ}: Multi-scale image quality transformer.
\newblock In \emph{IEEE/CVF International Conference on Computer Vision
  (ICCV)}, 2021.
\newblock \doi{10.1109/ICCV48922.2021.00510}.

\bibitem[Kim et~al.(2024)Kim, Kang, Choi, and Han]{kim2024fifo}
Jihwan Kim, Junoh Kang, Jinyoung Choi, and Bohyung Han.
\newblock {FIFO-Diffusion}: Generating infinite videos from text without
  training.
\newblock In \emph{Advances in Neural Information Processing Systems
  (NeurIPS)}, 2024.

\bibitem[Koizumi et~al.(2023{\natexlab{a}})Koizumi, Zen, Karita, Ding, Yatabe,
  Morioka, Bacchiani, Zhang, Han, and Bapna]{koizumi2023librittsr}
Yuma Koizumi, Heiga Zen, Shigeki Karita, Yifan Ding, Kohei Yatabe, Nobuyuki
  Morioka, Michiel Bacchiani, Yu~Zhang, Wei Han, and Ankur Bapna.
\newblock {LibriTTS-R}: A restored multi-speaker text-to-speech corpus.
\newblock In \emph{Interspeech}, 2023{\natexlab{a}}.
\newblock \doi{10.21437/Interspeech.2023-1584}.

\bibitem[Koizumi et~al.(2023{\natexlab{b}})Koizumi, Zen, Karita, Ding, Yatabe,
  Morioka, Zhang, Han, Bapna, and Bacchiani]{koizumi2023miipher}
Yuma Koizumi, Heiga Zen, Shigeki Karita, Yifan Ding, Kohei Yatabe, Nobuyuki
  Morioka, Yu~Zhang, Wei Han, Ankur Bapna, and Michiel Bacchiani.
\newblock {Miipher}: A robust speech restoration model integrating
  self-supervised speech and text representations.
\newblock In \emph{IEEE Workshop on Applications of Signal Processing to Audio
  and Acoustics (WASPAA)}, 2023{\natexlab{b}}.
\newblock \doi{10.1109/WASPAA58266.2023.10248089}.

\bibitem[Kong et~al.(2020)Kong, Kim, and Bae]{kong2020hifigan}
Jungil Kong, Jaehyeon Kim, and Jaekyoung Bae.
\newblock {HiFi-GAN}: Generative adversarial networks for efficient and high
  fidelity speech synthesis.
\newblock In \emph{Advances in Neural Information Processing Systems
  (NeurIPS)}, 2020.

\bibitem[Lee et~al.(2023)Lee, Ping, Ginsburg, Catanzaro, and
  Yoon]{lee2023bigvgan}
Sang-gil Lee, Wei Ping, Boris Ginsburg, Bryan Catanzaro, and Sungroh Yoon.
\newblock {BigVGAN}: A universal neural vocoder with large-scale training.
\newblock In \emph{International Conference on Learning Representations
  (ICLR)}, 2023.

\bibitem[Li et~al.(2022)Li, Liu, Hu, Wu, Lv, and Peng]{li2022airnet}
Boyun Li, Xiao Liu, Peng Hu, Zhongqin Wu, Jiancheng Lv, and Xi~Peng.
\newblock All-in-one image restoration for unknown corruption.
\newblock In \emph{IEEE/CVF Conference on Computer Vision and Pattern
  Recognition (CVPR)}, 2022.
\newblock \doi{10.1109/CVPR52688.2022.01693}.

\bibitem[Liang et~al.(2022)Liang, Fan, Xiang, Ranjan, Ilg, Green, Cao, Zhang,
  Timofte, and Van~Gool]{liang2022rvrt}
Jingyun Liang, Yuchen Fan, Xiaoyu Xiang, Rakesh Ranjan, Eddy Ilg, Simon Green,
  Jiezhang Cao, Kai Zhang, Radu Timofte, and Luc Van~Gool.
\newblock Recurrent video restoration transformer with guided deformable
  attention.
\newblock In \emph{Advances in Neural Information Processing Systems
  (NeurIPS)}, 2022.
\newblock \doi{10.52202/068431-0028}.

\bibitem[Lin et~al.(2024)Lin, He, Chen, Lyu, Dai, Yu, Qiao, Ouyang, and
  Dong]{lin2024diffbir}
Xinqi Lin, Jingwen He, Ziyan Chen, Zhaoyang Lyu, Bo~Dai, Fanghua Yu, Yu~Qiao,
  Wanli Ouyang, and Chao Dong.
\newblock {DiffBIR}: Toward blind image restoration with generative diffusion
  prior.
\newblock In \emph{European Conference on Computer Vision (ECCV)}, 2024.

\bibitem[Lipman et~al.(2023)Lipman, Chen, Ben-Hamu, Nickel, and
  Le]{lipman2023flow}
Yaron Lipman, Ricky T.~Q. Chen, Heli Ben-Hamu, Maximilian Nickel, and Matt Le.
\newblock Flow matching for generative modeling.
\newblock In \emph{International Conference on Learning Representations
  (ICLR)}, 2023.

\bibitem[Liu et~al.(2022)Liu, Liu, Kong, Tian, Zhao, Wang, Huang, and
  Wang]{liu2022voicefixer}
Haohe Liu, Xubo Liu, Qiuqiang Kong, Qiao Tian, Yan Zhao, DeLiang Wang,
  Chuanzeng Huang, and Yuxuan Wang.
\newblock {VoiceFixer}: A unified framework for high-fidelity speech
  restoration.
\newblock In \emph{Interspeech}, 2022.

\bibitem[Liu et~al.(2024)Liu, Chen, Tian, Wang, and Plumbley]{liu2024audiosr}
Haohe Liu, Ke~Chen, Qiao Tian, Wenwu Wang, and Mark~D. Plumbley.
\newblock {AudioSR}: Versatile audio super-resolution at scale.
\newblock In \emph{IEEE International Conference on Acoustics, Speech and
  Signal Processing (ICASSP)}, 2024.
\newblock \doi{10.1109/ICASSP48485.2024.10447246}.

\bibitem[Liu et~al.(2023)Liu, Gong, and Liu]{liu2023rectified}
Xingchao Liu, Chengyue Gong, and Qiang Liu.
\newblock Flow straight and fast: Learning to generate and transfer data with
  rectified flow.
\newblock In \emph{International Conference on Learning Representations
  (ICLR)}, 2023.

\bibitem[Lu et~al.(2024)Lu, Wang, Kong, and Hung]{lu2024bsroformer}
Wei-Tsung Lu, Ju-Chiang Wang, Qiuqiang Kong, and Yun-Ning Hung.
\newblock Music source separation with band-split {RoPE} transformer.
\newblock In \emph{IEEE International Conference on Acoustics, Speech and
  Signal Processing (ICASSP)}, 2024.

\bibitem[Lu et~al.(2026)Lu, Fan, Huang, Zhong, Zhang, Fu, and
  Zha]{lu2026omnivr}
Xin Lu, Zihao Fan, Jie Huang, Mingchen Zhong, Hexin Zhang, Xueyang Fu, and
  Zheng-Jun Zha.
\newblock {OmniVR}: Audio-video conditional generation for archival footage
  restoration.
\newblock \emph{arXiv preprint arXiv:2608.04224}, 2026.

\bibitem[Lugmayr et~al.(2022)Lugmayr, Danelljan, Romero, Yu, Timofte, and
  Van~Gool]{lugmayr2022repaint}
Andreas Lugmayr, Martin Danelljan, Andres Romero, Fisher Yu, Radu Timofte, and
  Luc Van~Gool.
\newblock {RePaint}: Inpainting using denoising diffusion probabilistic models.
\newblock In \emph{IEEE/CVF Conference on Computer Vision and Pattern
  Recognition (CVPR)}, 2022.

\bibitem[Mao et~al.(2025)Mao, Luo, Zhong, Chen, Zhang, and
  Wang]{mao2025mambaofr}
Yudong Mao, Hao Luo, Zhiwei Zhong, Peilin Chen, Zhijiang Zhang, and Shiqi Wang.
\newblock Making old film great again: Degradation-aware state space model for
  old film restoration.
\newblock In \emph{IEEE/CVF Conference on Computer Vision and Pattern
  Recognition (CVPR)}, 2025.

\bibitem[{MiniMaxAI}(2026)]{minimax2026openh3}
{MiniMaxAI}.
\newblock {MiniMax-H3}: Open-weight omni-modal generative model.
\newblock Hugging Face Model Repository,
  \url{https://huggingface.co/MiniMaxAI/MiniMax-H3}, 2026.

\bibitem[Mittag et~al.(2021)Mittag, Naderi, Chehadi, and
  M{\"o}ller]{mittag2021nisqa}
Gabriel Mittag, Babak Naderi, Assmaa Chehadi, and Sebastian M{\"o}ller.
\newblock {NISQA}: A deep {CNN}-self-attention model for multidimensional
  speech quality prediction with crowdsourced datasets.
\newblock In \emph{Interspeech}, 2021.
\newblock \doi{10.21437/Interspeech.2021-299}.

\bibitem[Mittal et~al.(2013)Mittal, Soundararajan, and Bovik]{mittal2013niqe}
Anish Mittal, Rajiv Soundararajan, and Alan~C. Bovik.
\newblock Making a ``completely blind'' image quality analyzer.
\newblock \emph{IEEE Signal Processing Letters}, 2013.

\bibitem[Oliveira et~al.(2023)Oliveira, Casanova, Candido~Junior, Soares, and
  Galv{\~a}o~Filho]{oliveira2023cmltts}
Frederico~S. Oliveira, Edresson Casanova, Arnaldo Candido~Junior, Anderson~S.
  Soares, and Arlindo~R. Galv{\~a}o~Filho.
\newblock {CML-TTS}: A multilingual dataset for speech synthesis in
  low-resource languages.
\newblock In \emph{Text, Speech, and Dialogue (TSD), LNCS}, 2023.
\newblock \doi{10.1007/978-3-031-40498-6_17}.

\bibitem[Oquab et~al.(2024)Oquab, Darcet, Moutakanni, Vo, Szafraniec, Khalidov,
  Fernandez, Haziza, Massa, El-Nouby, Assran, Ballas, Galuba, Howes, Huang, Li,
  Misra, Rabbat, Sharma, Synnaeve, Xu, Jegou, Mairal, Labatut, Joulin, and
  Bojanowski]{oquab2024dinov2}
Maxime Oquab, Timoth{\'e}e Darcet, Th{\'e}o Moutakanni, Huy Vo, Marc
  Szafraniec, Vasil Khalidov, Pierre Fernandez, Daniel Haziza, Francisco Massa,
  Alaaeldin El-Nouby, Mahmoud Assran, Nicolas Ballas, Wojciech Galuba, Russell
  Howes, Po-Yao Huang, Shang-Wen Li, Ishan Misra, Michael Rabbat, Vasu Sharma,
  Gabriel Synnaeve, Hu~Xu, Herv{\'e} Jegou, Julien Mairal, Patrick Labatut,
  Armand Joulin, and Piotr Bojanowski.
\newblock {DINOv2}: Learning robust visual features without supervision.
\newblock \emph{Transactions on Machine Learning Research (TMLR)}, 2024.
\newblock arXiv:2304.07193.

\bibitem[Peebles and Xie(2023)]{peebles2023dit}
William Peebles and Saining Xie.
\newblock Scalable diffusion models with transformers.
\newblock In \emph{IEEE/CVF International Conference on Computer Vision
  (ICCV)}, 2023.

\bibitem[Potlapalli et~al.(2023)Potlapalli, Zamir, Khan, and
  Khan]{potlapalli2023promptir}
Vaishnav Potlapalli, Syed~Waqas Zamir, Salman~H. Khan, and Fahad~Shahbaz Khan.
\newblock {PromptIR}: Prompting for all-in-one image restoration.
\newblock In \emph{Advances in Neural Information Processing Systems
  (NeurIPS)}, 2023.

\bibitem[Qiu et~al.(2024)Qiu, Xia, Zhang, He, Wang, Shan, and
  Liu]{qiu2024freenoise}
Haonan Qiu, Menghan Xia, Yong Zhang, Yingqing He, Xintao Wang, Ying Shan, and
  Ziwei Liu.
\newblock {FreeNoise}: Tuning-free longer video diffusion via noise
  rescheduling.
\newblock In \emph{International Conference on Learning Representations
  (ICLR)}, 2024.

\bibitem[Radford et~al.(2023)Radford, Kim, Xu, Brockman, McLeavey, and
  Sutskever]{radford2023whisper}
Alec Radford, Jong~Wook Kim, Tao Xu, Greg Brockman, Christine McLeavey, and
  Ilya Sutskever.
\newblock Robust speech recognition via large-scale weak supervision.
\newblock In \emph{International Conference on Machine Learning (ICML)}, 2023.

\bibitem[Reddy et~al.(2021)Reddy, Dubey, Koishida, Nair, Gopal, Cutler, Braun,
  Gamper, Aichner, and Srinivasan]{reddy2021dns}
Chandan K.~A. Reddy, Harishchandra Dubey, Kazuhito Koishida, Arun Nair, Vishak
  Gopal, Ross Cutler, Sebastian Braun, Hannes Gamper, Robert Aichner, and
  Sriram Srinivasan.
\newblock {INTERSPEECH} 2021 deep noise suppression challenge.
\newblock In \emph{Interspeech}, 2021.
\newblock \doi{10.21437/Interspeech.2021-1609}.

\bibitem[Reddy et~al.(2022)Reddy, Gopal, and Cutler]{reddy2022dnsmos}
Chandan K.~A. Reddy, Vishak Gopal, and Ross Cutler.
\newblock {DNSMOS P.835}: A non-intrusive perceptual objective speech quality
  metric to evaluate noise suppressors.
\newblock In \emph{IEEE International Conference on Acoustics, Speech and
  Signal Processing (ICASSP)}, 2022.

\bibitem[Richter et~al.(2023)Richter, Welker, Lemercier, Lay, and
  Gerkmann]{richter2023sgmse}
Julius Richter, Simon Welker, Jean-Marie Lemercier, Bunlong Lay, and Timo
  Gerkmann.
\newblock Speech enhancement and dereverberation with diffusion-based
  generative models.
\newblock \emph{IEEE/ACM Transactions on Audio, Speech, and Language
  Processing}, 2023.
\newblock \doi{10.1109/TASLP.2023.3285241}.

\bibitem[Rombach et~al.(2022)Rombach, Blattmann, Lorenz, Esser, and
  Ommer]{rombach2022ldm}
Robin Rombach, Andreas Blattmann, Dominik Lorenz, Patrick Esser, and Bj{\"o}rn
  Ommer.
\newblock High-resolution image synthesis with latent diffusion models.
\newblock In \emph{IEEE/CVF Conference on Computer Vision and Pattern
  Recognition (CVPR)}, 2022.

\bibitem[Rouard et~al.(2023)Rouard, Massa, and
  D{\'e}fossez]{rouard2023htdemucs}
Simon Rouard, Francisco Massa, and Alexandre D{\'e}fossez.
\newblock Hybrid transformers for music source separation.
\newblock In \emph{IEEE International Conference on Acoustics, Speech and
  Signal Processing (ICASSP)}, 2023.
\newblock \doi{10.1109/ICASSP49357.2023.10096956}.

\bibitem[Schr{\"o}ter et~al.(2023)Schr{\"o}ter, Rosenkranz, Escalante-B., and
  Maier]{schroter2023deepfilternet}
Hendrik Schr{\"o}ter, Tobias Rosenkranz, Alberto~N. Escalante-B., and Andreas
  Maier.
\newblock {DeepFilterNet}: Perceptually motivated real-time speech enhancement.
\newblock In \emph{Interspeech}, 2023.

\bibitem[Shi et~al.(2021)Shi, Bu, Xu, Zhang, and Li]{shi2021aishell3}
Yao Shi, Hui Bu, Xin Xu, Shaoji Zhang, and Ming Li.
\newblock {AISHELL-3}: A multi-speaker {M}andarin {TTS} corpus.
\newblock In \emph{Interspeech}, 2021.
\newblock \doi{10.21437/Interspeech.2021-755}.

\bibitem[Su et~al.(2020)Su, Yan, Zhu, Zhang, Ge, Sun, and
  Zhang]{su2020hyperiqa}
Shaolin Su, Qingsen Yan, Yu~Zhu, Cheng Zhang, Xin Ge, Jinqiu Sun, and Yanning
  Zhang.
\newblock Blindly assess image quality in the wild guided by a self-adaptive
  hyper network.
\newblock In \emph{IEEE/CVF Conference on Computer Vision and Pattern
  Recognition (CVPR)}, 2020.
\newblock \doi{10.1109/CVPR42600.2020.00372}.

\bibitem[Sun et~al.(2025)Sun, Wu, Ma, Liu, Yi, and Zhang]{sun2025pisasr}
Lingchen Sun, Rongyuan Wu, Zhiyuan Ma, Shuaizheng Liu, Qiaosi Yi, and Lei
  Zhang.
\newblock Pixel-level and semantic-level adjustable super-resolution: A
  dual-{LoRA} approach.
\newblock In \emph{IEEE/CVF Conference on Computer Vision and Pattern
  Recognition (CVPR)}, 2025.

\bibitem[Taal et~al.(2011)Taal, Hendriks, Heusdens, and Jensen]{taal2011stoi}
Cees~H. Taal, Richard~C. Hendriks, Richard Heusdens, and Jesper Jensen.
\newblock An algorithm for intelligibility prediction of time--frequency
  weighted noisy speech.
\newblock \emph{IEEE Transactions on Audio, Speech, and Language Processing},
  19\penalty0 (7):\penalty0 2125--2136, 2011.
\newblock \doi{10.1109/TASL.2011.2114881}.

\bibitem[Wan et~al.(2022)Wan, Zhang, Chen, and Liao]{wan2022oldfilm}
Ziyu Wan, Bo~Zhang, Dongdong Chen, and Jing Liao.
\newblock Bringing old films back to life.
\newblock In \emph{IEEE/CVF Conference on Computer Vision and Pattern
  Recognition (CVPR)}, 2022.

\bibitem[{Wan Team} et~al.(2025){Wan Team}, Wang, Ai, Wen, Mao,
  et~al.]{wan2025wan21}
{Wan Team}, Ang Wang, Baole Ai, Bin Wen, Chaojie Mao, et~al.
\newblock {Wan}: Open and advanced large-scale video generative models.
\newblock \emph{arXiv preprint arXiv:2503.20314}, 2025.

\bibitem[Wang et~al.(2023{\natexlab{a}})Wang, Chan, and Loy]{wang2023clipiqa}
Jianyi Wang, Kelvin C.~K. Chan, and Chen~Change Loy.
\newblock Exploring {CLIP} for assessing the look and feel of images.
\newblock In \emph{AAAI Conference on Artificial Intelligence},
  2023{\natexlab{a}}.

\bibitem[Wang et~al.(2025)Wang, Lin, Wei, Zhao, Yang, Loy, and
  Jiang]{wang2025seedvr}
Jianyi Wang, Zhijie Lin, Meng Wei, Yang Zhao, Ceyuan Yang, Chen~Change Loy, and
  Lu~Jiang.
\newblock {SeedVR}: Seeding infinity in diffusion transformer towards generic
  video restoration.
\newblock In \emph{IEEE/CVF Conference on Computer Vision and Pattern
  Recognition (CVPR)}, 2025.

\bibitem[Wang et~al.(2026)Wang, Lin, Lin, Ren, Wei, Yue, Zhou, Chen, Zhao,
  Yang, Xiao, Loy, and Jiang]{wang2026seedvr2}
Jianyi Wang, Shanchuan Lin, Zhijie Lin, Yuxi Ren, Meng Wei, Zongsheng Yue,
  Shangchen Zhou, Hao Chen, Yang Zhao, Ceyuan Yang, Xuefeng Xiao, Chen~Change
  Loy, and Lu~Jiang.
\newblock {SeedVR2}: One-step video restoration via diffusion adversarial
  post-training.
\newblock In \emph{International Conference on Learning Representations
  (ICLR)}, 2026.

\bibitem[Wang et~al.(2021)Wang, Xie, Dong, and Shan]{wang2021realesrgan}
Xintao Wang, Liangbin Xie, Chao Dong, and Ying Shan.
\newblock {Real-ESRGAN}: Training real-world blind super-resolution with pure
  synthetic data.
\newblock In \emph{IEEE/CVF International Conference on Computer Vision
  Workshops (ICCVW)}, 2021.

\bibitem[Wang et~al.(2023{\natexlab{b}})Wang, Cornell, Choi, Lee, Kim, and
  Watanabe]{wang2023tfgridnet}
Zhong-Qiu Wang, Samuele Cornell, Shukjae Choi, Younglo Lee, Byeong-Yeol Kim,
  and Shinji Watanabe.
\newblock {TF-GridNet}: Integrating full- and sub-band modeling for speech
  separation.
\newblock \emph{IEEE/ACM Transactions on Audio, Speech, and Language
  Processing}, 2023{\natexlab{b}}.

\bibitem[Wang et~al.(2003)Wang, Simoncelli, and Bovik]{wang2003msssim}
Zhou Wang, Eero~P. Simoncelli, and Alan~C. Bovik.
\newblock Multiscale structural similarity for image quality assessment.
\newblock In \emph{Asilomar Conference on Signals, Systems and Computers},
  2003.
\newblock \doi{10.1109/ACSSC.2003.1292216}.

\bibitem[Xie et~al.(2025)Xie, Liu, Zhou, Zhao, Zhou, Zhang, Zhang, Yang, Yang,
  and Tai]{xie2025star}
Rui Xie, Yinhong Liu, Penghao Zhou, Chen Zhao, Jun Zhou, Kai Zhang, Zhenyu
  Zhang, Jian Yang, Zhenheng Yang, and Ying Tai.
\newblock {STAR}: Spatial-temporal augmentation with text-to-video models for
  real-world video super-resolution.
\newblock In \emph{IEEE/CVF International Conference on Computer Vision
  (ICCV)}, 2025.
\newblock \doi{10.1109/ICCV51701.2025.01589}.

\bibitem[Yang et~al.(2022)Yang, Wu, Shi, Lao, Gong, Cao, Wang, and
  Yang]{yang2022maniqa}
Sidi Yang, Tianhe Wu, Shuwei Shi, Shanshan Lao, Yuan Gong, Mingdeng Cao, Jiahao
  Wang, and Yujiu Yang.
\newblock {MANIQA}: Multi-dimension attention network for no-reference image
  quality assessment.
\newblock In \emph{IEEE/CVF Conference on Computer Vision and Pattern
  Recognition Workshops (CVPRW)}, 2022.
\newblock \doi{10.1109/CVPRW56347.2022.00126}.

\bibitem[Yang et~al.(2024{\natexlab{a}})Yang, He, Ma, and
  Zhang]{yang2024mgldvsr}
Xi~Yang, Chenhang He, Jianqi Ma, and Lei Zhang.
\newblock Motion-guided latent diffusion for temporally consistent real-world
  video super-resolution.
\newblock In \emph{European Conference on Computer Vision (ECCV)},
  2024{\natexlab{a}}.

\bibitem[Yang et~al.(2024{\natexlab{b}})Yang, Dong, Tang, and
  Pan]{yang2024colormnet}
Yixin Yang, Jiangxin Dong, Jinhui Tang, and Jinshan Pan.
\newblock {ColorMNet}: A memory-based deep spatial-temporal feature propagation
  network for video colorization.
\newblock In \emph{European Conference on Computer Vision (ECCV)},
  2024{\natexlab{b}}.

\bibitem[Yang et~al.(2024{\natexlab{c}})Yang, Pan, Peng, Du, Tao, and
  Tang]{yang2024bistnet}
Yixin Yang, Jinshan Pan, Zhongzheng Peng, Xiaoyu Du, Zhulin Tao, and Jinhui
  Tang.
\newblock {BiSTNet}: Semantic image prior guided bidirectional temporal feature
  fusion for deep exemplar-based video colorization.
\newblock \emph{IEEE Transactions on Pattern Analysis and Machine
  Intelligence}, 2024{\natexlab{c}}.
\newblock \doi{10.1109/TPAMI.2024.3370920}.

\bibitem[Yang et~al.(2025)Yang, Teng, Zheng, Ding, Huang, Xu, Yang, Hong,
  Zhang, Feng, Yin, Zhang, Wang, Cheng, Xu, Gu, Dong, and
  Tang]{yang2025cogvideox}
Zhuoyi Yang, Jiayan Teng, Wendi Zheng, Ming Ding, Shiyu Huang, Jiazheng Xu,
  Yuanming Yang, Wenyi Hong, Xiaohan Zhang, Guanyu Feng, Da~Yin, Yuxuan Zhang,
  Weihan Wang, Yean Cheng, Bin Xu, Xiaotao Gu, Yuxiao Dong, and Jie Tang.
\newblock {CogVideoX}: Text-to-video diffusion models with an expert
  transformer.
\newblock In \emph{International Conference on Learning Representations
  (ICLR)}, 2025.

\bibitem[Yin et~al.(2025)Yin, Zhang, Zhang, Freeman, Durand, Shechtman, and
  Huang]{yin2025causvid}
Tianwei Yin, Qiang Zhang, Richard Zhang, William~T. Freeman, Fr{\'e}do Durand,
  Eli Shechtman, and Xun Huang.
\newblock From slow bidirectional to fast autoregressive video diffusion
  models.
\newblock In \emph{IEEE/CVF Conference on Computer Vision and Pattern
  Recognition (CVPR)}, 2025.
\newblock \doi{10.1109/CVPR52734.2025.02138}.

\bibitem[Ying et~al.(2020)Ying, Niu, Gupta, Mahajan, Ghadiyaram, and
  Bovik]{ying2020paq2piq}
Zhenqiang Ying, Haoran Niu, Praful Gupta, Dhruv Mahajan, Deepti Ghadiyaram, and
  Alan Bovik.
\newblock From patches to pictures ({PaQ-2-PiQ}): Mapping the perceptual space
  of picture quality.
\newblock In \emph{IEEE/CVF Conference on Computer Vision and Pattern
  Recognition (CVPR)}, 2020.
\newblock \doi{10.1109/CVPR42600.2020.00363}.

\bibitem[Zamir et~al.(2022)Zamir, Arora, Khan, Hayat, Khan, and
  Yang]{zamir2022restormer}
Syed~Waqas Zamir, Aditya Arora, Salman Khan, Munawar Hayat, Fahad~Shahbaz Khan,
  and Ming-Hsuan Yang.
\newblock Restormer: Efficient transformer for high-resolution image
  restoration.
\newblock In \emph{IEEE/CVF Conference on Computer Vision and Pattern
  Recognition (CVPR)}, 2022.
\newblock \doi{10.1109/CVPR52688.2022.00564}.

\bibitem[Zhang et~al.(2018)Zhang, Isola, Efros, Shechtman, and
  Wang]{zhang2018lpips}
Richard Zhang, Phillip Isola, Alexei~A. Efros, Eli Shechtman, and Oliver Wang.
\newblock The unreasonable effectiveness of deep features as a perceptual
  metric.
\newblock In \emph{IEEE/CVF Conference on Computer Vision and Pattern
  Recognition (CVPR)}, 2018.

\bibitem[Zhang et~al.(2017)Zhang, Zhu, Lei, Shi, Wang, and Li]{zhang2017s3fd}
Shifeng Zhang, Xiangyu Zhu, Zhen Lei, Hailin Shi, Xiaobo Wang, and Stan~Z. Li.
\newblock {S3FD}: Single shot scale-invariant face detector.
\newblock In \emph{IEEE/CVF International Conference on Computer Vision
  (ICCV)}, 2017.
\newblock \doi{10.1109/ICCV.2017.30}.

\bibitem[Zhang et~al.(2020)Zhang, Ma, Yan, Deng, and Wang]{zhang2020dbcnn}
Weixia Zhang, Kede Ma, Jia Yan, Dexiang Deng, and Zhou Wang.
\newblock Blind image quality assessment using a deep bilinear convolutional
  neural network.
\newblock \emph{IEEE Transactions on Circuits and Systems for Video
  Technology}, 30\penalty0 (1):\penalty0 36--47, 2020.
\newblock \doi{10.1109/TCSVT.2018.2886771}.

\bibitem[Zhang et~al.(2026)Zhang, Liu, Chen, Li, Chen, Duan, Kong, and
  Zhang]{infvsr2025}
Ziqing Zhang, Kai Liu, Zheng Chen, Xi~Li, Yucong Chen, Bingnan Duan, Linghe
  Kong, and Yulun Zhang.
\newblock {InfVSR}: Toward consistency-driven streaming generative video
  super-resolution.
\newblock In \emph{International Conference on Machine Learning (ICML)}, 2026.

\bibitem[Zhou et~al.(2024)Zhou, Yang, Wang, Luo, and
  Loy]{zhou2024upscaleavideo}
Shangchen Zhou, Peiqing Yang, Jianyi Wang, Yihang Luo, and Chen~Change Loy.
\newblock {Upscale-A-Video}: Temporal-consistent diffusion model for real-world
  video super-resolution.
\newblock In \emph{IEEE/CVF Conference on Computer Vision and Pattern
  Recognition (CVPR)}, 2024.

\end{thebibliography}
}

\clearpage
\appendix
\raggedbottom
\linespread{0.97}\selectfont
\setcounter{dbltopnumber}{2}
\renewcommand{\dbltopfraction}{0.95}
\renewcommand{\dblfloatpagefraction}{0.82}
\titlespacing*{\section}{0pt}{5pt plus 2pt minus 1pt}{2.0pt plus 0.6pt}
\titlespacing*{\paragraph}{0pt}{2.0pt plus 1.0pt minus 0.4pt}{0.42em}
\setlist[enumerate]{leftmargin=1.25em, itemsep=0.3pt plus 0.4pt, topsep=1.2pt plus 0.5pt, parsep=0pt}
\renewcommand{\arraystretch}{1.10}
\setlength{\extrarowheight}{1.3pt}

\twocolumn[{%
\renewcommand\twocolumn[1][]{#1}%
\begin{center}
  {\normalfont\fontsize{12.8}{15.2}\selectfont\bfseries\color{cvprnavy}
    Appendix: Extended Specifications, Unseen Visual Galleries, and Evaluation Ledgers\par}
  \vspace{0.25em}
  {\color{cvprrule}\hrule height 0.55pt}
  \vspace{0.40em}
  \captionsetup{skip=3pt}
  \captionof{table}{\textbf{Verified architectural dimensions, checkpoint parameter counts, and phase-locked conditioning settings of \ours{}} (\nmark: training-free, $0$ params).}
  \label{tab:app_specs}
  \renewcommand{\arraystretch}{1.12}
  \scriptsize
  \setlength{\tabcolsep}{4.8pt}
  \begin{tabularx}{\textwidth}{@{}l l r >{\raggedright\arraybackslash}X@{}}
    \toprule
    \rowcolor{tblhdr}
    \tblhead{Component} & \tblhead{Module / Backbone} & \tblhead{Params (Tensors)} & \tblhead{Verified Architecture \& Inference Specification} \\
    \midrule
    \rowcolor{tblsub}
    \multicolumn{4}{@{}l}{\tblsec{Visual Restoration Subsystem} \textnormal{\color{cvprgray}(Causal 3D Video VAE: $16{\times}16$ spatial, $17$\,f / $5$-token temporal, $C_v{=}24$)}} \\
    Stage-1 Flow LoRA & Open-H3 Video DiT & $596.4$\,M ($400$) & $r{=}128, \alpha{=}128$ ($596{,}377{,}600$); $28$ Euler steps; $\mathrm{CFG}{=}1.0$; guards ($\mathcal{L}_{\mathrm{white}}, \mathcal{L}_{\mathrm{clutter}}, 8{\times}\mathcal{L}_{\mathrm{text}}$) \\
    Stage-2 Refiner & Bounded 3D Net $\mathcal{R}_{\mathrm{3D}}$ & $0.47$\,M ($60$) & $22{\to}64{\to}3$ ch ($3{+}3{+}16$); $6{\times}$(2D+SE+odd DW-1D); $|\Delta I|{\le}0.25$, $\alpha{=}0.35$ ($471{,}539$ params) \\
    Long-Horizon Grid & PhaseLock-NativeMask & \nmark{} & $73$\,f $\leftrightarrow 22$ tok; $3{\times}17$ stride; $7$-tok carry; $m_t{=}[0{\times}5, .35, .70, 1{\times}15]$; $5$\,f feather; cut reset \\
    \midrule
    \rowcolor{tblsub}
    \multicolumn{4}{@{}l}{\tblsec{Acoustic Restoration Subsystem} \textnormal{\color{cvprgray}($32$\,kHz waveform; $40$\,Hz Audio VAE, $\mathrm{hop}{=}800$ + BigVGAN Vocoder)}} \\
    Stage-1 Front-End & Band-Split GridNet & $24.7$\,M ($472$) & $24$ sub-bands ($513$ STFT bins); $d_{\mathrm{model}}{=}320$, $8$ TF blocks, $8$ heads ($24{,}679{,}242$ params) \\
    Stage-2 Enhancer & Open-H3 Audio DiT & $596.4$\,M ($400$) & $r{=}128, \alpha{=}128$; $24$ steps; $\mathrm{CFG}{=}1.0$; $85$\,Hz HPF, S1 pause gate, $-19$\,dB brightness guard \\
    Audio Long Grid & Audio-NativeMask & \nmark{} & $110$-tok ($2.75$\,s) win; $17$ pin + $8$ ramp + $85$ stride; $16$-tok ($0.40$\,s) BigVGAN RF margin \\
    Modality Guard & Router + Music Guard & \nmark{} & Speech iff $\rho_{\mathrm{env}}{\ge}0.45 \land r_{\mathrm{rms}}{\ge}0.45 \land \mathrm{SIG}_{\mathrm{s1}}{\ge}2.20$ + frozen AST veto; else Guard ($r_{\mathrm{harm}}\in[0.68,0.80]$) \\
    \bottomrule
  \end{tabularx}
  \vspace{0.44em}
  \captionof{table}{\textbf{Complete eight-regime multi-baseline full-reference matrix on Normal-VSR-64 ($8$ regimes $\times$ $8$ clips $= 64$ clips) plus strictly Disjoint-5 ($40$-clip) control (PSNR\,$\uparrow$ / LPIPS\,$\downarrow$).}
  Our unified \ours{}-S1 checkpoint achieves the best perceptual LPIPS across \textbf{$7/8$ degraded regimes} (and matches near-clean HEVC input within $0.0035$) and highest overall PSNR ($28.21$\,dB on Full-64, $28.45$\,dB on Disjoint-5), slashing overall LPIPS by $45.7\%$--$58.8\%$ versus Real-ESRGAN~\cite{wang2021realesrgan}, PromptIR~\cite{potlapalli2023promptir}, PiSA-SR~\cite{sun2025pisasr}, InfVSR~\cite{infvsr2025}, and SeedVR2-3B~\cite{wang2026seedvr2}.}
  \label{tab:app_normal_vsr}
  \renewcommand{\arraystretch}{1.12}
  \scriptsize
  \setlength{\tabcolsep}{3.4pt}
  \begin{tabularx}{\textwidth}{@{}>{\raggedright\arraybackslash}X c ccccc cc@{}}
    \toprule
    \rowcolor{tblhdr}
    \tblhead{Degradation Regime} & \tblhead{Input LQ} & \tblhead{Real-ESRGAN} & \tblhead{PromptIR} & \tblhead{PiSA-SR} & \tblhead{InfVSR} & \tblhead{SeedVR2-3B} & \tblhead{Ours-S1} & \tblhead{Ours (S1+S2)} \\
    \midrule
    Weather / Rain / Haze & 15.13 / 0.5763 & 15.06 / 0.6129 & 18.03 / 0.4080 & 14.33 / 0.5943 & 14.65 / 0.5222 & 14.64 / 0.5895 & \best{22.54} / \best{0.1478} & \second{22.23} / \second{0.1601} \\
    High-ISO Sensor Noise & 24.58 / 0.5789 & \best{31.95} / \second{0.1094} & \second{31.28} / 0.2810 & 25.00 / 0.2589 & 26.28 / 0.1497 & 25.84 / 0.1761 & 27.79 / \best{0.1072} & 27.03 / 0.1187 \\
    Compound $4\times$ Blind VSR & 24.16 / 0.4304 & 24.95 / 0.2833 & 23.72 / 0.4291 & 24.39 / 0.2264 & 25.13 / 0.1944 & \best{25.85} / \second{0.1808} & \second{25.68} / \best{0.1769} & 25.28 / 0.1838 \\
    Compound $1\times$ Multi-Deg. & 27.55 / 0.3851 & \best{29.07} / 0.1511 & 27.86 / 0.3800 & 25.51 / 0.2078 & 26.84 / 0.1479 & 26.54 / 0.1454 & \second{28.32} / \best{0.1235} & 27.84 / \second{0.1321} \\
    Synthetic Archival Film & 26.43 / 0.2754 & 26.49 / 0.1788 & \best{26.88} / 0.2713 & 23.91 / 0.2458 & 24.73 / 0.1886 & 25.13 / 0.1836 & \second{26.82} / \best{0.1101} & 26.55 / \second{0.1197} \\
    Directional Motion Blur & 28.58 / 0.1608 & 27.86 / 0.1358 & 28.04 / 0.1664 & 24.85 / 0.2197 & 25.71 / 0.1613 & 26.73 / 0.1809 & \best{29.72} / \best{0.0926} & \second{28.80} / \second{0.1037} \\
    Time-Varying Blur/Noise & 31.26 / 0.2626 & \second{32.35} / 0.0960 & \best{32.71} / 0.1323 & 25.66 / 0.2153 & 27.64 / 0.1396 & 28.08 / 0.1474 & 31.32 / \best{0.0738} & 30.27 / \second{0.0857} \\
    HEVC / JPEG Compression & \best{36.59} / \best{0.0485} & 33.20 / 0.0849 & \second{33.89} / \second{0.0519} & 26.14 / 0.1766 & 28.08 / 0.1234 & 29.13 / 0.1102 & 33.46 / 0.0520 & 32.35 / 0.0581 \\
    \midrule
    \rowcolor{rowhi}
    \textbf{Overall Mean (Full-64)} & 26.79 / 0.3398 & 27.62 / 0.2065 & \second{27.80} / 0.2650 & 23.73 / 0.2681 & 24.89 / 0.2034 & 25.24 / 0.2142 & \best{28.21} / \best{0.1105} & 27.54 / \second{0.1202} \\
    \rowcolor{tblsub}
    \textbf{Disjoint-5 ($40$ Clips)} & 26.39 / 0.3628 & 27.00 / 0.2168 & 27.25 / 0.2990 & 23.32 / 0.2747 & 24.64 / 0.2043 & 24.91 / 0.2282 & \best{28.45} / \best{0.1132} & \second{27.65} / \second{0.1252} \\
    \bottomrule
  \end{tabularx}
\end{center}
\vspace{0.20em}
}]

\section{Per-Degradation Breakdown and PhaseLock Procedure}
\label{app:normal_ablation}

\paragraph{Eight-Regime Normal-VSR-64 Analysis}
Table~\ref{tab:app_normal_vsr} disaggregates our $64$-clip modern real-world VSR benchmark across all eight degradation regimes ($8$ clips each).
Across the seven genuinely degraded categories, our single unified checkpoint cuts LPIPS by $-42.4\%$ (directional motion blur) to $-81.5\%$ (high-ISO sensor noise) while lifting PSNR up to $+7.41$\,dB on severe weather, rain, and haze.
On near-clean HEVC/JPEG inputs ($\mathrm{LQ} = 36.59$\,dB, $\mathrm{LPIPS} = 0.0485$), passing frames through Open-H3's $16{\times}16$ spatial ($17$\,f/$5$-token temporal) causal 3D VAE establishes a natural reconstruction ceiling ($33.46$\,dB, $0.0520$ LPIPS) without introducing perceptual artifacts.
Critically, these multi-degradation gains come from the exact same checkpoint that colorizes century-old archival cinema and restores bilingual talking-head video, confirming that our pixel-space guards prevent catastrophic forgetting across modern restoration regimes.

\section{Exact PhaseLock-NativeMask Algorithm}
\label{app:specs}

Table~\ref{tab:app_specs} summarizes exact verified parameter counts and inference hyperparameters across both visual and acoustic subsystems, followed by the exact PhaseLock-NativeMask long-horizon conditioning procedure.

\paragraph{PhaseLock-NativeMask Conditioning Procedure}
Given input video $V \in \mathbb{R}^{T \times H \times W \times 3}$ partitioned into continuous shots $\{V^{(s)}\}$ at scene cuts $\mathcal{C}$, for each shot we reset carry state $(z_{\mathrm{carry}}, \varepsilon_{\mathrm{carry}}) \leftarrow (\mathrm{None}, \mathrm{None})$ and iterate chunk start $f_0 = 0, 51, 102, \dots$:
\begin{enumerate}
  \item Slice $73$-frame window $X_k = V^{(s)}[f_0 : f_0 + 73]$ (edge-padded if tail $< 73$) and encode $z_{\mathrm{lq}} = \mathcal{E}_v(X_k)$.
  \item Sample $\varepsilon \sim \mathcal{N}(0, I)$; if $z_{\mathrm{carry}} \neq \mathrm{None}$, overwrite prefix noise $\varepsilon[0{:}7] \leftarrow \varepsilon_{\mathrm{carry}}$, apply $m_t = [0{\times}5, 0.35, 0.70, 1{\times}15]$, and initialize $x_t(\sigma_0) = (1 - m_t \sigma_0) z_{\mathrm{carry}, t} + m_t \sigma_0 \varepsilon_t$; else set $m_t \equiv 1$, $x(\sigma_0) = \varepsilon$.
  \item Integrate the $28$-step Flow-Matching Euler ODE at $\mathrm{CFG}{=}1.0$ with per-row AdaLN timestep $m_t \sigma_i$ and updates $\Delta x_t \propto m_t$, yielding clean latent $\hat{z}_0$.
  \item Cache phase-locked tail $z_{\mathrm{carry}} \leftarrow \hat{z}_0[15{:}22]$ and $\varepsilon_{\mathrm{carry}} \leftarrow \varepsilon[15{:}22]$ ($7$ tokens total; discard all prior activations for flat $O(1)$ HBM).
  \item Decode $V_{\mathrm{s1},k} = \mathcal{D}_v(\hat{z}_0)$, compute $\hat{Y}_k = \mathrm{clip}(V_{\mathrm{s1},k} + 0.35\,\mathcal{R}_{\mathrm{3D}}(V_{\mathrm{s1},k}, \hat{z}_0), 0, 1)$, blend $5$\,f cosine feathering across $[12, 17)$ if $k > 0$ (global blend $[51k{+}12, 51k{+}17)$ centered at midpoint $51k{+}14 = 65, 116, \dots$; Bin7 hard cut falls at $51k{+}22 = 73, 124, \dots$), commit $51$ frames, and advance $f_0 \leftarrow f_0 + 51$.
\end{enumerate}

\begin{figure*}[t]
  \centering
  \includegraphics[width=0.92\textwidth]{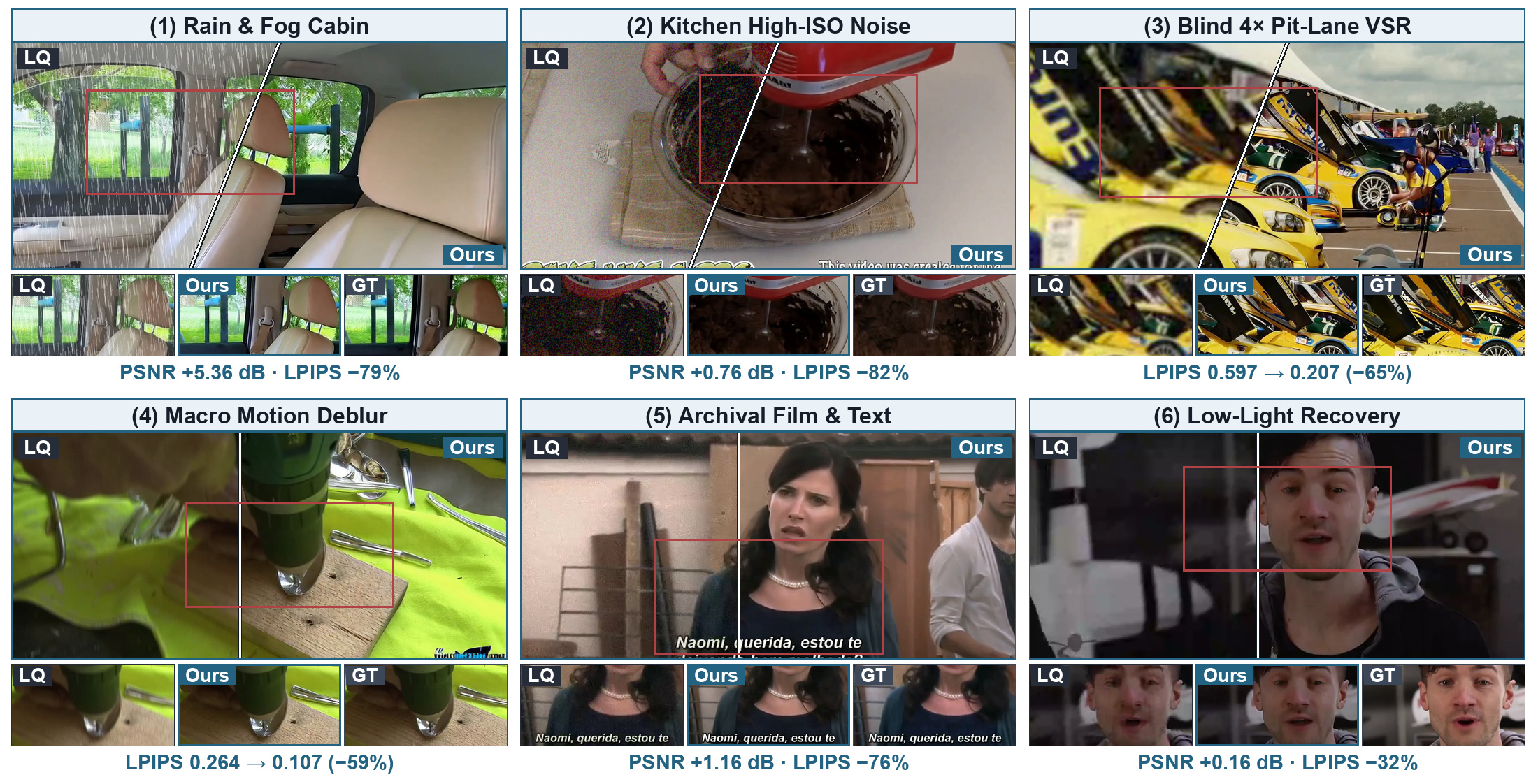}
  \captionsetup{skip=3pt}
  \caption{\textbf{Six additional strictly held-out low-level restoration scenes (zero overlap with Figs.~\ref{fig:teaser}--\ref{fig:ablation_vis}).}
  Unified \ours{} across: (1)~rain/fog cabin ($+5.36$\,dB, $-79\%$ LPIPS), (2)~kitchen noise ($-82\%$), (3)~pit-lane $4\times$ VSR ($-65\%$), (4)~macro motion blur ($-59\%$), (5)~archival film and Portuguese subtitles ($-76\%$), and (6)~low-light portrait ($-32\%$).}
  \label{fig:app_lowlevel}
  \vspace{0.18em}
  \captionof{table}{\textbf{Stage-2 Refiner gain $\alpha$ and matched $200$-step single-guard LOO ablation on OmniVRBench Dev-14 ($14$ clips).}
  Against matched $200$-step No-Guards, full guards cut white error $38.9\%$, yellow bias $57.6\%$, Smooth FEdge ($18.05\%{\to}16.88\%$), and OCR CER ($0.1986{\to}0.1833^\dagger$), while single-guard LOO isolates white balance ($\mathcal{L}_{\mathrm{white}}$) and clutter/PSNR ($\mathcal{L}_{\mathrm{clutter}}$), whereas dropping $\mathcal{L}_{\mathrm{text}}$ cuts lossless CER ($0.1669^\dagger$) at lowest sharpness ($0.4136$). ($^*$MP4 Vision OCR vs.\ $^\dagger$lossless Dev-14 frames, \ours{}-S1 $=0.1833^\dagger$.)}
  \label{tab:app_s2_ablation}
  \renewcommand{\arraystretch}{0.99}
  \scriptsize
  \setlength{\tabcolsep}{4.0pt}
  \begin{tabularx}{\textwidth}{@{}>{\raggedright\arraybackslash}X c ccc ccc@{}}
    \toprule
    \rowcolor{tblhdr}
    & & \multicolumn{3}{c}{\tblhead{Fidelity \& No-Ref Quality (Dev-14)}} & \multicolumn{3}{c}{\tblhead{White-Balance, Smooth-Edge, \& OCR (Dev-14)}} \\
    \cmidrule(lr){3-5} \cmidrule(l){6-8}
    \rowcolor{tblhdr}
    \tblhead{Visual Configuration} & \tblhead{$\alpha$} & \tblhead{PSNR / LPIPS} & \tblhead{IQA\,$\uparrow$} & \tblhead{Sharp\,$\uparrow$} & \tblhead{White\,$\downarrow$ / Yellow\,$\downarrow$} & \tblhead{Smooth FEdge\%\,$\downarrow$} & \tblhead{OCR CER\,$\downarrow$} \\
    \midrule
    \rowcolor{tblsub}
    OmniVR (22B Baseline)~\cite{lu2026omnivr} & \nmark{} & \best{15.23} / $0.3821$ & $0.3223$ & $0.2777$ & $0.0478$ / --- & $16.71\%$ & \best{$0.1507$} \\
    \midrule
    Base-S1 (w/o Pixel Guards) & $0.00$ & \second{14.63} / \best{0.3375} & $0.3825$ & $0.3720$ & $0.0548$ / $0.0311$ & \second{$16.52\%$} & $0.1874$ \\
    Base-S1 + $\mathcal{R}_{\mathrm{3D}}$ ($\alpha{=}0.35$) & $0.35$ & $14.42$ / $0.3392$ & $0.4078$ & $0.4512$ & $0.0535$ / $0.0303$ & $17.36\%$ & $0.2279$ \\
    Base-S1 + $\mathcal{R}_{\mathrm{3D}}$ ($\alpha{=}0.65$) & $0.65$ & $14.22$ / $0.3431$ & $0.4236$ & \second{$0.5141$} & --- & --- & --- \\
    Base-S1 + $\mathcal{R}_{\mathrm{3D}}$ ($\alpha{=}1.00$) & $1.00$ & $13.97$ / $0.3498$ & \second{$0.4367$} & \best{$0.5730$} & --- & --- & --- \\
    \midrule
    $200$-st No-Guards (LOO) & $0.00$ & $14.42$ / $0.3504$ & $0.4330$ & $0.4937$ & $0.0562$ / $0.0313$ & $18.05\%$ & $0.1986^\dagger$ \\
    $200$-st w/o $\mathcal{L}_{\mathrm{white}}$ (LOO) & $0.00$ & $14.45$ / $0.3455$ & $0.4258$ & $0.4652$ & $0.0629$ / $0.0350$ & $17.00\%$ & $0.1822^\dagger$ \\
    $200$-st w/o $\mathcal{L}_{\mathrm{clutter}}$ (LOO) & $0.00$ & $14.33$ / $0.3459$ & \best{$0.4372$} & $0.4924$ & $0.0370$ / $0.0143$ & $17.37\%$ & \second{$0.1619^\dagger$} \\
    $200$-st w/o $\mathcal{L}_{\mathrm{text}}$ (LOO) & $0.00$ & $14.60$ / \second{$0.3387$} & $0.4113$ & $0.4136$ & $0.0350$ / $0.0146$ & \best{$16.19\%$} & $0.1669^\dagger$ \\
    \midrule
    \ours{}-S1 (Full Guards, No S2) & $0.00$ & $14.48$ / $0.3431$ & $0.4077$ & $0.4316$ & \second{$0.0343$} / \second{$0.0133$} & $16.88\%$ & $0.1870$ / $0.1833^\dagger$ \\
    \rowcolor{rowhi}
    \ours{} (S1 + $\mathcal{R}_{\mathrm{3D}}$, Default) & $\mathbf{0.35}$ & $14.26$ / $0.3466$ & $0.4242$ & $0.4957$ & \best{$0.0341$} / \best{$0.0113$} & $17.71\%$ & $0.2089^*$ \\
    \bottomrule
  \end{tabularx}
\end{figure*}

\section{Extended Unseen Multi-Task Visual Galleries and Refiner Sweep}
\label{app:extended_visuals}

\paragraph{Twelve Additional Held-Out Real-World VSR Scenes}
Figures~\ref{fig:app_lowlevel} and~\ref{fig:app_lowlevel_more} extend the twelve-regime main-text coverage in Figures~\ref{fig:normal_vsr} and~\ref{fig:fresh_lowlevel} with twelve additional held-out real-world clips strictly excluded from training and never shown in the main text.
Across heavy rain through vehicle cabins ($+5.36$\,dB, $-79\%$ LPIPS), outdoor rain over smartphone displays ($+11.00$\,dB) and broadcast graphics ($+14.00$\,dB), blind $4\times$ super-resolution of retail guitar lettering, banners, and pit-lane signage ($-65\%$ LPIPS), dark studio console and indoor high-ISO sensor noise ($-82\%$ LPIPS; $+1.92$--$2.08$\,dB), macro tool motion blur ($-59\%$ LPIPS), archival scratches with Portuguese subtitles ($-76\%$ LPIPS), and low-light exposure recovery ($-32\%$ LPIPS), our single unified checkpoint recovers sharp typography, specular highlights, and true neutral whites without synthetic edge ringing or chroma drift.

\paragraph{Stage-2 Residual Gain $\alpha$ Selection and Zero-CLIP / Semantic Safety Verification}
Table~\ref{tab:app_s2_ablation} sweeps the post-decode Bounded 3D Refiner scale $\alpha \in \{0.00, 0.35, 0.65, 1.00\}$ on OmniVRBench-14 alongside pixel-guard ablations (Base-S1 without pixel guards vs.\ full \ours{}).
Raising $\alpha$ monotonically elevates CLIP-IQA ($0.3825 \to 0.4367$) and sharpness ($0.3720 \to 0.5730$) at a gentle pixel-MSE trade-off ($14.63 \to 13.97$\,dB).
Choosing $\alpha = 0.35$ captures $+15$--$21\%$ higher sharpness while keeping LPIPS within $0.002$--$0.003$ of Stage~1 and avoiding high-frequency haloing; enabling our clean-white, anti-clutter, and $8\times$ stroke-core guards lifts base CLIP-IQA from $0.3825$ to $0.4077$ before Stage~2 and reaches $0.4242$ CLIP-IQA / $0.4957$ Sharpness at $\alpha = 0.35$.
To verify that Stage-2 refinement generalizes outside CLIP-trained objectives with tightly bounded pixel change and no significant face-DINOv2 drop, Table~\ref{tab:app_w3_zero_clip_safety} further audits five independent non-CLIP NR-IQA evaluators across Archival-7, Holdout-57, and Full-71 alongside a lossless pixel-difference and DINOv2/S3FD face-crop safety check across all $340.3\mathrm{M}$ pixels.

\subsection{Training Recipes, Data Provenance, and Deduplication Audit}
\label{app:train_protocol}

Table~\ref{tab:app_train_protocol} documents the complete supervised training recipe, synthetic degradation parameters, and corpus provenance across all four trained \ours{} stages alongside cross-set deduplication and threshold-freezing verification.

\begin{table*}[t]
  \centering
  \caption{\textbf{Verified end-to-end training protocol, synthetic degradation setup, cross-set deduplication, and threshold-freezing provenance.}}
  \label{tab:app_train_protocol}
  \renewcommand{\arraystretch}{1.13}
  \scriptsize
  \setlength{\tabcolsep}{4.0pt}
  \begin{tabularx}{\textwidth}{@{}l l c l >{\raggedright\arraybackslash}X@{}}
    \toprule
    \rowcolor{tblhdr}
    \tblhead{Stage / Audit} & \tblhead{Corpus / Pool Scale} & \tblhead{Steps / HW} & \tblhead{Optimizer / LR / EMA} & \tblhead{Key Objectives, Augmentations, \& Dedup / Freeze Scope} \\
    \midrule
    Visual S1 (LoRA) & $458$ primary + multi-domain aux & $200$ / $8{\times}$910B3 & AdamW $3{\times}10^{-5}$ ($0.986$) & Flow MSE + Pixel Guards ($\mathcal{L}_{\mathrm{white}} 2.6, \mathcal{L}_{\mathrm{clutter}} 3.4, \mathcal{L}_{\mathrm{text}} 7.5$) + DISTS/LPIPS/GAN; cond drop $4\%$ \\
    Visual S2 ($\mathcal{R}_{\mathrm{3D}}$) & RAISE 1K--4K Ken-Burns ($5$\,f) & $280$ / $8{\times}$910B3 & AdamW $1.4{\times}10^{-4}$ ($0.990$) & $60\%$ bilingual sub, $55\%$ lat.\ noise, $35\%$ warm-tint; $\mathcal{L}_{\mathrm{dlw}} 2.2$, sub L1/Grad $8.0/6.5$ \\
    Audio-S1 (BS-Grid) & $29{,}686$ speech + DNS noise/IR & $1500$ / $4{\times}$910B3 & AdamW $1.4{\times}10^{-4}$ ($0.995$) & $1.5$ MR-STFT + $1.0$ Mel + $0.45$ SI-SDR + $2.6$ WavLM + GAN/FM ($5$ phys.\ regimes, $-6$--$38$\,dB) \\
    Audio-S2 (DiT LoRA) & $4{,}000$ latent cascade tuples & $600$ / $4{\times}$910B3 & AdamW $4.5{\times}10^{-5}$ ($0.990$) & Velocity SmoothL1/MSE + ($\sigma{\le}0.85$) decoded MR/Mel/WavLM ($1.65$); $p_{\mathrm{casc}}{=}0.7$, CFG drop $10\%$ \\
    \midrule
    \rowcolor{tblsub}
    Dedup \& Provenance & \multicolumn{4}{@{}>{\raggedright\arraybackslash}p{5.78in}@{}}{{\textbf{OmniVRBench-71:} $0/71$ train overlap (visual, prompts, audio). \textbf{Archival-7:} $0/7$. \textbf{Normal-VSR-64 ($8$ src $\times$ $8$ syn.\ ops):} $0$ in primary/recent pools; $7/5{,}493$ legacy aux files share $3/8$ YouTube IDs; strictly disjoint $5$-src ($40$-clip) split achieves $28.45$\,dB S1 ($+2.06$\,dB over LQ). \textbf{Thresholds:} $\alpha{=}0.35$ / Audio-S2 frozen on Dev-14; router ($0.45,0.45,2.20$) \& Music Guard calibrated on Archival-7.}} \\
    \bottomrule
  \end{tabularx}
  \vspace{0.55em}
  \captionof{table}{\textbf{Zero-CLIP five-metric NR-IQA (a), Stage-2 pixel/semantic/face safety audit (b), and official HF OmniVR MUSIQ protocol audit (c).}
  Across Archival-7 and unseen Holdout-57 ($n{=}57$), \ours{} leads all five non-CLIP NR-IQA models~\cite{ke2021musiq,yang2022maniqa,su2020hyperiqa,zhang2020dbcnn,ying2020paq2piq}, Stage-2 ($\alpha{=}0.35$) shifts $96.84\%$ of $340.3\mathrm{M}$ pixels by $\le 10/255$ ($0.991$ DINOv2~\cite{oquab2024dinov2}, $0.990$ S3FD~\cite{zhang2017s3fd}), and (c) explains OmniVR's $71.17$ vs.\ $63.62$ MUSIQ via $3\times$ downscaling.}
  \label{tab:app_w3_zero_clip_safety}
  \renewcommand{\arraystretch}{1.10}
  \scriptsize
  \setlength{\tabcolsep}{3.8pt}
  \begin{tabularx}{\textwidth}{@{}>{\raggedright\arraybackslash}X cccccc@{}}
    \toprule
    \rowcolor{tblhdr}
    \multicolumn{7}{@{}l}{\tblsec{(a) Five-Metric Zero-CLIP NR-IQA Suite (Archival-7 $6{,}513$\,f; Holdout-57 $n{=}57$; Full-71 $n{=}71$)}} \\
    \midrule
    \rowcolor{tblhdr}
    \tblhead{Split / Method} & \tblhead{MUSIQ\,$\uparrow$} & \tblhead{MANIQA\,$\uparrow$} & \tblhead{HyperIQA\,$\uparrow$} & \tblhead{DBCNN\,$\uparrow$} & \tblhead{PaQ-2-PiQ\,$\uparrow$} & \tblhead{NIQE\,$\downarrow$} \\
    \midrule
    Archival-7: LQ Input & $36.40$ & $0.1999$ & $0.3132$ & $0.2987$ & $65.05$ & $6.567$ \\
    Archival-7: ColorMNet~\cite{yang2024colormnet} & $46.77$ & $0.2368$ & $0.3613$ & $0.3727$ & $70.23$ & \second{$4.948$} \\
    Archival-7: SeedVR2+DDColor~\cite{wang2026seedvr2,kang2023ddcolor} & $46.33$ & $0.2338$ & $0.3405$ & $0.3673$ & $70.75$ & $5.125$ \\
    Archival-7: InfVSR (B\&W)~\cite{infvsr2025} & \second{$62.40$} & \second{$0.3341$} & \second{$0.4948$} & $0.4689$ & $70.58$ & \best{$4.805$} \\
    Archival-7: OmniVR (22B)~\cite{lu2026omnivr} & $62.03$ & $0.3113$ & $0.4606$ & \second{$0.4867$} & \second{$71.74$} & $5.094$ \\
    \rowcolor{rowhi}
    Archival-7: \textbf{\ours{} (Ours)} & \best{$68.95$} & \best{$0.4125$} & \best{$0.6227$} & \best{$0.6155$} & \best{$74.41$} & $5.166$ \\
    \midrule
    Holdout-57: LQ Input & $36.41$ & $0.2343$ & $0.3100$ & $0.3945$ & $56.05$ & $8.464$ \\
    Holdout-57: OmniVR~\cite{lu2026omnivr} & $63.06$ & $0.3523$ & $0.4675$ & $0.4993$ & $72.38$ & $4.349$ \\
    Holdout-57: \ours{}-S1 ($\alpha{=}0$) & \second{$67.69$} & \second{$0.3957$} & \second{$0.5375$} & \second{$0.5712$} & \second{$73.33$} & \best{$4.271$} \\
    \rowcolor{rowhi}
    Holdout-57: \textbf{\ours{} (S1+S2, $\alpha{=}0.35$)} & \best{$68.66$} & \best{$0.3990$} & \best{$0.5489$} & \best{$0.5803$} & \best{$73.61$} & \second{$4.297$} \\
    \midrule
    Full-71: \ours{} (S1$\to$S1+S2) & $68.10{\to}\best{69.01}$ & $0.3939{\to}\best{0.3969}$ & $0.5356{\to}\best{0.5467}$ & $0.5748{\to}\best{0.5840}$ & $73.44{\to}\best{73.73}$ & \best{$4.246$}${\to}4.263$ \\
    \midrule
    \rowcolor{tblhdr}
    \multicolumn{7}{@{}l}{\tblsec{(b) Lossless Stage-2 Residual Displacement ($|\mathrm{S1+S2}-\mathrm{S1}|$), Structural Fidelity, \& DINOv2 / S3FD Face Preservation}} \\
    \midrule
    \rowcolor{tblhdr}
    \tblhead{Evaluation Subset} & \tblhead{Mean $|\Delta|$ / $p95$ ($/255$)} & \tblhead{$|\Delta|\le 10$ / Max} & \tblhead{S1$\leftrightarrow$S2 PSNR} & \tblhead{SSIM / MS-SSIM} & \tblhead{DINOv2 CLS / Patch} & \tblhead{vs.\ GT DINO CLS} \\
    \midrule
    Holdout-57 ($57$ clips, $273.2\mathrm{M}$ px) & $2.15$ / $8.0$ & $96.85\%$ / $23$ & $37.25$\,dB & $0.9931$ / $0.9984$ & $0.9918$ / $0.9837$ & $0.735{\to}0.727$ \\
    Full-71 ($71$ clips, $340.3\mathrm{M}$ px) & $2.15$ / $8.0$ & $96.84\%$ / $23$ & $37.28$\,dB & $0.9931$ / $0.9984$ & $0.9914$ / $0.9831$ & $0.735{\to}0.728$ \\
    S3FD Face Crops ($18$ clips, $7.35\mathrm{M}$ px) & $1.52$ / $5.0$ & $99.10\%$ / $22$ & $40.19$\,dB & $0.9943$ / --- & $0.9903$ / --- & $0.807{\to}0.803$ \\
    \midrule
    \rowcolor{tblhdr}
    \multicolumn{7}{@{}l}{\tblsec{(c) Full-71 Official HF OmniVR (\textit{step\_02400}) MUSIQ Protocol \& Resolution Audit (4 Keyframes/Clip, Identical \texttt{pyiqa})}} \\
    \midrule
    \rowcolor{tblhdr}
    \tblhead{Source \& Evaluation Geometry ($n{=}71$)} & \tblhead{MUSIQ\,$\uparrow$} & \tblhead{NIQE\,$\downarrow$} & \multicolumn{4}{>{\raggedright\arraybackslash}l}{\tblhead{Protocol Finding \& Paired Comparison vs.\ Native $1\times$ Crop}} \\
    \midrule
    HF \textit{step\_02400} (Full $1920{\times}1088$ Native) & $63.80$ & \best{$3.540$} & \multicolumn{4}{>{\raggedright\arraybackslash}l}{Matches $1\times$ crop ($\Delta{=}0.03$); confirms crop does not penalize OmniVR} \\
    HF \textit{step\_02400} (Full $3{\times}\!\downarrow$ to $640{\times}480$) & $74.03$ & $3.783$ & \multicolumn{4}{>{\raggedright\arraybackslash}l}{$+10.23$ MUSIQ inflation on $71/71$ ($p{=}2.4{\times}10^{-13}$; f121 $74.06$, $p{=}0.23$); explains $71.17$} \\
    HF \textit{step\_02400} ($1\times$ $832{\times}480$ Crop / Cached) & $63.77$ / $63.67$ & $4.579$ / $4.619$ & \multicolumn{4}{>{\raggedright\arraybackslash}l}{$68/71$ 1080p clips match HF pixel-for-pixel ($46.68$\,dB PSNR); resized $640{\times}480$: $64.95$} \\
    Clean GT ($1\times$ $832{\times}480$ / $640{\times}480$ Crop) & $63.08$ / $64.87$ & $4.640$ / $4.787$ & \multicolumn{4}{>{\raggedright\arraybackslash}l}{Input LQ $1\times$ crop: $37.13$ ($832{\times}480$) / $36.52$ ($640{\times}480$)} \\
    \rowcolor{rowhi}
    \textbf{\ours{} S1 / Default ($1\times$ $832$ / $640$)} & \second{$68.87$}/\best{$69.78$} & $4.320$/$4.400$ & \multicolumn{4}{>{\raggedright\arraybackslash}l}{Default vs.\ HF crop: $+6.00$ ($59/71$, $p{=}7.6{\times}10^{-10}$); $640{\times}480$: \best{$70.30$} vs.\ $64.95$ ($60/71$)} \\
    \bottomrule
  \end{tabularx}
\end{table*}

\paragraph{Visual Stage-1, Stage-2, and Mask Construction}
Visual Stage-1 fine-tunes rank-128 LoRA adapters for $200$ steps on eight Ascend 910B3 NPUs in bfloat16 (global batch $8$; AdamW $\mathrm{lr}{=}3{\times}10^{-5}$, $18$-step warmup + cosine decay to $0.15\times$; discriminator Adam $\mathrm{lr}{=}2.2{\times}10^{-4}$ starting at step $18$ with $25$-step ramp; EMA $0.986$), warm-started from a progressive multi-stage rank-384 restoration curriculum totaling ${\sim}4{,}710$ adaptation steps atop Open-H3.
Training mixes temporal regimes modulo $20$ ($40\%$ 5-frame, $25\%$ 22-frame, $5\%$ 56-frame, $30\%$ 73-frame) across cached RAISE RAW-developed DSLR clips and internal daylight clips ($54\%$ primary daylight/subtitle corpus [$458$ files: $35\%$ bilingual subtitle blur/haze $\sigma\in[2.5,5.5]$, $35\%$ extreme blur $\sigma\in[9.5,19.0]$ with blotch traps, $20\%$ daylight B\&W $\sigma\in[1.0,3.6]$, $10\%$ DSLR VSR $\sigma\in[0.4,2.0]$], plus $24\%$ general VSR pool, $12\%$ archival restoration pool, and $10\%$ clean-anchor pool).
Latent losses use text/pillar/gradient/pool weights ($5.2, 4.5, 0.20, 0.60$), while pixel-space losses activate for $\sigma \le 0.985$ scaled by $0.50/\max(\sigma, 0.22)$ with neutral-white ($\lambda_{\mathrm{cw}}{=}2.60$), excess-clutter ($\lambda_{\mathrm{ac}}{=}3.40$ on heavy-blur clips, $0.35$ elsewhere), stroke-core ($\lambda_{\mathrm{sub,L1}}{=}7.50, \lambda_{\mathrm{sub,grad}}{=}6.50$), perceptual (LPIPS~\cite{zhang2018lpips} $0.65$, DISTS~\cite{ding2022dists} $1.80$, CLIP-IQA~\cite{wang2023clipiqa} $0.95$, CLIP-Sem $0.75$), and GAN/FM ($0.14, 0.35$) weights.
Visual Stage-2 polishes $\mathcal{R}_{\mathrm{3D}}$ ($0.47$\,M params, warm-started from $420$-step Stage-2 initialization) for $280$ steps on $5$-frame RAISE Ken-Burns clips with $60\%$ overlaid bilingual subtitles ($256{\times}384$ bottom-biased crops), $55\%$ latent noise ($\sigma\in[0.015,0.065]$), and $35\%$ mild tungsten warm-tint perturbations ($R{\times}[1.01,1.05], B{\times}[0.91,0.97]$; AdamW $\mathrm{lr}{=}1.4{\times}10^{-4}$, EMA $0.990$).

\paragraph{Audio Corpora, Stage-1/2 Recipes, Dedup, and Freezing Provenance}
Audio training draws $29{,}686$ studio clips ($16{,}178$ Chinese AISHELL-3, $11{,}770$ English VCTK+LibriTTS-R, $1{,}738$ Spanish CML-TTS) and $240$ validation clips paired with $3{,}600$ noises, $5{,}492$ RIRs, and $66$ microphone IRs from Microsoft DNS-Noise at $32$\,kHz, degraded on the fly across five physics regimes (stacked static/rumble SNR $-6$ to $+4$\,dB, narrowband RIR $-2$ to $+12$\,dB, metallic HP/comb $+1.5$ to $+18$\,dB, broadband hiss/crackle $-5$ to $+10$\,dB, and clean anchor $+20$ to $+38$\,dB).
Audio-S1 ($24.7$\,M total / $22.58$\,M trainable BS-GridNet) trains $1{,}500$ steps on $4{\times}$910B3 (global batch $16$, $\mathrm{lr}{=}1.4{\times}10^{-4}$, EMA $0.995$), and Audio-S2 (rank-128 Audio DiT, $4{,}000$ cached cascade tuples, $p_{\mathrm{casc}}{=}0.7$) trains $600$ steps (global batch $8$, $\mathrm{lr}{=}4.5{\times}10^{-5}$, EMA $0.990$, $\lambda_{\mathrm{WavLM}}{=}1.65$).
Cross-set deduplication confirms \textbf{$0/71$ overlap} with OmniVRBench-71 and \textbf{$0/7$ overlap} with Archival-7 across all visual/audio training pools and prompt caches; for \textbf{Normal-VSR-64} ($8$ YouTube source IDs $\times$ $8$ synthetic operators), all primary visual pools have $0$ source overlap, while legacy auxiliary caches contain $7/5{,}493$ cached files matching $3/8$ source IDs—yet evaluating strictly on the \textbf{$5$ disjoint sources ($40$ clips)} gives $28.45$\,dB S1 ($+2.06$\,dB over LQ $26.39$\,dB, $0.1132$ LPIPS) vs.\ $27.81$\,dB ($+0.36$\,dB over LQ $27.44$\,dB) on the $24$ shared-source clips, ruling out optimistic leakage bias.
Visual $\alpha{=}0.35$ and audio Stage-2 HF blend ($0.60$) were frozen on Dev-14 prior to Holdout-57; router thresholds ($0.45, 0.45, 2.20$) and Music Guard ($r_{\mathrm{lo}}{=}0.68, r_{\mathrm{hi}}{=}0.80$) were calibrated on Archival-7 development tracks.

\begin{figure*}[t]
  \centering
  \includegraphics[width=0.98\textwidth]{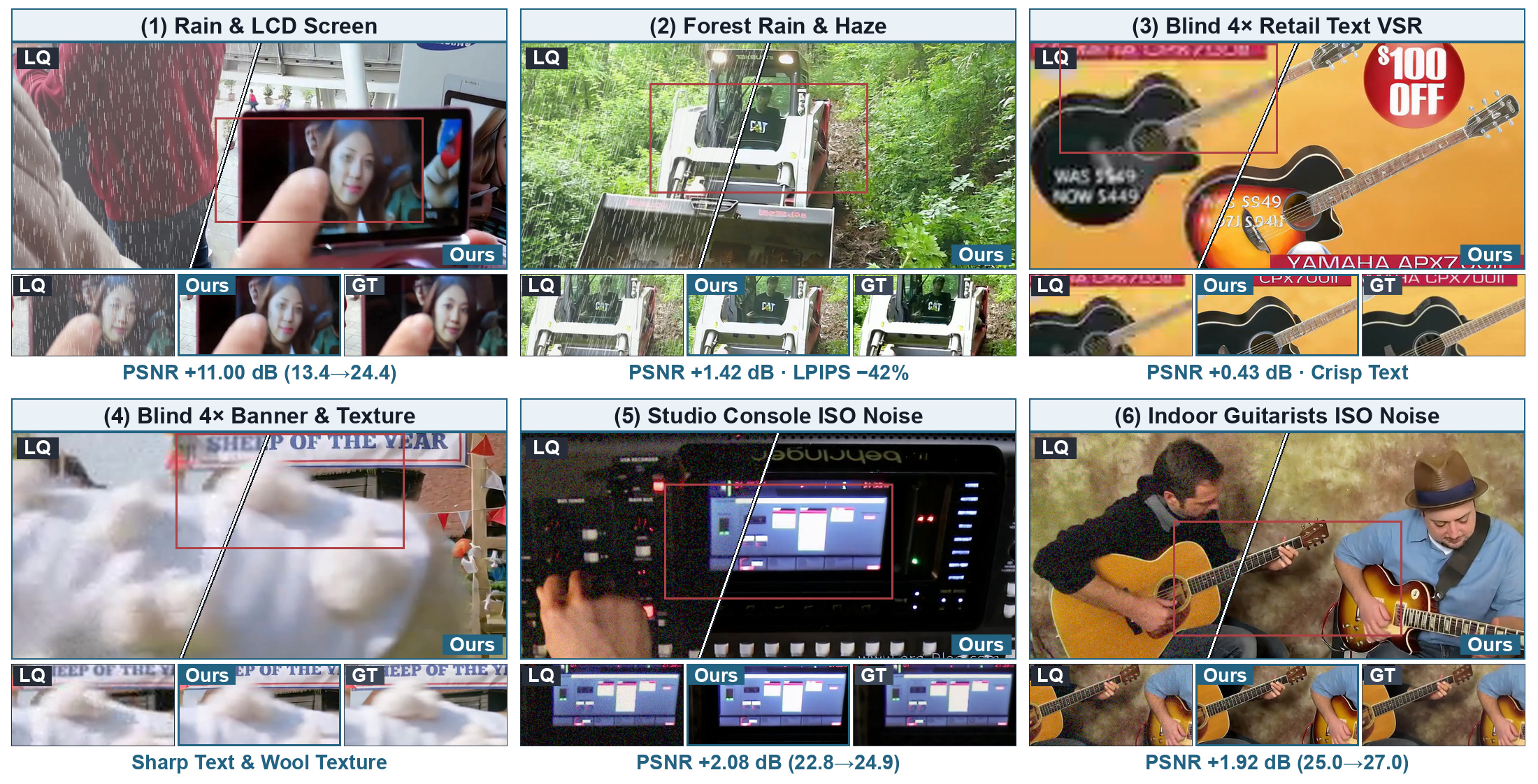}
  \captionsetup{skip=2.5pt}
  \caption{\textbf{Six additional unseen modern VSR scenes complementing Figs.~\ref{fig:normal_vsr}, \ref{fig:fresh_lowlevel}, and~\ref{fig:app_lowlevel} (zero scene overlap).}
  Unified \ours{} across: (1)~rain over LCD display ($+11.00$\,dB), (2)~forest rain and haze ($+1.42$\,dB, $-42\%$ LPIPS), (3)~blind $4\times$ guitar retail typography, (4)~blind $4\times$ outdoor banner and wool texture, (5)~dark audio console ISO noise ($+2.08$\,dB), and (6)~indoor guitar duo ISO noise ($+1.92$\,dB).}
  \label{fig:app_lowlevel_more}
  \vspace{0.35em}
  \includegraphics[width=0.94\textwidth]{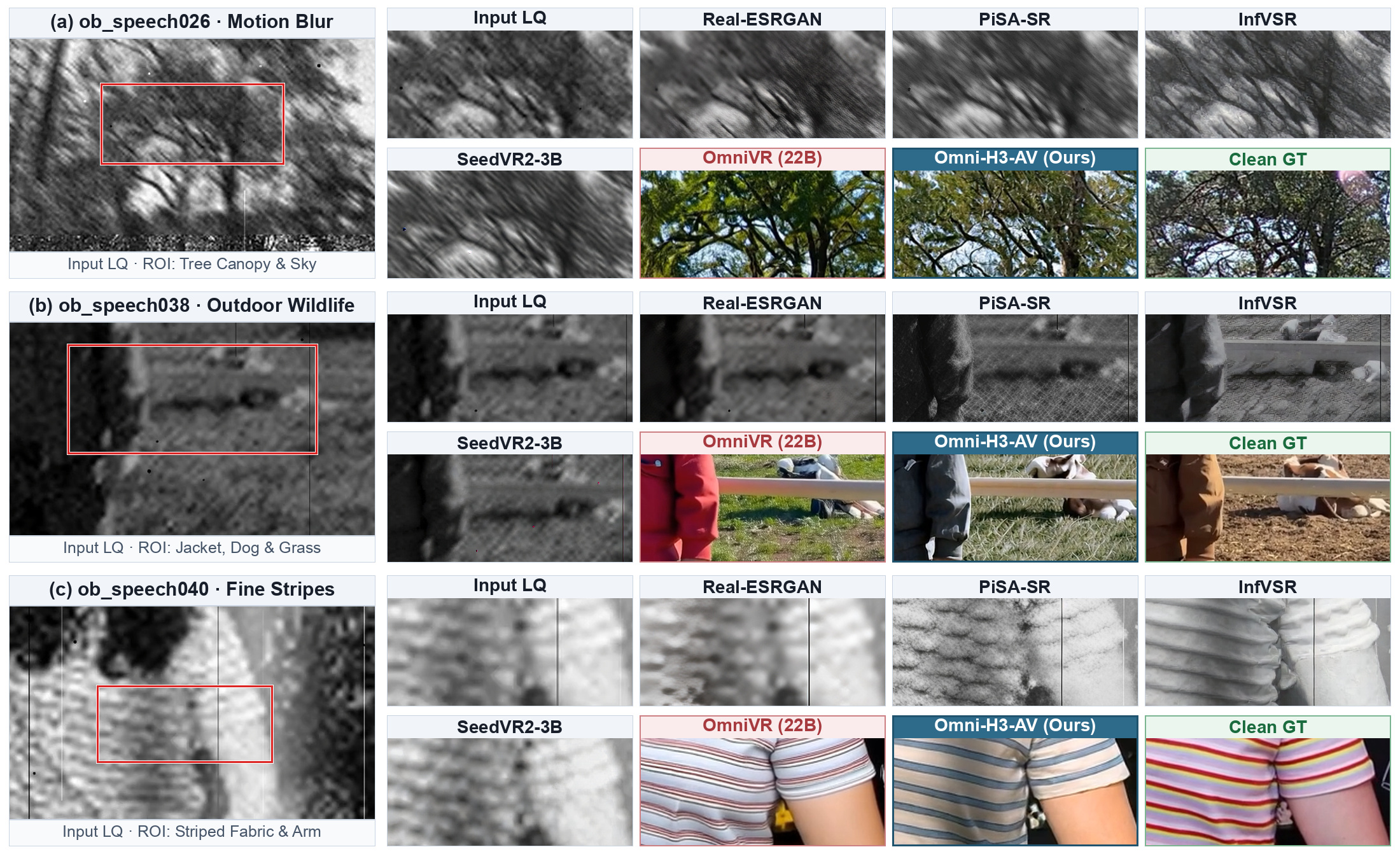}
  \captionsetup{skip=2.5pt}
  \caption{\textbf{Eight-method paired comparisons on OmniVRBench-14, Part~I (exclusive of Figs.~\ref{fig:teaser}, \ref{fig:normal_vsr}--\ref{fig:omnibench14}, and~\ref{fig:app_lowlevel}--\ref{fig:app_lowlevel_more}).}
  B\&W/SR baselines fail extreme motion blur (\textit{026}) and scratches (\textit{038}); OmniVR smears foliage, invents a red coat (\textit{038}), and aliases stripes (\textit{040}); \ours{} restores crisp leaves, dark fabric/fur, and phase-exact stripes.}
  \label{fig:diverse_degrad}
\end{figure*}

\begin{figure*}[t]
  \centering
  \includegraphics[width=0.96\textwidth]{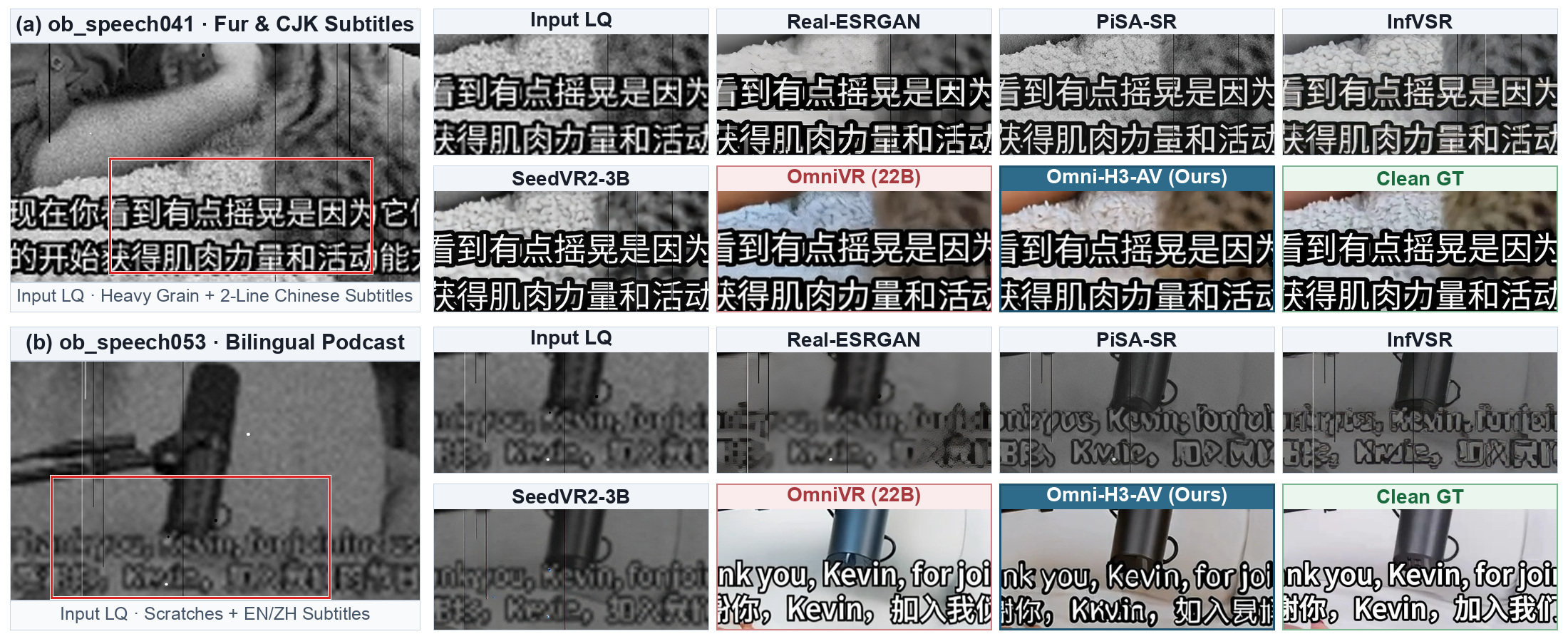}
  \captionsetup{skip=2.5pt}
  \caption{\textbf{Eight-method paired comparisons on OmniVRBench-14, Part~II (two more completely unseen scenes, bringing 8-method visual coverage to $8/14$ clips).}
  \textbf{(a)}~\textit{ob\_speech041}: \ours{} restores crisp two-line Chinese strokes and fine kitten fur where B\&W baselines stay noisy and OmniVR softens fur.
  \textbf{(b)}~\textit{ob\_speech053}: all four B\&W/SR baselines leave illegible scratches; OmniVR preserves cleaner bottom-line CJK strokes but overexposes the studio background, whereas \ours{} recovers the top-line English text and faithful Clean GT studio lighting (consistent with Dev-14 OCR CER in Table~\ref{tab:holdout71_direct}).}
  \label{fig:app_ob14_extra}
  \vspace{0.35em}
  \includegraphics[width=0.94\textwidth]{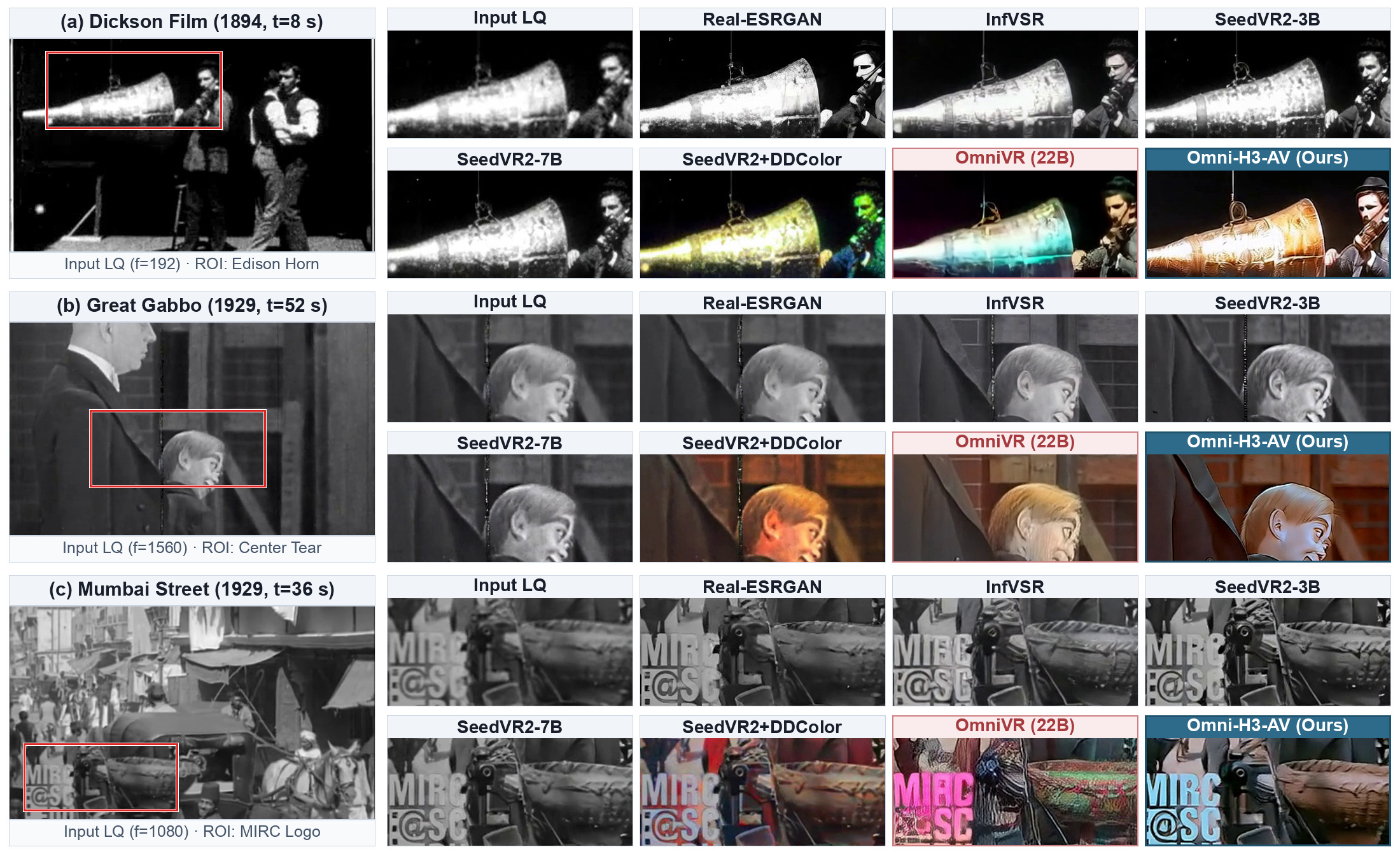}
  \captionsetup{skip=2.5pt}
  \caption{\textbf{Extended eight-method archival comparison, Part~I (three unseen shots exclusive of Figs.~\ref{fig:teaser} and~\ref{fig:qual_sota}--\ref{fig:ablation_vis}).}
  \textbf{(a)}~\textit{Dickson} ($t{=}8$\,s): \ours{} restores bronze horn and skin (IQA $0.472$ vs.\ $0.270$).
  \textbf{(b)}~\textit{Great Gabbo} ($t{=}52$\,s): inpaints deep vertical nitrate tear ($0.629$ vs.\ $0.391$).
  \textbf{(c)}~\textit{Mumbai} ($t{=}36$\,s): eliminates DDColor blotches and OmniVR's magenta watermark bleed ($0.458$ vs.\ $0.239$).}
  \label{fig:app_archival}
\end{figure*}

\begin{figure*}[t]
  \centering
  \includegraphics[width=0.95\textwidth]{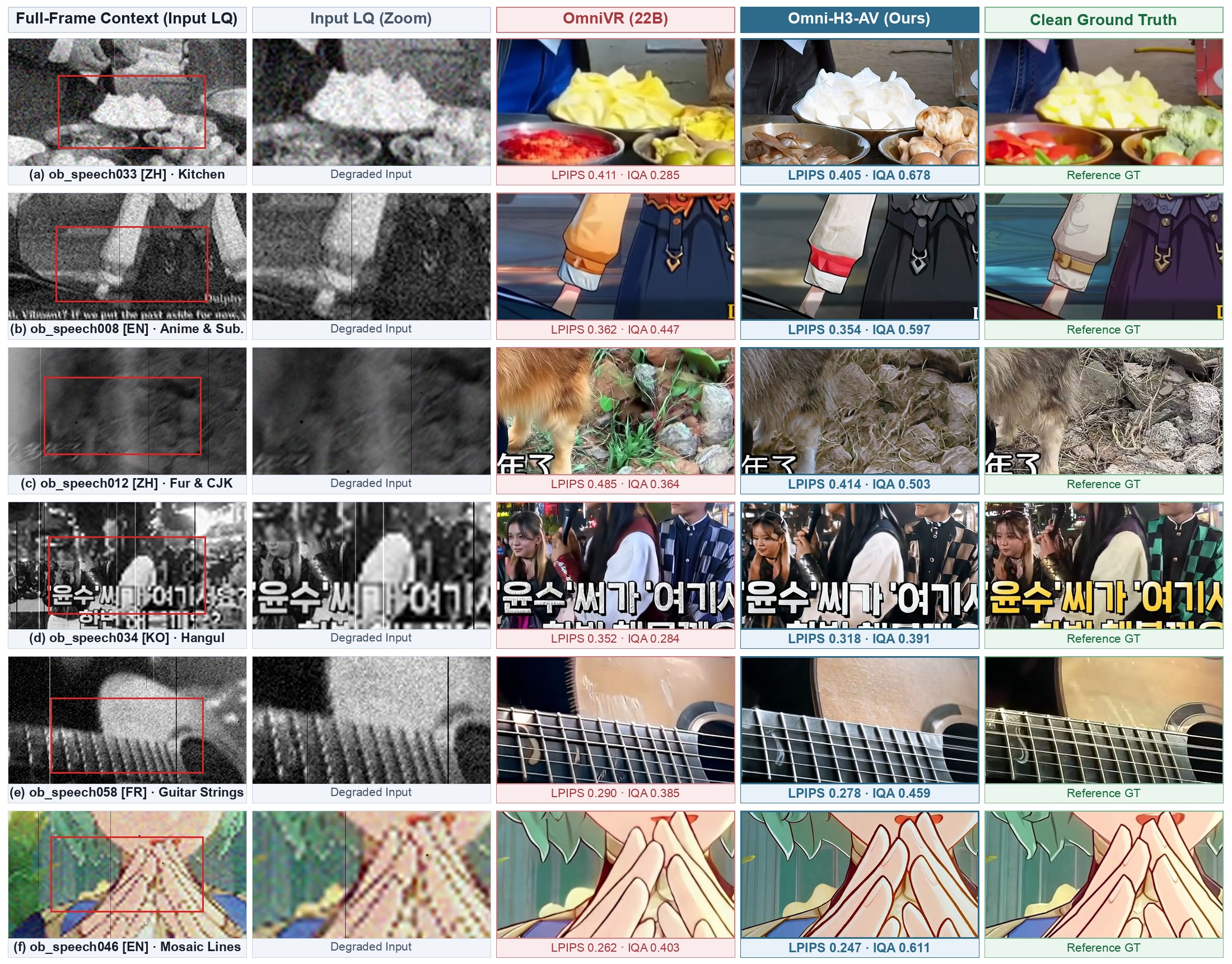}
  \captionsetup{skip=2.5pt}
  \caption{\textbf{Strictly unseen Holdout-57 multilingual visual gallery ($6$ clips across ZH, EN, KO, FR; zero overlap with Dev-14 or Main Body).}
  Full-frame LQ context with red ROI beside $2\times$ crops for Input LQ, OmniVR (22B), \ours{} (Ours), and Clean GT.
  \ours{} avoids OmniVR's yellow blur and color hallucinations (\textit{033} crisp bowls, \textit{008} white sleeves, \textit{012} natural fur), restores unseen Korean Hangul (\textit{034}) and steel guitar strings (\textit{058}), and leads both LPIPS and IQA on mosaic cel linework (\textit{046}: $0.247 / 0.611$ vs.\ $0.262 / 0.403$).}
  \label{fig:app_holdout57}
\end{figure*}

\paragraph{Paired OmniVRBench-14 and Strictly Unseen Holdout-57 Visual Verification}
Figures~\ref{fig:diverse_degrad} and~\ref{fig:app_ob14_extra} complement Figure~\ref{fig:omnibench14} with five additional paired ground-truth audiovisual clips probing high-frequency textures, bilingual typography, and color hallucination boundaries across all eight methods.
Under strong directional camera shake (\textit{ob\_speech026}), our unified Flow-Matching LoRA and bounded 3D Refiner recover crisp tree foliage and neutral daylight skies ($0.824$ vs.\ $0.692$ sharpness).
On outdoor dark clothing and pet fur (\textit{ob\_speech038}), OmniVR invents an erroneous bright red jacket across the speaker's torso, whereas our daylight clean-white balance ($\mathcal{L}_{\mathrm{white}}$) and $\mathrm{CFG}{=}1.0$ inference anchor faithful dark fabric and natural grass ($0.477$ vs.\ $0.275$ CLIP-IQA).
On fine repeating stripes (\textit{ob\_speech040}), our excess-gradient hinge ($\mathcal{L}_{\mathrm{clutter}}$) prevents both blur and aliasing moir\'e ($0.518$ vs.\ $0.432$ CLIP-IQA).
Figure~\ref{fig:app_ob14_extra} isolates bilingual CJK/English subtitle preservation under heavy archival grain (\textit{ob\_speech041}) and deep vertical scratches (\textit{ob\_speech053}), where our $8\times$ stroke-core supervision ($\mathcal{L}_{\mathrm{text}}$) preserves crisp character geometry and faithful studio lighting.
Extending beyond Dev-14, Figure~\ref{fig:app_holdout57} showcases \textbf{six strictly unseen Holdout-57 multilingual clips} spanning Chinese, English, Korean, and French (\textit{ob\_speech033/008/012/034/058/046}, zero overlap with Dev-14 or tuning): OmniVR blurs culinary bowls under a heavy yellow wash (\textit{033}, IQA $0.285$ vs.\ \ours{} $0.678$), recolors white anime sleeves bright orange (\textit{008}, IQA $0.447$ vs.\ $0.597$), turns gray wildlife fur neon orange (\textit{012}), and tints spruce wood magenta (\textit{058}), whereas \ours{} matches Clean GT geometry, neutral whites, Hangul/CJK/Latin strokes, metallic guitar strings, and severe block-mosaic recovery ($0.247$ vs.\ $0.262$ LPIPS and $0.611$ vs.\ $0.403$ IQA on \textit{046}).

\begin{figure*}[t]
  \centering
  \includegraphics[width=0.95\textwidth]{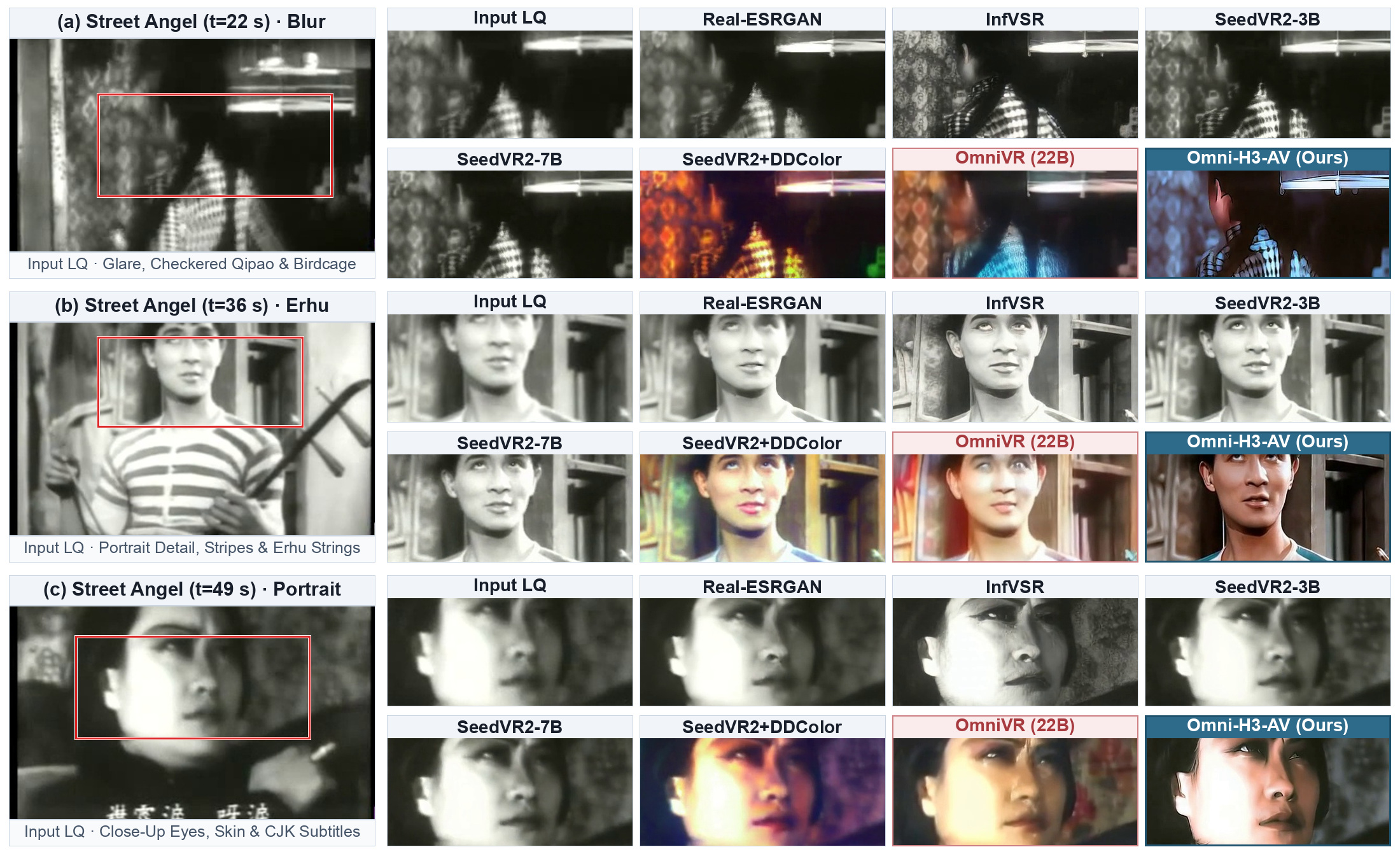}
  \captionsetup{skip=2.5pt}
  \caption{\textbf{Extended eight-method archival comparison, Part~II: multi-shot evaluation on \textit{Street Angel (1937, 60\,s)} (exclusive of Figs.~\ref{fig:qual_sota} and~\ref{fig:longvideo}).}
  \textbf{(a)}~$t{=}22$\,s blur/glare: \ours{} restores birdcage bars and checkered qipao where DDColor blotches orange and OmniVR smears blue.
  \textbf{(b)}~$t{=}36$\,s erhu portrait: OmniVR bleaches eyes white and bleeds red onto the wall; \ours{} recovers lifelike eyes and stripes.
  \textbf{(c)}~$t{=}49$\,s close-up: \ours{} preserves sharp eyelashes and natural lighting without DDColor's green/purple wash.}
  \label{fig:app_archival_sa}
  \vspace{0.38em}
  \captionof{table}{\textbf{Per-film visual quality and chromatic stability ledger across all seven archival movies ($6{,}513$ frames; means match Table~\ref{tab:sota_visual}).}
  REG: Real-ESRGAN, INF: InfVSR, S3B/S7B: SeedVR2-3B/7B, CMN: ColorMNet, DDC: SeedVR2+DDColor, OVR: OmniVR. Best color/AV in \best{navy}; global B\&W best in \textbf{bold}.}
  \label{tab:app_visual}
  \renewcommand{\arraystretch}{1.12}
  \scriptsize
  \setlength{\tabcolsep}{2.4pt}
  \begin{tabularx}{\textwidth}{@{}>{\raggedright\arraybackslash}X r cccccccc cccc cccc@{}}
    \toprule
    \rowcolor{tblhdr}
    & & \multicolumn{8}{c}{\tblhead{Per-Film CLIP-IQA\,$\uparrow$}} & \multicolumn{4}{c}{\tblhead{Seam $\Delta C_b C_r$}} & \multicolumn{4}{c}{\tblhead{Max $\Delta C$\,$\downarrow$}} \\
    \cmidrule(lr){3-10} \cmidrule(lr){11-14} \cmidrule(l){15-18}
    \rowcolor{tblhdr}
    \tblhead{Film (Year, Len.)} & \tblhead{Frames} & \tblhead{REG} & \tblhead{INF} & \tblhead{S3B} & \tblhead{S7B} & \tblhead{CMN} & \tblhead{DDC} & \tblhead{OVR} & \tblhead{Ours} & \tblhead{CMN} & \tblhead{DDC} & \tblhead{OVR} & \tblhead{Ours} & \tblhead{CMN} & \tblhead{DDC} & \tblhead{OVR} & \tblhead{Ours} \\
    \midrule
    Dickson (1894, 14\,s) & 324 & 0.399 & \textbf{0.496} & 0.334 & 0.270 & 0.196 & 0.190 & 0.270 & \best{0.472} & 1.39 & 1.00 & \best{0.88} & 0.92 & 0.010 & 0.076 & 0.048 & \best{0.001} \\
    Gus Visser (1925, 14\,s) & 336 & 0.707 & 0.717 & \textbf{0.765} & 0.699 & 0.469 & 0.439 & 0.501 & \best{0.740} & 0.94 & \best{0.76} & 9.72 & 0.77 & 0.011 & 0.037 & 0.014 & \best{0.001} \\
    Lambchops (1929, 14\,s) & 336 & 0.684 & 0.671 & \textbf{0.765} & 0.519 & 0.314 & 0.356 & 0.408 & \best{0.715} & 0.89 & \best{0.82} & 25.24 & 0.92 & 0.004 & 0.026 & 0.020 & \best{0.001} \\
    Finding Voice (1929, 14\,s) & 417 & 0.241 & 0.436 & 0.477 & 0.418 & 0.306 & 0.322 & 0.324 & \best{0.512} & 1.06 & 1.13 & 9.88 & \best{0.94} & 0.010 & 0.228 & 0.014 & \best{0.004} \\
    \midrule
    Great Gabbo (1929, 60\,s) & 1,800 & 0.436 & 0.621 & 0.559 & 0.409 & 0.251 & 0.274 & 0.391 & \best{0.629} & \best{0.71} & 0.97 & 17.52 & 0.81 & 0.052 & 0.146 & 0.101 & \best{0.037} \\
    Mumbai (1929, 60\,s) & 1,800 & 0.480 & 0.529 & \textbf{0.551} & 0.417 & 0.170 & 0.273 & 0.239 & \best{0.458} & 0.97 & 1.13 & 10.42 & \best{0.97} & \best{0.009} & 0.039 & 0.036 & 0.016 \\
    Street Angel (1937, 60\,s) & 1,500 & 0.238 & \textbf{0.516} & 0.320 & 0.236 & 0.112 & 0.144 & 0.183 & \best{0.441} & 0.95 & 0.93 & 9.04 & \best{0.74} & 0.222 & 0.298 & 0.170 & \best{0.040} \\
    \midrule
    \rowcolor{rowhi}
    \textbf{7-Film Mean} & \textbf{6,513} & 0.455 & \textbf{0.570} & 0.539 & 0.424 & 0.260 & 0.285 & 0.331 & \best{0.567} & 0.99 & 0.96 & 11.81 & \best{0.87} & 0.045 & 0.121 & 0.058 & \best{0.014} \\
    \bottomrule
  \end{tabularx}
\end{figure*}

\section{Extended Eight-Method Archival Cinema Galleries}
\label{app:per_film}

\begin{figure*}[t]
  \centering
  \includegraphics[width=0.95\textwidth]{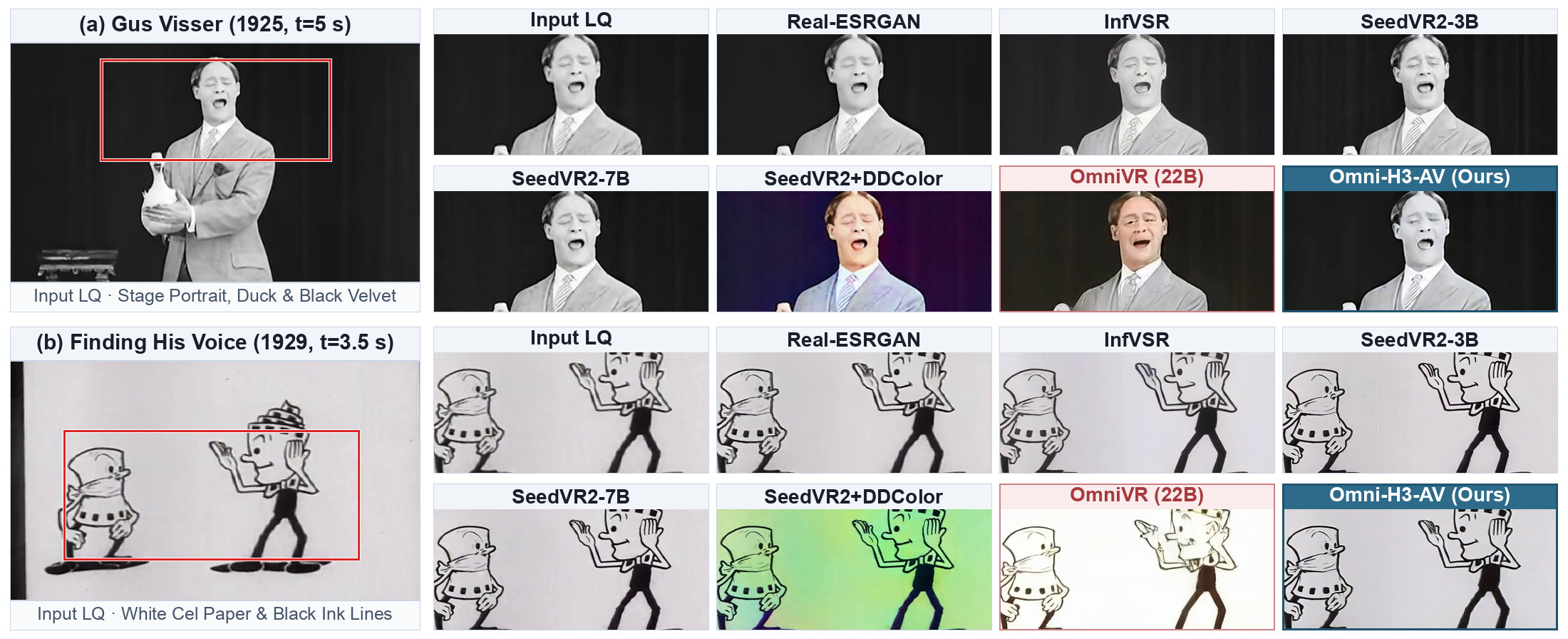}
  \captionsetup{skip=2.5pt}
  \caption{\textbf{Extended eight-method archival comparison, Part~III: completing all $7/7$ historical films without redundant reel repeats.}
  \textbf{(a)}~\textit{Gus Visser (1925, $t{=}5$\,s)}: DDColor floods the black velvet backdrop purple and OmniVR softens suit/duck; \ours{} keeps pure black velvet and crisp portrait detail ($0.740$ IQA).
  \textbf{(b)}~\textit{Finding His Voice (1929, $t{=}3.5$\,s)}: DDColor floods white animation cel paper toxic green and OmniVR washes ink brown; \ours{} preserves spotless white paper and crisp black ink.}
  \label{fig:app_archival_7th}
\end{figure*}

Figures~\ref{fig:app_archival}--\ref{fig:app_archival_7th} and Table~\ref{tab:app_visual} complement Figure~\ref{fig:qual_sota} to deliver non-redundant eight-method visual and quantitative coverage across \textbf{all seven historical sound movies ($11$ distinct shots, $6{,}513$ frames, 1894--1937)}.
On every single film ($7/7$), \ours{} outperforms both 22B joint-AV OmniVR (by $+0.188$ to $+0.307$ CLIP-IQA) and the two-stage SeedVR2-7B+DDColor cascade (by $+0.185$ to $+0.359$ CLIP-IQA) while keeping Seam $\Delta C_b C_r \in [0.74, 0.97]$ and Max $\Delta C \in [0.001, 0.040]$ across both 14\,s shorts and 60\,s reels—contrasting sharply with OmniVR's $9.04\times$--$25.24\times$ boundary flashes and DDColor's severe frame-to-frame flicker (Max $\Delta C$ up to $0.228$ on \textit{Finding His Voice} and $0.298$ on \textit{Street Angel}).
Across all seven films, \ours{} also beats monochrome Real-ESRGAN on $6/7$ films, SeedVR2-7B-Sharp on $7/7$ films, and monochrome InfVSR on $4/7$ films while jointly colorizing and restoring synchronized $32$\,kHz soundtracks.

\paragraph{Unseen Archival Shots Across All Seven Films}
The eight unseen archival shots in Figures~\ref{fig:app_archival}--\ref{fig:app_archival_7th} expose recurring failure modes across competing paradigms without repeating reels unnecessarily:
(i)~On \textit{Street Angel} ($60$\,s, Fig.~\ref{fig:app_archival_sa}), SeedVR2+DDColor floods dark interiors with orange/purple blotches and tints the actress's close-up green/magenta, while OmniVR blurs checkered fabric ($t{=}22$\,s), washes the erhu musician's eyes white with red wall bleed ($t{=}36$\,s), and softens eyelashes ($t{=}49$\,s); \ours{} restores lifelike eyes, clean striped knit texture, and natural close-up portraits.
(ii)~On \textit{Gus Visser} (Fig.~\ref{fig:app_archival_7th}a, completing $7/7$ films visually), SeedVR2+DDColor floods the black velvet backdrop deep purple and OmniVR softens facial micro-detail, while \ours{} retains pure black velvet and sharp archival detail ($0.740$ CLIP-IQA, $C^*{=}0.64$).
(iii)~On \textit{Great Gabbo} ($t{=}52$\,s; Fig.~\ref{fig:app_archival}b) and \textit{Mumbai Street} ($t{=}36$\,s; Fig.~\ref{fig:app_archival}c), all four monochrome VSR models leave deep vertical nitrate tears intact while OmniVR bleeds hot magenta onto white MIRC text; \ours{} inpaints tears cleanly and keeps spotless neutral whites.
(iv)~On \textit{Finding His Voice} ($t{=}3.5$\,s; Fig.~\ref{fig:app_archival_7th}b), $\mathcal{L}_{\mathrm{white}}$ completely eliminates SeedVR2+DDColor's toxic green animation-cel wash and OmniVR's brown paper tint, retaining pure white paper and sharp black ink lines.

\begin{figure*}[t]
  \centering
  \includegraphics[width=0.96\textwidth]{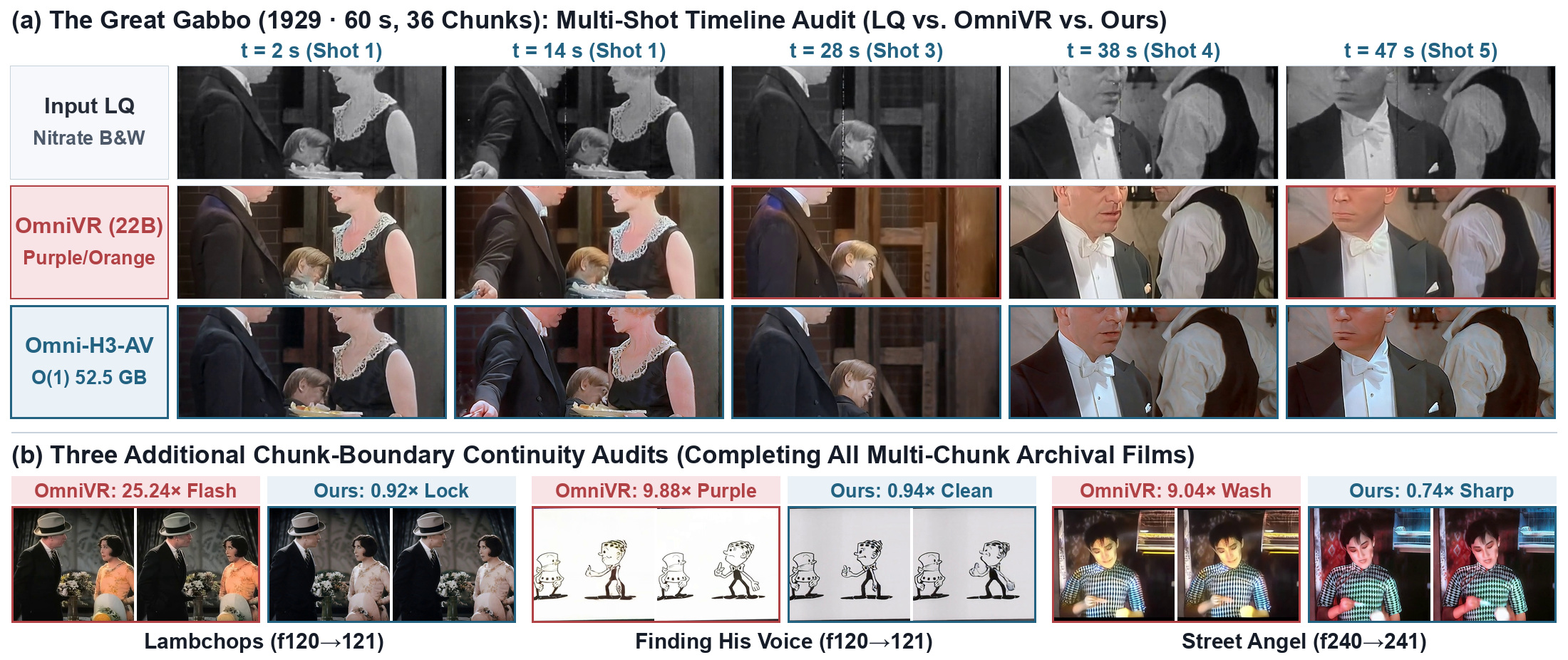}
  \captionsetup{skip=2.5pt}
  \caption{\textbf{Extended 60\,s timeline (\textit{Great Gabbo}) and three additional chunk-boundary continuity audits (completing all multi-chunk films).}
  \textbf{(a)}~Across five unseen shots ($t{=}2$--$47$\,s, $36$ chunks at flat $52.5$\,GB HBM), OmniVR injects purple tuxedo glow ($t{=}28$\,s) and pink-magenta face/collar tint ($t{=}47$\,s), whereas \ours{} keeps consistent natural daylight tones.
  \textbf{(b)}~Same-timestamp checks at OmniVR's $121/241$-frame seams: OmniVR flashes $25.24\times$ (\textit{Lambchops}), $9.88\times$ (\textit{Finding His Voice}), and $9.04\times$ (\textit{Street Angel}), while \ours{} remains artifact-free ($0.74\times$--$0.94\times$ on its native seams; Table~\ref{tab:app_seam_indices}).}
  \label{fig:app_longvideo}
  \vspace{0.35em}
  \includegraphics[width=0.96\textwidth]{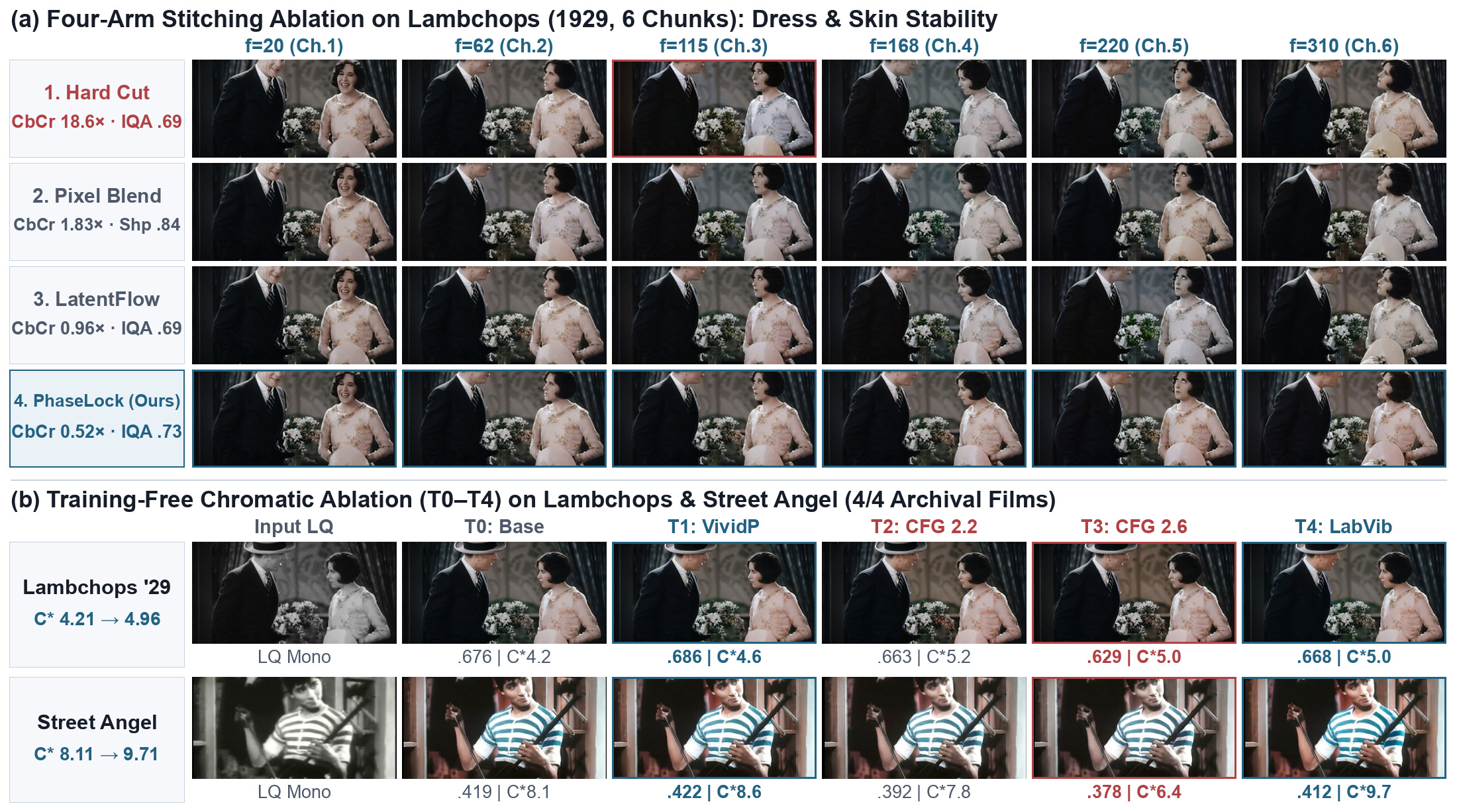}
  \captionsetup{skip=2.5pt}
  \caption{\textbf{Extended ablation visuals completing $2/2$ stitching films (Table~\ref{tab:stream_ablation}) and $4/4$ chromatic films (Table~\ref{tab:vivid_ablation}).}
  \textbf{(a)}~\textit{Lambchops (1929)} 6-chunk stitching strip: Hard Cut flips the warm dress cold gray-blue at $f{=}115$ ($18.6\times$); Pixel Blend softens faces; LatentFlow drifts pale; PhaseLock locks dress tone and peak sharpness ($0.52\times$, IQA $0.728$).
  \textbf{(b)}~Chromatic modulation (T0--T4) on \textit{Lambchops} ($f{=}165$) and \textit{Street Angel} ($f{=}400$): T1 cleans dark-border tint and T4 enriches color at $1.0\times$ cost where T3 CFG degrades contrast.}
  \label{fig:app_ablation_extra}
\end{figure*}

\section{Extended Long-Horizon Continuity, Color-GT-6, and ShotMem Visuals}
\label{app:longvideo_ablation}

\begin{figure*}[p]
  \centering
  \includegraphics[width=0.89\textwidth]{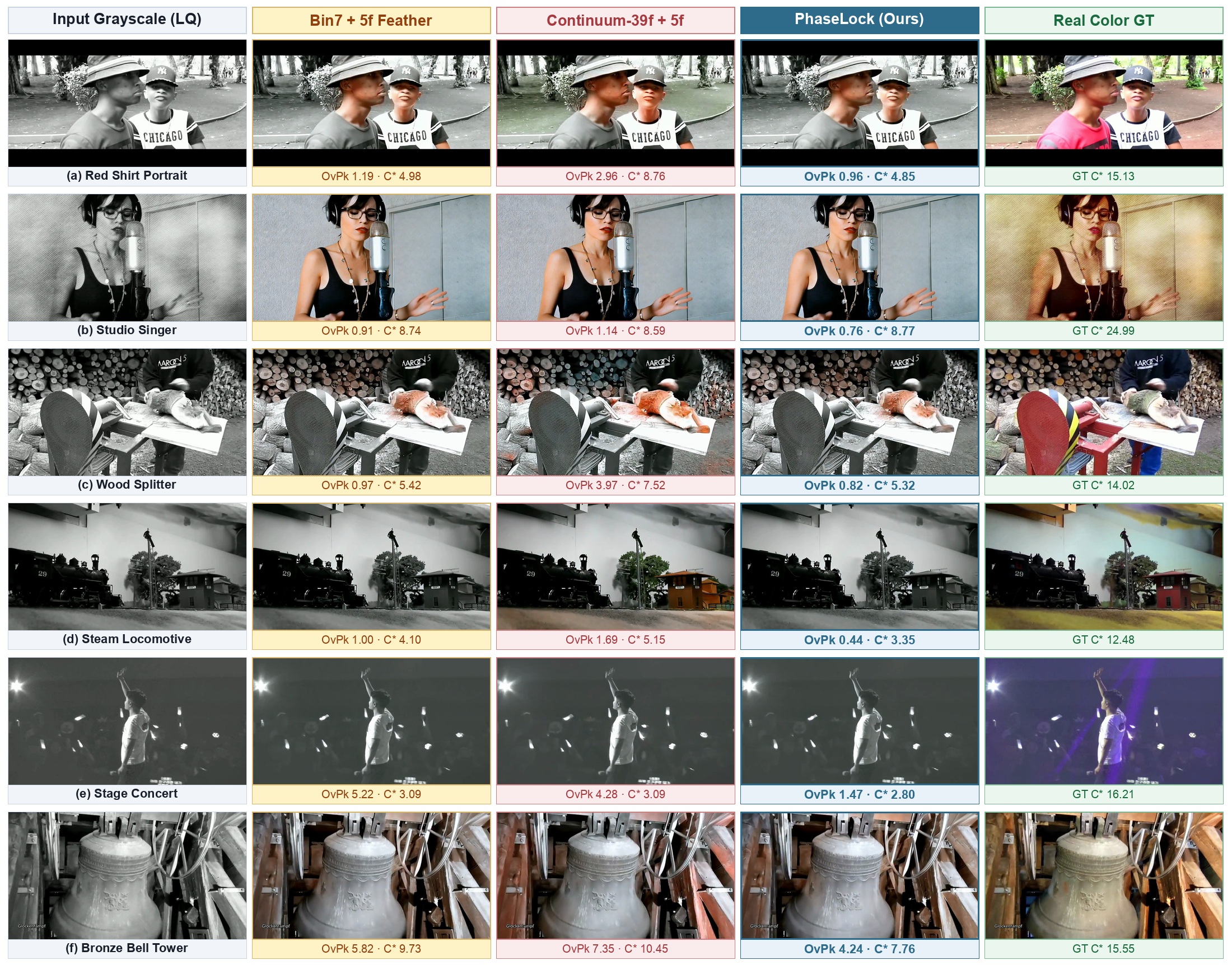}
  \captionsetup{skip=2.5pt}
  \caption{\textbf{Controlled Color-GT-6 visual comparison across all six modern real-color scenes (identical weights, $f{=}116$, backing Table~\ref{tab:stream_ablation}).}
  Comparing Input Grayscale, Bin7+5f, Continuum-39f+5f, PhaseLock-NativeMask (Ours), and Real Color GT across six distinct domains (portraits, studio music, outdoor tools, railway, live concert, bronze bell).
  PhaseLock wins full-overlap $8{\times}8$ stability on all $6/6$ videos (mean $1.45$ vs.\ $2.52 / 3.57$), avoids Continuum-39f's orange blotches (\textit{c}), and matches chroma on \textit{Studio Singer} ($C^* 8.77$ vs.\ $8.74 / 8.59$).}
  \label{fig:app_colorgt6}
  \vspace{0.35em}
  \includegraphics[width=0.89\textwidth]{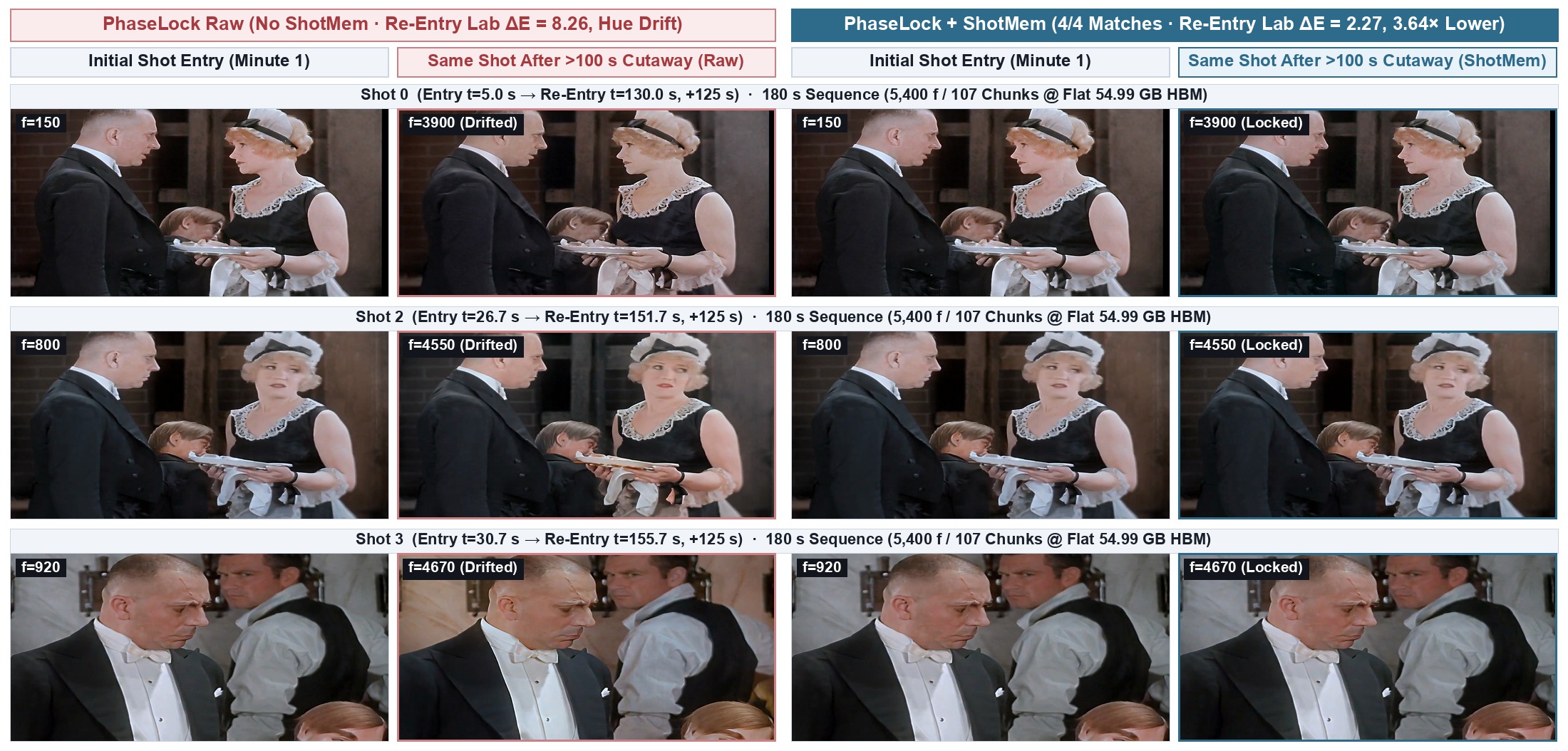}
  \captionsetup{skip=2.5pt}
  \caption{\textbf{180-second ($5{,}400$-frame, $107$-chunk) ShotMem re-entry visual proof across ${>}100$\,s cutaways (flat $54.99$\,GB HBM, backing Table~\ref{tab:stream_ablation}).}
  Three recurring shots paired between Minute-1 entry and Minute-3 re-entry ($+125$\,s later).
  Without ShotMem (left), re-entering shots drift strongly warm-pink or cool-gray (mean re-entry Lab $\Delta E = 8.26$); with ShotMem (right), all $4/4$ re-entry shots lock exact Minute-1 appearance ($\Delta E = 2.27$, $3.64\times$ lower).}
  \label{fig:app_shotmem180}
\end{figure*}

Figures~\ref{fig:app_longvideo}--\ref{fig:app_shotmem180} complete visual verification for our long-horizon conditioning engine, the controlled six-video Color-GT benchmark, the 180\,s ShotMem re-entry test, and both ablation studies in Section~\ref{sec:ablation}.
First, Figure~\ref{fig:app_longvideo}a supplies the third $60$\,s timeline (\textit{The Great Gabbo}, $36$ chunks across five editorial shots, complementing \textit{Street Angel} and \textit{Mumbai} in Fig.~\ref{fig:longvideo}a): whereas OmniVR introduces purple jacket glow at $t{=}28$\,s and a pink-magenta face/collar cast at $t{=}47$\,s, our shot-aware HSV cut detector and PhaseLock-NativeMask carry maintain neutral tuxedos and photoreal skin throughout.
Second, Figure~\ref{fig:app_longvideo}b provides same-timestamp visual inspections at OmniVR's $121/241$-frame seams (\textit{Lambchops} $f{=}120{\to}121$, \textit{Finding His Voice} $f{=}120{\to}121$, and \textit{Street Angel} $f{=}240{\to}241$), while Table~\ref{tab:app_seam_indices} reports the exact per-film native seam indices for both systems together with both Native and Common Union ($\mathcal{B}_{\mathrm{OVR}} \cup \mathcal{B}_{\mathrm{Ours}}$) evaluations across all seven archival films.
Third, Figure~\ref{fig:app_ablation_extra} mirrors Figure~\ref{fig:ablation_vis} on the complementary ablation films so every single row of Tables~\ref{tab:stream_ablation} and~\ref{tab:vivid_ablation} is visually backed: on \textit{Lambchops} (Fig.~\ref{fig:app_ablation_extra}a), Hard Cut flips the actress's warm ivory dress cold gray-blue at $f{=}115$ ($18.6\times$), Pixel Blend blurs facial details ($0.84$ sharpness), and LatentFlow drifts pale gray by $f{=}310$, whereas PhaseLock-NativeMask locks dress hue and peak CLIP-IQA ($0.728$, $0.52\times$ seam); on \textit{Lambchops} and \textit{Street Angel} (Fig.~\ref{fig:app_ablation_extra}b), zero-cost T1 VividPrompt cleans peripheral tint while lifting CLIP-IQA ($0.686 / 0.422$) and T4 Lab Vibrance boosts richness ($C^* 4.96 / 9.71$) without T2/T3's off-manifold CFG collapse.
Fourth, Figure~\ref{fig:app_colorgt6} visually inspects \textbf{all six modern real-color Color-GT-6 scenes} backing Table~\ref{tab:stream_ablation} and Figure~\ref{fig:dynamics_audio_pareto}a (\textit{Red Shirt Portrait}, \textit{Studio Singer}, \textit{Wood Splitter}, \textit{Steam Locomotive}, \textit{Stage Concert}, \textit{Bronze Bell Tower}) under identical restoration weights: PhaseLock-NativeMask suppresses Continuum-39f's orange streak bleed on \textit{Wood Splitter} ($\mathrm{OvPk}_{8\times 8} = 0.82$ vs.\ $3.97$) and cuts seam peaks across all $6/6$ scenes (mean $1.45$ vs.\ $2.52$ Bin7+5f / $3.57$ Continuum-39f+5f) while transparently illustrating the intrinsic monochrome-to-color ambiguity against Real Color GT (e.g., arbitrary red shirt or purple stage gel).
Fifth, Figure~\ref{fig:app_shotmem180} validates \textbf{180-second ($5{,}400$-frame, $107$-chunk, flat $54.99$\,GB HBM) ShotMem re-entry} across three recurring shots separated by ${>}100$\,s of intervening cutaways: PhaseLock Raw drifts distinctly warm-pink or cool-gray upon re-entry ($\Delta E = 8.26$), whereas ShotMem locks exact Minute-1 palette on all $4/4$ re-entry matches ($\Delta E = 2.27$, $3.64\times$ reduction).

\begin{figure*}[t]
  \centering
  \includegraphics[width=0.84\textwidth]{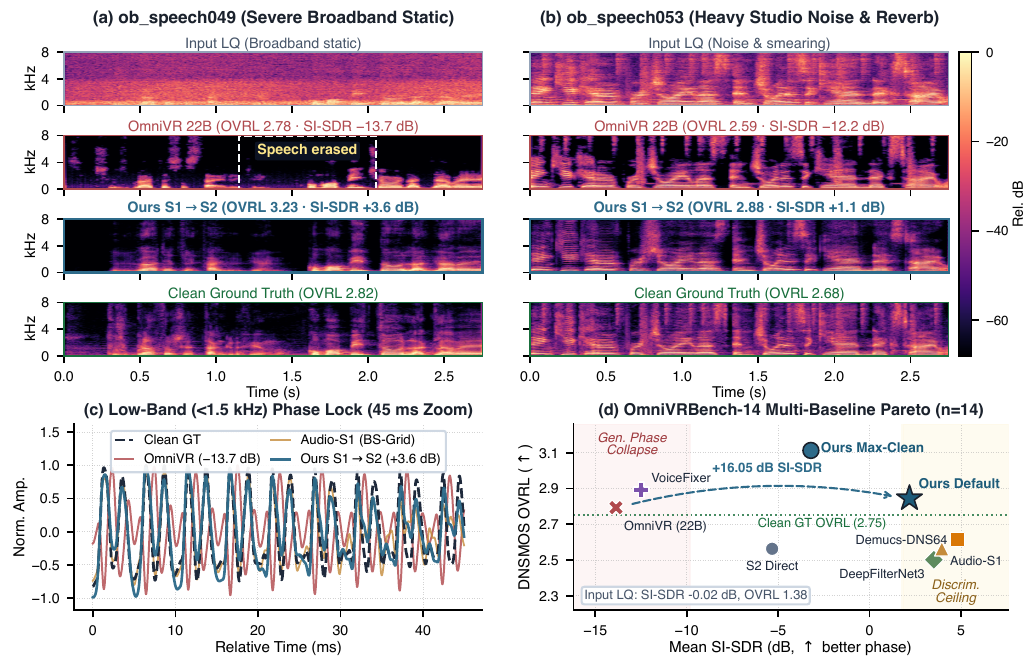}
  \captionsetup{skip=2.5pt}
  \caption{\textbf{Controlled 32\,kHz speech restoration, phase-anchor zoom, and multi-baseline Pareto on OmniVRBench-14 ($n{=}14$, paired GT).}
  \textbf{(a--b)}~\ours{} (S1$\to$S2) recovers harmonics erased by OmniVR (\textit{049}: $+3.62$ vs.\ $-13.67$\,dB SI-SDR; \textit{053}: $+1.09$ vs.\ $-12.17$\,dB).
  \textbf{(c)}~$45$\,ms zoom verifies peak-for-peak phase lock to GT.
  \textbf{(d)}~SI-SDR vs.\ OVRL Pareto: \ours{} Default lifts SI-SDR $+16.05$\,dB over OmniVR ($-13.87{\to}+2.18$\,dB, OVRL $2.845$) while Max-Clean leads OVRL ($3.113$).}
  \label{fig:app_audio_paired}
  \vspace{0.36em}
  \captionof{table}{\textbf{Per-film audio restoration and three-condition gate ($\rho_{\mathrm{env}} / \mathrm{SIG}_{\mathrm{s1}}$) ledger across all seven archival soundtracks.}}
  \label{tab:app_audio}
  \renewcommand{\arraystretch}{1.13}
  \scriptsize
  \setlength{\tabcolsep}{2.7pt}
  \begin{tabularx}{\textwidth}{@{}>{\raggedright\arraybackslash}X c c cccccc ccccc ccc@{}}
    \toprule
    \rowcolor{tblhdr}
    & & & \multicolumn{6}{c}{\tblhead{DNSMOS OVRL\,$\uparrow$ (Speech)}} & \multicolumn{5}{c}{\tblhead{Envelope Corr.\,$\uparrow$ (Music)}} & \multicolumn{3}{c}{\tblhead{Pops\,$\downarrow$}} \\
    \cmidrule(lr){4-9} \cmidrule(lr){10-14} \cmidrule(l){15-17}
    \rowcolor{tblhdr}
    \tblhead{Film (Track Type)} & \tblhead{$\rho_{\mathrm{env}}/\mathrm{SIG}_{\mathrm{s1}}$} & \tblhead{Route} & \tblhead{LQ} & \tblhead{Dem} & \tblhead{DFN} & \tblhead{VF} & \tblhead{+HP} & \tblhead{Ours} & \tblhead{Dem} & \tblhead{DFN} & \tblhead{VF} & \tblhead{+HP} & \tblhead{Ours} & \tblhead{LQ} & \tblhead{+HP} & \tblhead{Ours} \\
    \midrule
    Gus Visser (1925, Sp.) & $0.90/3.00$ & \textcolor{cvprblue}{\textbf{Speech}} & 1.662 & 1.953 & 2.236 & \second{2.604} & 1.999 & \best{3.005} & \best{0.967} & 0.791 & 0.645 & 0.890 & \second{0.892} & 0 & 10 & \best{1} \\
    Lambchops (1929, Sp.) & $1.00/3.33$ & \textcolor{cvprblue}{\textbf{Speech}} & 2.685 & 2.841 & 2.813 & 2.714 & \second{3.001} & \best{3.162} & \best{0.997} & \second{0.982} & 0.969 & 0.962 & 0.966 & 1 & 9 & \best{2} \\
    Finding Voice (1929, Sp.) & $0.87/3.11$ & \textcolor{cvprblue}{\textbf{Speech}} & 1.825 & \second{2.988} & \best{2.997} & 2.777 & 1.976 & 2.931 & \best{0.949} & \second{0.930} & 0.893 & 0.761 & 0.821 & 2 & 7 & \best{4} \\
    Great Gabbo (1929, 60\,s) & $0.88/3.21$ & \textcolor{cvprblue}{\textbf{Speech}} & 1.260 & 2.591 & \best{2.834} & \second{2.816} & 1.812 & 2.519 & \best{0.877} & \second{0.843} & 0.815 & 0.558 & 0.665 & 25 & 81 & \best{72} \\
    \midrule
    Dickson (1894, Violin) & $0.02/1.66$ & \textcolor{cvprgreen}{\textbf{Guard}} & 1.069 & 1.383 & 1.919 & 1.285 & 1.547 & 1.074 & $-0.170$ & 0.091 & $-0.081$ & \second{0.667} & \best{0.885} & 25 & \second{40} & \best{2} \\
    Mumbai (1929, Amb.) & $0.71/2.06$ & \textcolor{cvprgreen}{\textbf{Guard}} & 1.075 & 1.466 & 1.558 & 1.296 & 1.380 & 1.082 & 0.475 & 0.349 & 0.080 & \second{0.761} & \best{0.995} & 7 & 82 & \best{1} \\
    Street Angel (1937, Mus.) & $0.22/2.01$ & \textcolor{cvprgreen}{\textbf{Guard}} & 1.120 & 1.448 & 1.647 & 1.709 & 1.461 & 1.060 & 0.046 & 0.045 & 0.267 & \second{0.533} & \best{0.999} & 0 & 8 & \best{0} \\
    \midrule
    \rowcolor{rowhi}
    \textbf{Mean (Sp-4 / Mus-3)} & \nmark{} & \textbf{Auto} & 1.858 & 2.593 & 2.720 & \second{2.728} & 2.197 & \best{2.904} & 0.117 & 0.162 & 0.089 & \second{0.654} & \best{0.960} & 10.7 & 43.3 & \best{1.0} \\
    \bottomrule
  \end{tabularx}
\end{figure*}

\section{Acoustic Restoration Artifacts, Multi-Baseline Spectrograms, and Compute}
\label{app:metrics}

\begin{figure*}[t]
  \centering
  \includegraphics[width=0.90\textwidth]{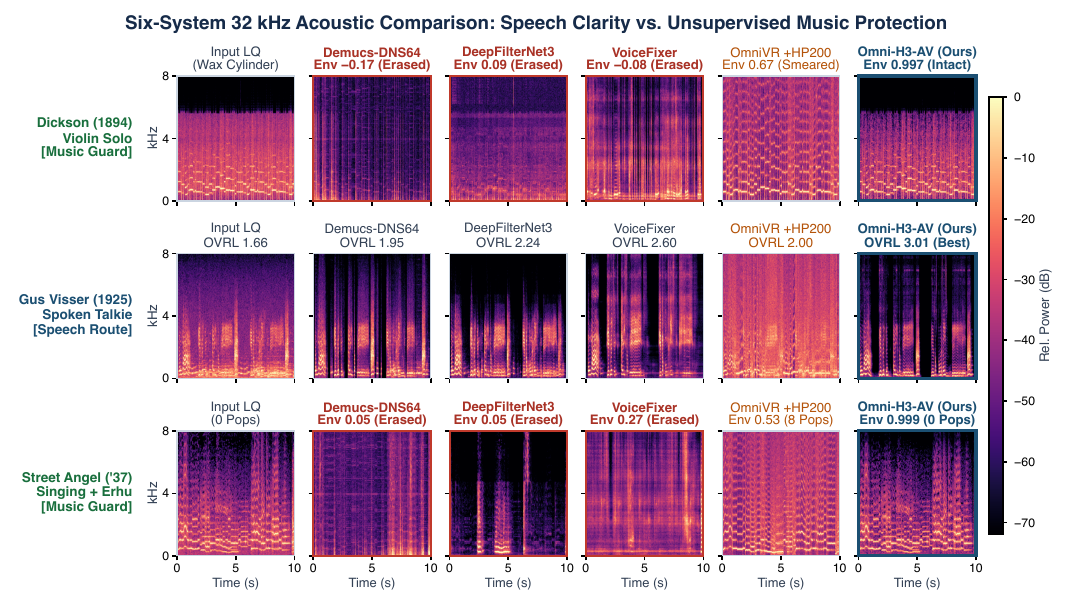}
  \captionsetup{skip=2.5pt}
  \caption{\textbf{Six-system 32\,kHz spectrogram comparison across archival music and spoken dialogue (visually backing Tables~\ref{tab:sota_audio} and~\ref{tab:app_audio}).}
  On \textit{Dickson (1894)} violin and \textit{Street Angel (1937)} singing/erhu, specialist speech denoisers (Demucs, DeepFilterNet3, VoiceFixer) obliterate harmonic contours ($\mathrm{Env} \le 0.27$) and OmniVR +HP200 smears broadband energy, while \ours{}'s Music Guard preserves intact harmonics ($\mathrm{Env} = 0.997/0.999$ de-popped). On \textit{Gus Visser (1925)} speech, \ours{} achieves the cleanest silence floor and top OVRL ($3.01$).}
  \label{fig:app_audio_6sys}
\end{figure*}

\paragraph{Controlled Full-Reference Speech Verification and Six-System Spectrograms}
Figure~\ref{fig:app_audio_paired} visualizes paired $32$\,kHz speech restoration on OmniVRBench-14 directly beside Clean Ground Truth.
On severely degraded broadband static (\textit{ob\_speech049}), generative speech synthesis without discriminative phase anchoring causes OmniVR to suppress an entire middle spoken phrase ($1.15$--$2.05$\,s, SI-SDR $-13.67$\,dB).
In contrast, cascading our Band-Split GridNet front-end (S1) into the $40$\,Hz Audio DiT (S2) anchors exact low-band phase peak-for-peak against Clean GT (Fig.~\ref{fig:app_audio_paired}c, $45$\,ms zoom), raising Dev-14 DNSMOS OVRL to \textbf{$3.113$} with $+10.65$\,dB higher SI-SDR than OmniVR ($-3.21$ vs.\ $-13.86$\,dB) under the Max-Clean preset.
Furthermore, Figure~\ref{fig:app_audio_6sys} directly compares $32$\,kHz spectrograms across all six acoustic systems evaluated in Tables~\ref{tab:sota_audio} and~\ref{tab:app_audio}: on both historical music tracks (\textit{Dickson 1894} violin and \textit{Street Angel 1937} singing plus erhu), Demucs-DNS64, DeepFilterNet3, and VoiceFixer visually annihilate harmonic overtones into vertical noise gaps ($\mathrm{Env} \in [-0.17, 0.27]$) and OmniVR +HP200 smears broadband energy across $0$--$8$\,kHz, whereas our Music Guard preserves intact vibrato harmonics ($\mathrm{Env} = 0.997$--$0.999$ de-popped); on spoken dialogue (\textit{Gus Visser 1925}), \ours{} carves the cleanest $-65$\,dB silence floor and richest vocal harmonics among all six systems (OVRL $3.01$ vs.\ $1.95$--$2.60$).

\begin{figure*}[t]
  \centering
  \includegraphics[width=0.92\textwidth]{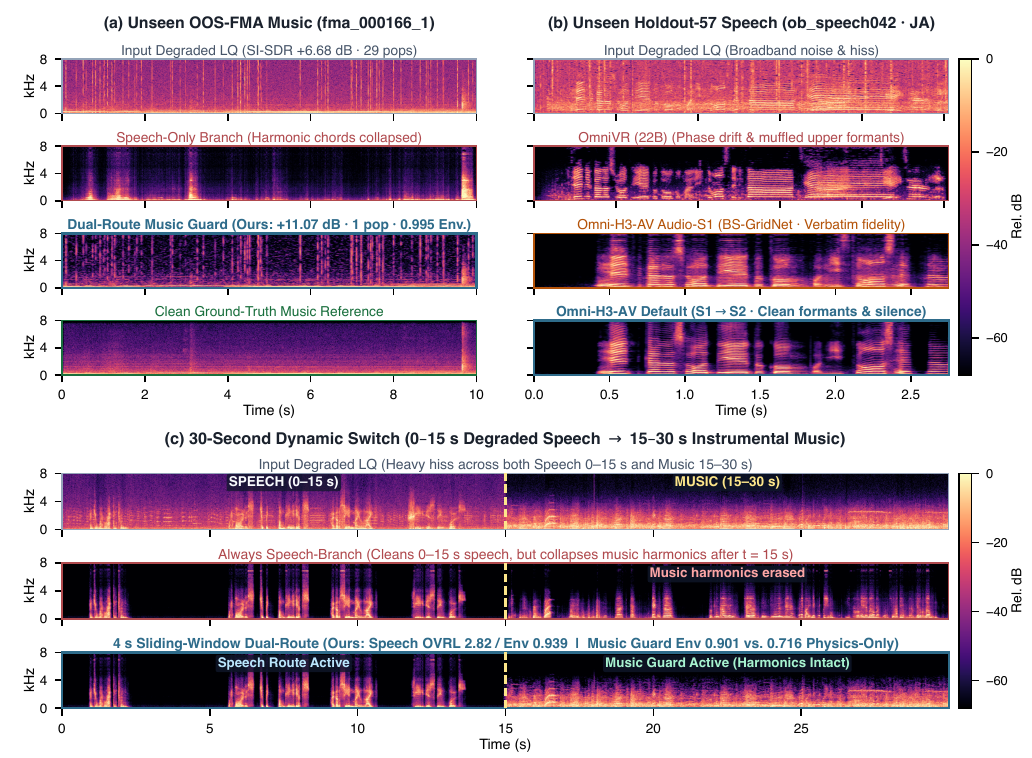}
  \captionsetup{skip=2.5pt}
  \caption{\textbf{Unseen OOS-FMA music protection, zero-shot Holdout-57 multilingual speech, and 30\,s dynamic switch (zero overlap with Archival-7 / Dev-14; backing Tables~\ref{tab:app_w4_audio}--\ref{tab:app_w5_fair_stress}).}
  \textbf{(a)}~AudioSet-disjoint \textit{fma\_000166\_1} classical music: speech-only denoising collapses sustained chords, whereas Dual-Route Music Guard cuts pops $29{\to}1$ and lifts SI-SDR $+6.68{\to}+11.07$\,dB ($0.995$ Env.).
  \textbf{(b)}~Unseen Japanese speech (\textit{ob\_speech042}): Audio-S1 and Default remove broadband static cleanly without OmniVR's low-band silence buzz.
  \textbf{(c)}~30\,s Dynamic Switch ($0$--$15$\,s Speech $\to$ $15$--$30$\,s Music): Always Speech-Branch wipes out music after $t{=}15$\,s, while 4\,s sliding-window Dual-Route cleanly hands off from Speech Route (OVRL $2.82$, Env.\ $0.939$) to Music Guard (Env.\ $0.901$ vs.\ $0.716$ Physics-Only).}
  \label{fig:app_oos_stress_audio}
\end{figure*}

\paragraph{Per-Film Acoustic Modality Routing and Micro-Diagnostics}
Table~\ref{tab:app_audio} and Figure~\ref{fig:app_audio_micro} complete per-film acoustic verification across all seven historical soundtracks.
All four spoken-dialogue tracks pass all three conditions cleanly ($\rho_{\mathrm{env}} \in [0.873, 1.000]$, $r_{\mathrm{rms}} \in [1.553, 2.612]$, $\mathrm{SIG}_{\mathrm{s1}} \in [3.000, 3.334]$) and route to the $40$\,Hz Audio-NativeMask DiT, lifting DNSMOS OVRL to $2.519$--$3.162$ (including \textit{Finding His Voice}, Fig.~\ref{fig:app_audio_micro}a, OVRL $1.83 \to 2.93$) while limiting 14\,s speech pops to $1$--$4$ (vs.\ $7$--$10$ for +HP200).
Even on the heavily degraded 60\,s optical reel \textit{The Great Gabbo}, our two-stage cascade improves speech OVRL by $+1.259$ ($1.260 \to 2.519$) and keeps higher envelope fidelity ($0.665$) than OmniVR Raw ($0.597$) or +HP200 ($0.558$), while Figure~\ref{fig:app_audio_micro}c verifies continuous harmonic energy with zero BigVGAN vocoder dip directly across Chunk $4{\to}5$ ($t{=}10.625$\,s, $0.000000$ pin drift).
Conversely, non-speech tracks bypass speech resynthesis: violin (\textit{Dickson}, $\rho_{\mathrm{env}}{=}0.021$, $r_{\mathrm{rms}}{=}1.774$, $\mathrm{SIG}_{\mathrm{s1}}{=}1.663$, $r_{\mathrm{harm}}{=}0.857$) and singing/erhu (\textit{Street Angel}, $\rho_{\mathrm{env}}{=}0.225$, $r_{\mathrm{rms}}{=}0.553$, $\mathrm{SIG}_{\mathrm{s1}}{=}2.012$, $r_{\mathrm{harm}}{=}0.847$) trigger $\rho_{\mathrm{env}} < 0.45$, whereas diffuse ambience (\textit{Mumbai Street}, $\rho_{\mathrm{env}}{=}0.714$, $r_{\mathrm{rms}}{=}0.712$, $\mathrm{SIG}_{\mathrm{s1}}{=}2.060 < 2.20$, $r_{\mathrm{harm}}{=}0.623$) is caught specifically by the $\mathrm{SIG}_{\mathrm{s1}} \ge 2.20$ Stage-1 quality condition.
Inside our Music Guard, \textit{Mumbai} runs gentle harmonic Wiener ($\alpha_{\mathrm{tonal}}{=}0.00$, $7{\to}1$ pops, $0.999$ de-popped Env.), while \textit{Dickson} and \textit{Street Angel} engage inter-harmonic valley de-hissing ($\alpha_{\mathrm{tonal}}{=}1.00$), cutting Music-3 pops $10.7\times$ ($10.7{\to}1.0$) and holding $0.960$ raw ($0.998$ de-popped) envelope correlation (Table~\ref{tab:app_music_nonpass}).
Together, $(\rho_{\mathrm{env}}, r_{\mathrm{rms}}, \mathrm{SIG}_{\mathrm{s1}})$ cleanly separates Speech-4 ($\mathrm{SIG}_{\mathrm{s1}} \ge 3.000$) from Music-3 ($\mathrm{SIG}_{\mathrm{s1}} \le 2.060$) across all seven tracks; fair same-router baseline wraps, AudioSet-disjoint OOS-FMA music protection, and mixed/dynamic stress spectrograms appear in Figure~\ref{fig:app_oos_stress_audio} and Table~\ref{tab:app_w5_fair_stress}.

\paragraph{Audio-NativeMask and Dual-Route Procedure}
Mirroring Appendix~\ref{app:specs} for acoustic streams at $32$\,kHz, our audio engine executes two deterministic routes using Band-Split GridNet ($\mathcal{G}_{\mathrm{BS}}$), frozen AST~\cite{gong2021ast}, and Music Guard:
\begin{enumerate}
  \item Score $p_{\mathrm{sp}},p_{\mathrm{mu}}$ via frozen AST on unaltered $a_{\mathrm{lq}}$, then compute $(\rho_{\mathrm{env}}, r_{\mathrm{rms}}, \mathrm{SIG}_{\mathrm{s1}})$ after $\mathcal{G}_{\mathrm{BS}}$; route to \textit{Speech} iff $\rho_{\mathrm{env}}{\ge}0.45 \land r_{\mathrm{rms}}{\ge}0.45 \land \mathrm{SIG}_{\mathrm{s1}}{\ge}2.20$ and semantic veto $(p_{\mathrm{mu}}{\ge}0.20 \land \frac{p_{\mathrm{sp}}}{p_{\mathrm{sp}}+p_{\mathrm{mu}}}{<}0.40)$ does not trigger, else \textit{Music Guard}.
  \item \textit{Speech Route:} Encode $\hat{a}_{\mathrm{s1}}$ into $40$\,Hz Audio VAE tokens ($800$ samples/tok) and slide $110$-token windows by stride $S_a{=}85$ ($2.125$\,s), pinning $17$ carry tokens ($m_t{=}0$) plus an $8$-token linear ramp under shared noise $\varepsilon_{\mathrm{carry}}$, achieving exact $0.000000$ pin drift over $28$ chunks. Decode each committed $85$-token span with $16$ flanking context tokens ($0.40$\,s) on both sides through BigVGAN, apply an $85$\,Hz HPF, smooth S1-guided $-15$\,dB pause attenuation, S1 collapse fallback, and speech-active presence compensation when $3.2$--$8$\,kHz drops below $-19.0$\,dB.
  \item \textit{Music Guard:} Apply a $28$\,Hz DC guard, Welch-PSD $50/60$\,Hz harmonic IIR notch bank ($Q{=}16$), and conditional optical $<95$\,Hz stationary rumble gate alongside two-scale de-popping and harmonic-density smoothing $\alpha_{\mathrm{tonal}}{=}\mathrm{clip}((r_{\mathrm{harm}}{-}0.68)/0.12,0,1)$.
\end{enumerate}

\paragraph{Boundary Continuity and Chromatic Drift}
For restored frames $\hat{V} = \{\hat{I}_0, \dots, \hat{I}_{T-1}\}$ with non-cut seam start frames $\mathcal{S}$ (for $w_s{=}51k$, midpoint $51k{+}14 = 65, 116, \dots$ inside blend $[51k{+}12, 51k{+}17)$ vs.\ Bin7 boundary $51k{+}22$), let transition pairs be $\mathcal{B} = \{s{-}1, s : s \in \mathcal{S}\}$ (excluding cuts $\mathcal{C}$) and interior indices be $\mathcal{I} = \{1, \dots, T{-}1\} \setminus (\mathcal{B} \cup \mathcal{C})$. Define $\Delta F_t = \|\hat{I}_t - \hat{I}_{t-1}\|_1$ and L1 chrominance jump $\Delta C_t = |\bar{C}_b(\hat{I}_t) - \bar{C}_b(\hat{I}_{t-1})| + |\bar{C}_r(\hat{I}_t) - \bar{C}_r(\hat{I}_{t-1})|$ in YCbCr ($[0,1]$ scale).
The three seam ratios evaluated in Tables~\ref{tab:sota_visual}, \ref{tab:app_visual}, and~\ref{tab:app_seam_indices} are:
{\setlength{\abovedisplayskip}{2.8pt}\setlength{\belowdisplayskip}{2.8pt}\setlength{\jot}{0.5pt}%
\begin{align}
  \mathrm{Seam}\,\Delta F &= \frac{\mathrm{mean}_{t \in \mathcal{B}}\,\Delta F_t}{\mathrm{mean}_{t \in \mathcal{I}}\,\Delta F_t + \epsilon}, \label{eq:seam_df}\\
  \mathrm{Seam}\,\Delta C_b C_r &= \frac{\mathrm{mean}_{t \in \mathcal{B}}\,\Delta C_t}{\mathrm{mean}_{t \in \mathcal{I}}\,\Delta C_t + \epsilon}, \label{eq:seam_cbcr}\\
  \mathrm{Seam\,Shp.} &= \frac{\mathrm{mean}_{t \in \mathcal{B}}\,\mathrm{Lap}(\hat{I}_t)}{\mathrm{mean}_{t \in \mathcal{I}}\,\mathrm{Lap}(\hat{I}_t) + \epsilon}, \label{eq:seam_shp}
\end{align}}%
where $\mathrm{Lap}(\cdot)$ denotes Laplacian variance sharpness. For completeness, switching Eqs.~\eqref{eq:seam_df}--\eqref{eq:seam_cbcr} to median L2 preserves OmniVR's $6.330\times$ vs.\ \ours{}'s $0.907\times$ native gap, whereas taking medians over the sparse union set ($70\%+$ calm interior frames) dilutes isolated $121$k flashes ($1.026\times$ vs.\ $0.991\times$) compared with the union mean ($3.985\times$ vs.\ $0.906\times$).
Intra-shot global color drift (\textbf{Drift}) averages the standard deviation of $17$-frame shot-block mean $(\bar{C}_b, \bar{C}_r)$ trajectories across continuous shots, while \textbf{Max $\Delta C$} reports $\max_{t \notin \mathcal{C}} \|\Delta[\bar{C}_b,\bar{C}_r]_t\|_2$.

\begin{table*}[t]
  \centering
  \caption{\textbf{Per-film seam indices and Native vs.\ Common Union ($\mathcal{B}_{\mathrm{OVR}} \cup \mathcal{B}_{\mathrm{Ours}}$) Seam $\Delta C_b C_r$ ledger across Archival-7, pooled vs.\ $7$-film cluster CIs, and offset-agnostic $[0..22]$ sweep.}
  Over shared OmniVR/Ours $T_{\min}$, \ours{} ($51k{+}14$) cuts Seam $\Delta C_b C_r$ $13.8\times$ native ($11.783{\to}0.855$) and $4.4\times$ union ($3.985{\to}0.906$; $6/7$ films); on Archival-4 $[0..22]$ ($4{\times}3$, $n{=}12$), worst-case peak Lab $\Delta E$ is \best{$0.618$} vs.\ Bin7 $0.864$ ($p{=}0.042$) / Clamp $1.268$ ($p{=}0.00098$). Under $7$-film cluster bootstrap (bottom), \ours{} stays disjoint from OmniVR/DDColor while mildly overlapping ColorMNet ($10/10$ cross-film vs.\ Bin7, $p{=}0.00195$).}
  \label{tab:app_seam_indices}
  \renewcommand{\arraystretch}{1.04}
  \scriptsize
  \setlength{\tabcolsep}{3.4pt}
  \begin{tabularx}{\textwidth}{@{}>{\raggedright\arraybackslash}X >{\raggedright\arraybackslash}p{4.3cm} >{\raggedright\arraybackslash}p{5.0cm} cc cc@{}}
    \toprule
    \rowcolor{tblhdr}
    & & & \multicolumn{2}{c}{\tblhead{Native Seams}} & \multicolumn{2}{c}{\tblhead{Union Seams}} \\
    \cmidrule(lr){4-5} \cmidrule(l){6-7}
    \rowcolor{tblhdr}
    \tblhead{Film ($T_{\min}$, Cuts $\mathcal{C}$)} & \tblhead{OmniVR Seam Starts $\mathcal{S}_{\mathrm{OVR}}$} & \tblhead{\ours{} Seam Starts $\mathcal{S}_{\mathrm{Ours}}$} & \tblhead{OVR} & \tblhead{Ours} & \tblhead{OVR} & \tblhead{Ours} \\
    \midrule
    Dickson ($324$, $\emptyset$) & $121, 242$ & $65, 116, 167, 218, 269, 320$ & \best{0.876} & $0.908$ & \best{0.759} & $0.958$ \\
    Gus Visser ($331$, $\emptyset$) & $121, 242$ & $65, 116, 167, 218, 269, 320$ & $9.744$ & \best{0.763} & $3.019$ & \best{0.832} \\
    Lambchops ($336$, $\emptyset$) & $121, 242$ & $65, 116, 167, 218, 269, 320$ & $25.212$ & \best{0.924} & $6.962$ & \best{1.039} \\
    Finding Voice ($419$, $\emptyset$) & $121, 242, 363$ & $65, 116, 167, 218, 269, 320, 371$ & $9.936$ & \best{0.941} & $3.823$ & \best{0.986} \\
    Great Gabbo ($1800$, $\{632,757,852,1661\}$) & $\{121{+}121k\}_{k=0}^{13}$ ($14$ seams) & $65{+}51k$ w/ cut resets ($32$ seams) & $17.250$ & \best{0.808} & $6.389$ & \best{0.909} \\
    Mumbai ($1800$, $\emptyset$) & $\{121{+}121k\}_{k=0}^{13}$ ($14$ seams) & $65{+}51k$ ($35$ seams) & $10.415$ & \best{0.975} & $3.727$ & \best{0.940} \\
    Street Angel ($1500$, $\{831,1008\}$) & $\{121{+}121k\}_{k=0}^{11}$ ($12$ seams) & $65{+}51k$ w/ cut resets ($28$ seams) & $9.046$ & \best{0.742} & $3.213$ & \best{0.680} \\
    \midrule
    \rowcolor{rowhi}
    \textbf{7-Film Mean (Union wins: $6/7$)} & Public $121$-f windows & Exact $3{\times}17$ w/ cut resets & $11.783$ & \best{0.855} & $3.985$ & \best{0.906} \\
    \bottomrule
  \end{tabularx}
  \vspace{0.18em}
  \begin{tabularx}{\textwidth}{@{}>{\raggedright\arraybackslash}X cccc@{}}
    \toprule
    \rowcolor{tblhdr}
    \tblhead{Pooled $334$-Transition Union-Seam (Within-Sample $95\%$ CI)} & \tblhead{Union Ratio\,$\downarrow$} & \tblhead{Abs Glob $\Delta C_b C_r$\,$\downarrow$} & \tblhead{Abs $8{\times}8$ $\Delta C_b C_r$\,$\downarrow$} & \tblhead{CIELAB $8{\times}8$ $\Delta E^*_{ab}$\,$\downarrow$} \\
    \midrule
    SeedVR2+DDColor (Flicker) & $0.979\;[0.895, 1.067]$ & $3.518\;[3.078, 3.989]$ & $5.182\;[4.663, 5.682]$ & $3.724\;[3.397, 4.058]$ \\
    SeedVR2+ColorMNet (Temp.) & $0.882\;[0.813, 0.964]$ & $0.254\;[0.229, 0.281]$ & $0.470\;[0.423, 0.521]$ & $0.341\;[0.308, 0.378]$ \\
    OmniVR (Public Multistep) & $4.306\;[3.099, 5.828]$ & $1.084\;[0.754, 1.450]$ & $1.973\;[1.486, 2.507]$ & $1.333\;[1.017, 1.669]$ \\
    \rowcolor{rowhi}
    \textbf{\ours{} (Ours)} & \best{$0.873\;[0.801, 0.963]$} & \best{$0.126\;[0.109, 0.147]$} & \best{$0.287\;[0.244, 0.337]$} & \best{$0.217\;[0.189, 0.247]$} \\
    \midrule
    \rowcolor{tblhdr}
    \tblhead{$7$-Film Cluster Bootstrap (Cross-Film $95\%$ CI; $10\text{k}$ resamples)} & \tblhead{Union Ratio\,$\downarrow$} & \tblhead{Abs Glob $\Delta C_b C_r$\,$\downarrow$} & \tblhead{Abs $8{\times}8$ $\Delta C_b C_r$\,$\downarrow$} & \tblhead{CIELAB $8{\times}8$ $\Delta E^*_{ab}$\,$\downarrow$} \\
    \midrule
    SeedVR2+DDColor (Cluster CI) & $0.978\;[0.929, 1.040]$ & $3.518\;[2.066, 6.089]$ & $5.182\;[3.261, 8.633]$ & $3.723\;[2.453, 5.740]$ \\
    SeedVR2+ColorMNet (Cluster CI) & $0.882\;[0.698, 1.014]$ & $0.254\;[0.192, 0.431]$ & $0.470\;[0.327, 0.743]$ & $0.341\;[0.237, 0.533]$ \\
    OmniVR (Cluster CI) & $4.306\;[3.045, 5.685]$ & $1.084\;[0.533, 1.815]$ & $1.973\;[1.087, 2.976]$ & $1.333\;[0.766, 2.006]$ \\
    \rowcolor{rowhi}
    \textbf{\ours{} (Cluster CI)} & \best{$0.873\;[0.762, 0.958]$} & \best{$0.126\;[0.079, 0.173]$} & \best{$0.287\;[0.148, 0.482]$} & \best{$0.217\;[0.121, 0.335]$} \\
    \bottomrule
  \end{tabularx}
  \vspace{0.20em}
  \captionof{table}{\textbf{Non-passthrough Music-3 restoration audit (mean across \textit{Dickson 1894}, \textit{Mumbai 1929}, \textit{Street Angel 1937}).} Unlike passthrough ($0.00$\,dB attenuation), \ours{} Music Guard suppresses pops, $<95$\,Hz hum, and $>4$\,kHz hiss while preserving $0.998$ de-popped envelope fidelity.}
  \label{tab:app_music_nonpass}
  \renewcommand{\arraystretch}{1.05}
  \scriptsize
  \setlength{\tabcolsep}{5.2pt}
  \begin{tabularx}{\textwidth}{@{}>{\raggedright\arraybackslash}X cccccc@{}}
    \toprule
    \rowcolor{tblhdr}
    \tblhead{Acoustic System (Music-3 Mean)} & \tblhead{Env.\ Corr. (Raw / DePop)\,$\uparrow$} & \tblhead{Pops\,$\downarrow$} & \tblhead{Pop Atten.\,(dB)\,$\uparrow$} & \tblhead{Hum Atten.\,(dB)\,$\uparrow$} & \tblhead{Hiss Atten.\,(dB)\,$\uparrow$} & \tblhead{DNSMOS OVRL} \\
    \midrule
    \rowcolor{tblsub}
    Input LQ (Passthrough Baseline) & $1.0000$ / $0.9679$ & $10.7$ & $0.00$ & $0.00$ & $0.00$ & $1.088$ \\
    Demucs-DNS64~\cite{defossez2020demucs} & $0.1170$ / $0.0983$ & $157.0$ & $+3.16$ & $-5.51$ & $-9.61$ & $1.432$ \\
    DeepFilterNet3~\cite{schroter2023deepfilternet} & $0.1617$ / $0.0954$ & $20.3$ & $+1.54$ & $-3.55$ & $-2.50$ & $1.708$ \\
    VoiceFixer~\cite{liu2022voicefixer} & $0.0886$ / $0.0823$ & $11.7$ & \second{$+4.41$} & $+6.16$ & $-15.27$ & $1.431$ \\
    OmniVR Raw~\cite{lu2026omnivr} & $0.6563$ / $0.5847$ & $11.3$ & $+3.47$ & $-12.64$ & $-1.48$ & $1.221$ \\
    OmniVR +HP200~\cite{lu2026omnivr} & $0.6541$ / $0.6322$ & $43.3$ & \best{$+8.42$} & \best{$+18.69$} & \second{$+4.47$} & $1.463$ \\
    \midrule
    \rowcolor{rowhi}
    \textbf{\ours{} (Music Guard)} & \best{$0.9596$} / \best{$0.9983$} & \best{1.0} & $+4.14$ & \second{$+17.68$} & \best{$+7.99$} & $1.072$ \\
    \bottomrule
  \end{tabularx}
\end{table*}

\paragraph{Acoustic Metrics, Multilingual ASR, Operating-Point Sweep, and Stress Tests}
At $32$\,kHz, \textbf{Env.\ Corr.} measures $50$\,ms hop RMS envelope correlation between $\hat{a}$ and $a_{\mathrm{lq}}$ (and $a_{\mathrm{lq,dp}}$, its $5$\,ms de-popped reference), while \textbf{Pops} counts $5$\,ms frames exceeding $2.4\times$ flanking $2$-frame medians.
Tables~\ref{tab:app_w4_audio} and~\ref{tab:app_w5_fair_stress} report Whisper-large-v3-turbo~\cite{radford2023whisper} ASR (evaluated against normalized Clean-GT Whisper-large-v3-turbo reference transcripts; language detected via GT encoder across $13$ languages: $25$ zh, $24$ en, $5$ ja, $3$ fr, $3$ ru, $2$ de, $2$ es, $2$ ko, and $1$ each it/hu/uk/pt/tr, forced identically across arms with deterministic $4$-gram anti-repetition decoding), WavLM-base-plus-sv~\cite{chen2022wavlm} speaker similarity, $\pm 128$\,ms lag-aligned SI-SDR, and four zero-DNSMOS objective metrics—non-intrusive \textbf{NISQA v2}~\cite{mittag2021nisqa} plus reference-based \textbf{STOI}~\cite{taal2011stoi}, \textbf{ESTOI}~\cite{jensen2016estoi}, and \textbf{FwSegSNR}~\cite{hu2008fwsegsnr}—across our complete Audio Stage-2 operating-point sweep on OmniVRBench-71 (Holdout-57 highlights: Audio-S1 CER $0.605$, STOI $0.733$, Al.\,SDR $+3.49$\,dB; Default [$\sigma{\in}[0.40,0.75]$] OVRL $2.762$, NISQA $2.847$, CER $0.650$, STOI $0.689$, Al.\,SDR $+0.80$\,dB vs.\ OmniVR CER $0.680$, STOI $0.676$, Al.\,SDR $-13.59$\,dB), alongside same-router controls and the $46$-track zero-overlap out-of-sample music guard audit.

\begin{table*}[t]
  \centering
  \caption{\textbf{OmniVRBench-71 ($n{=}71$) Forced-Speech vs.\ Holdout-57 End-to-End Auto Dual-Route ($50$ Sp + $7$ Guard), zero-DNSMOS sweep, and $3$-rater blind listening.}
  Forced Audio-S1 leads verbatim fidelity ($0.552$ CER, $0.744$ STOI, $+3.58$\,dB); Full Auto Dual-Route on Holdout-57 protects $7$ Guard-routed speech clips (\textit{ob\_speech016/022/031/039/056/058/065}: Guard CER $0.587$ vs.\ Direct Default $1.252$, STOI $0.742$ vs.\ $0.496$, Al.\,SDR $+1.66$ vs.\ $-2.62$\,dB, Spk $0.866$ vs.\ $0.743$ at LQ-like OVRL $1.193$), yielding lower end-to-end Default CER ($0.568$ vs.\ $0.650$), higher STOI ($0.719$ vs.\ $0.689$), and higher SI-SDR ($+1.32$ vs.\ $+0.80$\,dB). ($^*$Short-clip outlier; capped/median $0.534/0.500$.)}
  \label{tab:app_w4_audio}
  \renewcommand{\arraystretch}{0.91}
  \scriptsize
  \setlength{\tabcolsep}{3.0pt}
  \begin{tabularx}{\textwidth}{@{}>{\raggedright\arraybackslash}X cc cccc cc c@{}}
    \toprule
    \rowcolor{tblhdr}
    & \multicolumn{2}{c}{\tblhead{No-Ref Quality\,$\uparrow$}} & \multicolumn{4}{c}{\tblhead{Zero-DNSMOS Intelligibility / SNR}} & \multicolumn{2}{c}{\tblhead{ASR CER\,$\downarrow$}} & \tblhead{WavLM / Wave} \\
    \cmidrule(lr){2-3} \cmidrule(lr){4-7} \cmidrule(lr){8-9} \cmidrule(l){10-10}
    \rowcolor{tblhdr}
    \tblhead{Audio System (Full-71 Forced Speech)} & \tblhead{OVRL\,$\uparrow$} & \tblhead{NISQA\,$\uparrow$} & \tblhead{STOI\,$\uparrow$} & \tblhead{ESTOI\,$\uparrow$} & \tblhead{FwSNR\,$\uparrow$} & \tblhead{LSD$_{32}$\,$\downarrow$} & \tblhead{Macro} & \tblhead{Med.} & \tblhead{Spk / Al.\,SDR} \\
    \midrule
    \rowcolor{tblsub}
    Clean GT (Oracle Reference) & --- & $2.677$ & $1.000$ & $1.000$ & $35.00$ & $0.00$ & $0.000$ & $0.000$ & $1.000$ / $+146.9$ \\
    \rowcolor{tblsub}
    Input Degraded LQ & $1.410$ & $1.337$ & $0.729$ & $0.594$ & $4.03$ & $16.62$ & $0.511$ & $0.250$ & $0.879$ / $+0.01$ \\
    \midrule
    OmniVR (22B)~\cite{lu2026omnivr} & $2.565$ & $3.007$ & $0.682$ & $0.511$ & $5.85$ & \second{$20.40$} & $0.642$ & $0.588$ & \best{$0.885$} / $-13.64$ \\
    \ours{} Audio-S1 (BS-GridNet) & $2.547$ & $2.131$ & \best{$0.744$} & \best{$0.575$} & \best{$6.93$} & \best{$17.87$} & \best{$0.552$} & \best{$0.415$} & $0.878$ / \best{$+3.58$} \\
    \rowcolor{rowhi}
    \textbf{\ours{} Default ($\sigma{\in}[0.40,0.75]$)} & $2.778$ & $2.893$ & \second{$0.705$} & \second{$0.523$} & \second{$6.07$} & $21.43$ & \second{$0.596$} & $0.525$ & \second{$0.878$} / \second{$+1.07$} \\
    \ours{} Adapt ($\sigma{\in}[0.50,0.85]$) & $2.864$ & $3.222$ & $0.697$ & $0.517$ & $5.91$ & $21.78$ & $0.994^*$ & \second{$0.500$} & $0.866$ / $+0.21$ \\
    \ours{} Fixed ($\sigma{=}0.70$) & $2.848$ & $3.395$ & $0.700$ & $0.519$ & $5.79$ & $21.96$ & $0.660$ & $0.571$ & $0.864$ / $+0.29$ \\
    \ours{} Hybrid Blend ($30/40$) & \second{$2.951$} & \second{$3.707$} & $0.674$ & $0.497$ & $5.67$ & $21.75$ & $0.762$ & $0.600$ & $0.854$ / $-1.66$ \\
    \ours{} Max-Clean ($\sigma{=}1.0$) & \best{$3.032$} & \best{$4.190$} & $0.636$ & $0.463$ & $5.24$ & $22.68$ & $0.773$ & $0.705$ & $0.837$ / $-4.86$ \\
    \midrule
    \rowcolor{tblhdr}
    \multicolumn{10}{@{}l}{\tblsec{Holdout-57 ($n{=}57$): Forced Speech Branch vs.\ End-to-End Full Auto Dual-Route ($50$ Speech + $7$ Music Guard)}} \\
    \midrule
    OmniVR (22B, Holdout-57) & $2.509$ & \best{$2.916$} & $0.676$ & $0.499$ & $5.68$ & --- & $0.680$ & --- & $0.877$ / $-13.59$ \\
    \ours{} Audio-S1 Forced ($57$ Sp.) & $2.543$ & $2.119$ & \second{$0.733$} & \second{$0.561$} & \second{$6.68$} & --- & $0.605$ & --- & $0.873$ / \second{$+3.49$} \\
    \ours{} Audio-S1 Auto ($50{+}7$) & $2.421$ & $2.044$ & \best{$0.754$} & \best{$0.585$} & \best{$6.85$} & --- & \best{$0.467$} & --- & \best{$0.887$} / \best{$+3.67$} \\
    \ours{} Default Forced ($57$ Sp.) & \best{$2.762$} & \second{$2.847$} & $0.689$ & $0.502$ & $5.80$ & --- & $0.650$ & --- & $0.870$ / $+0.80$ \\
    \rowcolor{rowhi}
    \textbf{\ours{} Default Auto ($50{+}7$)} & \second{$2.586$} & $2.694$ & $0.719$ & $0.541$ & $6.03$ & --- & \second{$0.568$} & --- & \second{$0.885$} / $+1.32$ \\
    \midrule
    \rowcolor{tblhdr}
    \multicolumn{10}{@{}l}{\tblsec{3-Rater Double-Blind Holdout-57 Listening Study ($16$ Stratified Clips, $48$ Ratings/Arm, $144$ Total; Krippendorff's $\alpha{=}0.461$ Nat / $0.396$ Fid)}} \\
    \midrule
    \rowcolor{tblhdr}
    \tblhead{Blinded Audio System} & \multicolumn{2}{c}{\tblhead{Naturalness MOS\,$\uparrow$}} & \multicolumn{2}{c}{\tblhead{Content Fidelity MOS\,$\uparrow$}} & \tblhead{Clean\,$\uparrow$} & \tblhead{Blur} & \tblhead{Sev.\ Err\,$\downarrow$} & \multicolumn{2}{c}{\tblhead{Paired Wilcoxon vs.\ Default (Clip / Pool)}} \\
    \midrule
    OmniVR (22B) & \multicolumn{2}{c}{\best{$4.104 \pm 0.390$}} & \multicolumn{2}{c}{\best{$4.021 \pm 0.402$}} & \best{$64.6\%$} & $18.8\%$ & $16.7\%$ ($8/48$) & \multicolumn{2}{c}{Nat $p{=}0.257/0.158$; Fid $p{=}0.346/0.164$} \\
    \ours{} Audio-S1 (BS-GridNet) & \multicolumn{2}{c}{$3.417 \pm 0.329$} & \multicolumn{2}{c}{$3.542 \pm 0.357$} & $47.9\%$ & $47.9\%$ & \best{$4.2\%$} ($2/48$) & \multicolumn{2}{c}{Nat $p{=}0.025/0.005$; Fid $p{=}0.172/0.209$} \\
    \rowcolor{rowhi}
    \textbf{\ours{} Default ($\mathrm{S1}{\to}\mathrm{S2}$)} & \multicolumn{2}{c}{\second{$3.813 \pm 0.446$}} & \multicolumn{2}{c}{\second{$3.708 \pm 0.450$}} & \second{$56.3\%$} & $35.4\%$ & \second{$8.3\%$} ($4/48$) & \multicolumn{2}{c}{Beats S1 Nat ($11$W/$2$L); $4$ vs.\ $8$ Err (ns)} \\
    \bottomrule
  \end{tabularx}
  \vspace{0.16em}
  \captionof{table}{\textbf{Fair Archival-7 control (a), stress tests (b), $46$-track OOS-Mixed (c), and AudioSet-disjoint $67$-track OOS-FMA (d) comparing Physics-Only routing vs.\ Semantic--Physical Dual-Route.}
  With zero test tuning, Dual-Route prevents misroute music damage—lifting Auto Default from $+1.80{\to}+8.77$\,dB on OOS-Mixed ($p{=}0.0056$ vs.\ LQ) and $+2.11{\to}+7.72$\,dB on AudioSet-disjoint OOS-FMA (tied w/ LQ $+7.85$\,dB $p{=}0.935$, $30/30$ LSD wins; Notch Guard $+7.91$\,dB), beating LQ on pooled $56$-music ($+8.21$ vs.\ $+7.81$\,dB, $p{=}0.028$), and fixing the $30$\,s switch ($0.901$ Env.).}
  \label{tab:app_w5_fair_stress}
  \renewcommand{\arraystretch}{0.83}
  \fontsize{6.4}{7.2}\selectfont
  \setlength{\tabcolsep}{2.2pt}
  \begin{tabularx}{\textwidth}{@{}>{\raggedright\arraybackslash}X c ccc ccc@{}}
    \toprule
    \rowcolor{tblhdr}
    \multicolumn{8}{@{}l}{\tblsec{(a) Fair Same-Router ($\rho_{\mathrm{env}}{\ge}0.45 \land r_{\mathrm{rms}}{\ge}0.45 \land \mathrm{SIG}_{\mathrm{s1}}{\ge}2.20$) + Music Guard Wrap on Archival-7}} \\
    \midrule
    \rowcolor{tblhdr}
    \tblhead{System (Routed Config)} & \tblhead{Self-Err} & \tblhead{Speech-4 OVRL\,$\uparrow$} & \tblhead{Music-3 OVRL} & \tblhead{Music-3 Env (Raw/DP)\,$\uparrow$} & \tblhead{Mu3 Pops\,$\downarrow$} & \tblhead{All-7 OVRL\,$\uparrow$} & \tblhead{All-7 Env\,$\uparrow$} \\
    \midrule
    Demucs + Shared Gate/Guard & $0$ & $2.593$ & $1.089$ & $0.959$ / $0.998$ & $0.67$ & $1.948$ & \best{$0.952$} \\
    DFNet3 + Shared Gate/Guard & $0$ & $2.720$ & $1.089$ & $0.959$ / $0.998$ & $0.67$ & $2.021$ & \second{$0.917$} \\
    VoiceFixer + Shared Gate/Guard & $0$ & \second{$2.728$} & $1.089$ & $0.959$ / $0.998$ & $0.67$ & \second{$2.026$} & $0.886$ \\
    OmniVR +HP200 (Self-Gated) & $1$ & $2.186$ & $1.279$ & $0.804$ / $0.843$ & $3.33$ & $1.798$ & $0.797$ \\
    OmniVR +HP200 (Shared Gate) & $0$ & $2.186$ & $1.089$ & $0.959$ / $0.998$ & $0.67$ & $1.716$ & $0.864$ \\
    \rowcolor{rowhi}
    \ours{} (Unified Dual-Route) & $0$ & \best{$2.904$} & $1.089$ & \best{$0.959$ / $0.998$} & \best{$0.67$} & \best{$2.126$} & $0.889$ \\
    \midrule
    \rowcolor{tblhdr}
    \multicolumn{8}{@{}l}{\tblsec{(b) Mixed Dialogue+BGM ($+6$/$0$\,dB) \& Dynamic Speech$\to$Music ($30$\,s) Stress Audit (\ours{}-S1: Physics-Only vs.\ Dual-Route)}} \\
    \midrule
    \rowcolor{tblhdr}
    \tblhead{Synthetic Stress Mixture} & \tblhead{Trk Gate ($\rho / \mathrm{SIG}$)} & \tblhead{LQ OVRL} & \tblhead{Always S1} & \tblhead{Always Guard} & \tblhead{Trk Dual-Rt} & \multicolumn{2}{c}{\tblhead{4\,s Win.\ Phys-Only $\to$ Dual-Route (OVRL / Env)}} \\
    \midrule
    Dialogue + BGM ($+6$\,dB SNR) & Speech ($0.89 / 2.55$) & $1.105$ & $2.273$ & $1.097$ / $0.972$ & \best{$2.642$} / $0.934$ & \multicolumn{2}{c}{$1.939 / 0.908 \;\to\; \best{2.339} / \best{0.934}$} \\
    Dialogue + BGM ($0$\,dB SNR) & Speech ($0.79 / 2.53$) & $1.092$ & $2.267$ & $1.089$ / $0.964$ & \best{$2.369$} / $0.875$ & \multicolumn{2}{c}{$1.915 / 0.842 \;\to\; \best{1.957} / \best{0.900}$} \\
    Dyn.\ Switch ($15$\,s Sp $\to$ $15$\,s Mus) & Speech ($0.80 / 2.96$) & $1.118$ & $2.646$ & $1.101$ / $0.955$ & Sp $2.65$ / Mu $2.07^\ast$ & \multicolumn{2}{c}{Sp $2.82/0.939$ $|$ Mu $1.39/\best{0.901}$ (was $0.716$)} \\
    \midrule
    \rowcolor{tblhdr}
    \multicolumn{8}{@{}l}{\tblsec{(c) Zero-Overlap $46$-Track OOS-Mixed ($20$ AudioSet + $6$ Piano + $20$ Holdout-57 Speech) \& (d) AudioSet-Disjoint $67$-Track OOS-FMA ($30$ FMA + $37$ Speech)}} \\
    \midrule
    \rowcolor{tblhdr}
    \tblhead{OOS-Mixed Subset / Arm ($n{=}46$)} & \tblhead{Acc.\,/\,Rec.} & \tblhead{SI-SDR\,$\uparrow$} & \tblhead{LSD\,$\downarrow$} & \tblhead{Env.\,(Cln/DP)\,$\uparrow$} & \tblhead{Drop ${>}6$\,dB} & \multicolumn{2}{c}{\tblhead{Pops\,$\downarrow$ / Wins vs.\ LQ or OVRL}} \\
    \midrule
    OOS-Mixed Music ($26$): LQ Input & --- & $+7.77$\,dB & $19.60$ & \best{$0.944$} / \second{$0.982$} & \best{$0/26$} & \multicolumn{2}{c}{$5.85$ / --- ($<0$\,dB: $1/26$)} \\
    OOS-Mixed ($26$): Physics-Only Auto & $17/26$ Mu & $+1.80$\,dB & $13.30$ & $0.827$ / $0.867$ & $9/26$ & \multicolumn{2}{c}{$0.73$ / $12/26$ vs.\ LQ ($+25.5$ vs.\ Dir.)} \\
    \rowcolor{rowhi}
    \textbf{OOS-Mixed ($46$): Dual-Route Auto} & \best{$91.3\%$} ($24/26$) & \second{$+8.77$\,dB} & \second{$12.53$} & $0.917$ / $0.962$ & $2/26$ & \multicolumn{2}{c}{\second{$0.54$} / \second{$20/26$} ($p{=}0.0056$; Sp $18/20$, $2.63$)} \\
    OOS-Mixed Music ($26$): Notch Guard (Expl.) & \best{$26/26$} vs.\ S1 & \best{$+10.72$\,dB} & \best{$12.34$} & \best{$0.944$} / \best{$0.987$} & \best{$0/26$} & \multicolumn{2}{c}{\best{$0.42$} / \best{$22/26$} ($p{=}1.1{\times}10^{-5}$; HPF $+9.35$)} \\
    \multicolumn{8}{@{}p{\textwidth}@{}}{\textit{OOS-Mixed Notes:} HPF Guard ($+9.35$\,dB, $p{=}3{\times}10^{-8}$) vs.\ S1 ($-6.44$\,dB) / Def.\ Dir.\ ($-23.73$\,dB); $2/26$ Dual-Route misroutes (\textit{259QGi4PNAc}, \textit{MWJZVSUJHVE}) account for $-1.95$\,dB gap vs.\ Expl.\ Notch Guard. $^\ast$Physics-Only Trk Env.} \\
    \midrule
    \rowcolor{tblhdr}
    \tblhead{OOS-FMA Policy (Zero Test Tuning)} & \tblhead{SpRec / OVRL} & \tblhead{MuRec} & \tblhead{SI-SDR\,$\uparrow$} & \tblhead{LSD / Pops\,$\downarrow$} & \tblhead{Env.\,(Cln/DP)} & \tblhead{$<0$\,dB} & \tblhead{Drop ${>}6$\,dB} \\
    \midrule
    LQ Input (Unprocessed Bypass) & \best{$100\%$} / $1.415$ & $0/30$ & \second{$+7.85$} & $23.45$ / $5.00$ & \best{$0.883$}/$0.962$ & \best{$1/30$} & \best{$0/30$} \\
    Physics-Only 3-Cond.\ $\to$ Full Default & \second{$89.2\%$} / \second{$2.646$} & $22/30$ & $+2.11$ & $16.93$ / $1.37$ & $0.732$/$0.867$ & $11/30$ & $12/30$ \\
    Physics-Only 4-Cond.\ ($r{<}0.80$) $\to$ Def. & $67.6\%$ / $2.488$ & $27/30$ & $+3.92$ & $16.50$ / $0.97$ & $0.770$/$0.905$ & $8/30$ & $7/30$ \\
    \rowcolor{rowhi}
    \textbf{Dual-Route Auto Default} & $86.5\%$ / $2.605$ & \second{$29/30$} & $+7.72$ & \second{$16.10$} / \best{$0.53$} & $0.859$/\second{$0.974$} & \second{$2/30$} & $2/30$ \\
    Notch Guard (Explicit / Manual) & \best{$100\%$} / \best{$2.804$} & \best{$30/30$} & \best{$+7.91$} & \best{$16.01$} / \second{$0.60$} & \second{$0.860$}/\best{$0.975$} & \best{$1/30$} & \second{$1/30$} \\
    \multicolumn{8}{@{}p{\textwidth}@{}}{\textit{OOS-FMA \& Pooled $113$-Track Routing Notes ($56$ unseen music + $57$ Holdout-57 speech):} Dual-Route Auto ties LQ SI-SDR on OOS-FMA ($p{=}0.935$; $30/30$ LSD wins; $0/30$ ${>}10$\,dB drops; only $1$ misroute \textit{fma\_000539\_1} at $-0.55$\,dB and $1$ rock track \textit{fma\_003838\_3} at $6.04$\,dB drop); legacy HPF Guard Expl.\ scored $+5.39$\,dB ($4/30$ ${>}6$\,dB) from its $95$\,Hz HPF. Across \textbf{pooled $56$ unseen music tracks}, Dual-Route Auto suppresses speech-enhancer damage to \textbf{$+8.21$ vs.\ $+7.81$\,dB LQ} ($p{=}0.028$, $33/56$ wins, $52/56$ LSD wins; Notch Guard \textbf{$+9.21$\,dB}, $p{=}0.0016$).} \\
    \bottomrule
  \end{tabularx}
\end{table*}

\paragraph{Unseen OOS-FMA, Zero-Shot Multilingual, and Dynamic Switch Findings}
Figure~\ref{fig:app_oos_stress_audio} visually verifies all three out-of-distribution acoustic regimes behind Tables~\ref{tab:app_w4_audio}--\ref{tab:app_w5_fair_stress} with zero overlap against Archival-7 or Dev-14.
First, on AudioSet-disjoint classical music (\textit{fma\_000166\_1}, Fig.~\ref{fig:app_oos_stress_audio}a), unconstrained speech enhancement collapses sustained ambient chords into dark spectral voids, whereas Dual-Route Music Guard cuts pops $29{\to}1$ and lifts SI-SDR from $+6.68$ to $+11.07$\,dB ($0.995$ de-popped Env.).
Second, on strictly unseen Japanese speech (\textit{ob\_speech042}, Fig.~\ref{fig:app_oos_stress_audio}b), both Audio-S1 and Default preserve sharp vocal harmonics and a clean silence floor without OmniVR's residual low-band buzz.
Third, on the $30$\,s Dynamic Switch stress test ($0$--$15$\,s degraded speech followed by $15$--$30$\,s instrumental music, Fig.~\ref{fig:app_oos_stress_audio}c), forcing the speech branch obliterates the second half, whereas $4$\,s sliding-window Dual-Route smoothly hands off at $t{=}15$\,s from speech restoration (OVRL $2.82$, Env.\ $0.939$) to Music Guard (Env.\ $0.901$ vs.\ $0.716$ Physics-Only).

\paragraph{Reproducibility and Archival Release Practice}
All baselines execute under official public weights and deterministic seeds on identical inputs. Every full-length archival film in \textit{Archival-7} originates from public-domain collections; released audio-visual masters should be clearly labeled as AI-restored and colorized derivatives alongside original catalog provenance.

\clearpage
\twocolumn[{
  \centering
  \includegraphics[width=0.69\textwidth]{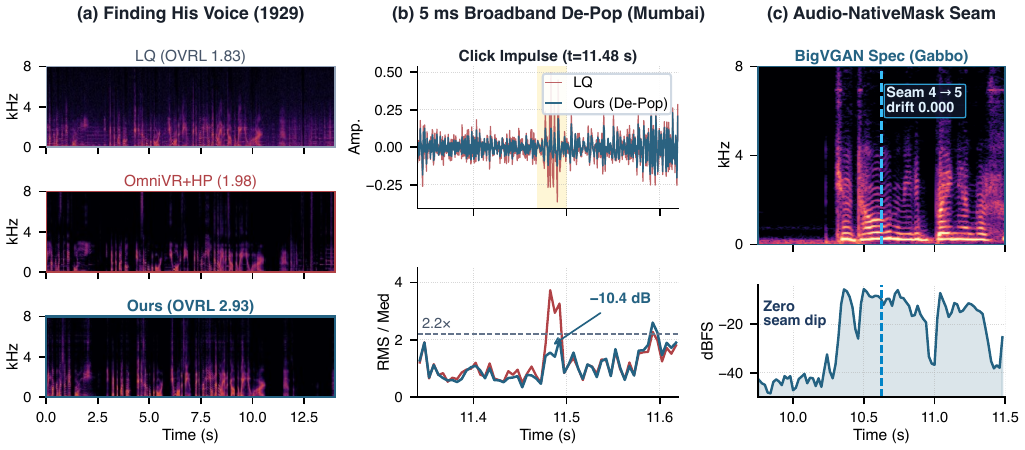}\par
  \vspace{1.5pt}
  \captionof{figure}{\textbf{Archival acoustic micro-diagnostics: 7th soundtrack, $5$\,ms de-pop zoom, and 60\,s audio seam continuity.}
  \textbf{(a)}~\textit{Finding His Voice}: OVRL $1.83{\to}2.93$ ($-65$\,dB floor) vs.\ OmniVR's $1.98$.
  \textbf{(b)}~\textit{Mumbai} click ($t{=}11.48$\,s): our de-pop guard ducks a $3.88\times$ pop by $-10.4$\,dB while leaving ambience intact.
  \textbf{(c)}~\textit{Great Gabbo} Chunk $4{\to}5$: zero BigVGAN seam dip ($0.000000$ pin drift).}\label{fig:app_audio_micro}\par
  \vspace{0.25em}
  \captionof{table}{\textbf{Verified runtime, throughput, and flat $O(1)$ peak memory across GPU baselines (A100-80GB) and \ours{} (Ascend 910B3; $^{\dagger}$CPU offload).}}\label{tab:app_compute}\par
  \vspace{1.2pt}
  {\renewcommand{\arraystretch}{1.01}\scriptsize\setlength{\tabcolsep}{5.2pt}%
  \begin{tabularx}{\textwidth}{@{}>{\raggedright\arraybackslash}X c c l c l@{}}
    \toprule
    \rowcolor{tblhdr}
    \tblhead{System / Execution Mode} & \tblhead{Hardware} & \tblhead{Steps / CFG} & \tblhead{Throughput / Runtime} & \tblhead{Peak HBM (GB)} & \tblhead{Scaling Behavior} \\
    \midrule
    \rowcolor{tblsub}
    Real-ESRGAN (Img B\&W)~\cite{wang2021realesrgan} & A100-80GB & $1$-pass CNN & ${\sim}16.5$\,fps ($6.6$\,min / $6{,}513$\,f) & $1.4$ & Frame-wise $O(1)$ \\
    \rowcolor{tblsub}
    InfVSR (Video B\&W)~\cite{infvsr2025} & A100-80GB & Causal KV & $11.0$\,fps ($9.9$\,min / $6{,}513$\,f) & $7.8$--$9.7$ & Streaming KV cache \\
    \rowcolor{tblsub}
    SeedVR2-3B (Video B\&W)~\cite{wang2026seedvr2} & A100-80GB & $1$-step / $1.0$ & $2.71$\,fps ($40.1$\,min / $6{,}513$\,f) & $46.4$ & Shifted-window clips \\
    \rowcolor{tblsub}
    SeedVR2-7B-Sharp (B\&W)~\cite{wang2026seedvr2} & A100-80GB & $1$-step / $1.0$ & $2.98$\,fps ($36.4$\,min / $6{,}513$\,f) & $54.7$--$57.6$ & Shifted-window clips \\
    \midrule
    SeedVR2-7B + DDColor~\cite{kang2023ddcolor} & A100-80GB & $1$-step + Img & $2.02$\,fps ($36.4 + 17.3$\,min) & $57.6$ / $6.3$ & Two-stage + flicker \\
    OmniVR (22B, Joint AV)~\cite{lu2026omnivr} & A100-80GB & $15$ / $3.0$ & $2.15$\,fps ($50.5$\,min + $4.2$\,m) & $36.5$--$36.9^{\dagger}$ & $121$\,f unanchored chunks \\
    Demucs / DFNet3 / VF (Aud.) & A100-80GB & Speech-only & $0.8$--$6.2$\,s / $60$\,s track & $0.6$--$2.1$ & Audio-only, no guard \\
    \midrule
    \rowcolor{rowhi}
    \ours{} Video ($640{\times}480$, $29$--$36$\,ch) & Ascend 910B3 & $28$ / $1.0$ & $0.28$\,fps ($182$\,s / $51$\,f chunk) & $51.07$--$52.53$ ($\sigma{\le}0.25$) & Strict $O(1)$, $7$-tok carry \\
    \rowcolor{rowhi}
    \ours{} Video ($832{\times}480$, $35$--$106$\,ch) & Ascend 910B3 & $28$ / $1.0$ & $0.19$\,fps ($270$\,s / $51$\,f chunk) & $54.61$--$54.99$ ($\sigma{\le}0.037$) & Strict $O(1)$, $7$-tok carry \\
    \rowcolor{rowhi}
    \ours{} Audio ($32$\,kHz, $28$\,ch / $60$\,s) & Ascend 910B3 & $24$ / $1.0$ & $242.4$\,s / $60$\,s reel & $40.67$ (flat) & $O(1)$, $0.000000$ pin drift \\
    \bottomrule
  \end{tabularx}}\par
  \vspace{0.20em}
}]

\section{Limitations and Future Work}
\label{app:limitations}

We outline six open limitations and priorities for future work:

\par\smallskip\noindent\textbf{(1)~Chunk-Wise vs.\ Causal Streaming \& Horizon:} PhaseLock guarantees $O(1)$ HBM ($54.99$\,GB) with seam continuity verified to $180$\,s ($5{,}400$\,f / $106$ ch; Sec.~\ref{sec:ablation_stream}, ShotMem cutting ${>}100$\,s re-entry drift $8.26{\to}2.27$ at a cut-step trade-off $0.84{\to}1.61$), $10/10$ independent-film wins vs.\ Bin7 ($p{=}0.00195$), and $6/6$ controlled Color-GT wins ($5.31$\,s/f vs.\ Continuum $39$\,f $7.06$\,s/f); feature-length identity/appearance invariance and $4$-step causal distillation~\cite{wang2026seedvr2,infvsr2025} remain open.

\par\smallskip\noindent\textbf{(2)~Checkpoint Scope \& S1--S2 Operating Point:} Dev-14 matched $200$-step LOO retrains isolate $\mathcal{L}_{\mathrm{white}}$ ($-38.9\%$ white) and $\mathcal{L}_{\mathrm{clutter}}$ ($-1.17$\,pp FEdge) while showing $\mathcal{L}_{\mathrm{text}}$ trades sharpness for OCR CER ($0.1669$ vs.\ $0.1833$; Tables~\ref{tab:main_visual_guards},~\ref{tab:app_s2_ablation}). On Normal-VSR-64, S1 leads $7/7$ degraded LPIPS while non-weather PSNR ties PromptIR ($29.02$ vs.\ $29.20$\,dB); S1 anchors fidelity-first delivery and unreleased OmniVR weights remain open.

\par\smallskip\noindent\textbf{(3)~Audio Quality--Fidelity Presets \& Multilingual Scale:} Forced Audio-S1 anchors verbatim fidelity ($0.552$ CER, $0.744$ STOI, $+3.58$\,dB; Auto Holdout-57 $0.467$ CER, $+3.67$\,dB), whereas Default prioritizes naturalness ($3.81$ vs.\ $3.42$ Audio-S1, $p{=}0.025$; vs.\ OmniVR $4.10$, $p{=}0.257$, neither superiority nor equivalence) while trailing raw LQ/Audio-S1 in proxy Clean-GT Whisper CER ($0.596$ vs.\ $0.511/0.552$). Non-zh/en/es scaling remains open.

\par\smallskip\noindent\textbf{(4)~Audio Routing Denominator \& Residual Edge Cases:} Across all \textbf{$113$} evaluation tracks ($56$ unseen music clips paired with the same $57$ Holdout-57 speech clips; Table~\ref{tab:app_w5_fair_stress}c--d), \textbf{Dual-Route} prevents most speech-enhancer music damage ($+8.77$ OOS-Mixed; $+7.72$ vs.\ $+7.85$\,dB tied on OOS-FMA, $30/30$ LSD; $+8.21$ vs.\ $+7.81$\,dB pooled $56$ music $p{=}0.028$) and protects $7/57$ Guard-routed speech clips (Table~\ref{tab:app_w4_audio}), leaving $3/56$ music outliers (\textit{259QGi4PNAc}, \textit{MWJZVSUJHVE}, \textit{fma\_000539\_1}) and dense dialogue+music overlap for future separation.

\par\smallskip\noindent\textbf{(5)~Crisp-Monochrome Colorization Conservatism:} Ultra-sharp monochrome footage (\textit{Gus Visser}) anchors \ours{} toward luminance preservation ($C^*{=}0.64$), leaving saturation-balanced SFT or peripheral dark-border cleanup (\textit{Street Angel}) alongside $2$ residual clicks on \textit{Dickson} for refinement.

\par\smallskip\noindent\textbf{(6)~Selective Cross-Modal Lip-Acoustic Coupling:} Decoupled trajectories protect music ($0.998$ Archival-7 / $0.962$ OOS-Mixed Env.), yet SyncNet-v2 on $3$ active close-ups shows an end-to-end gap (Default $2.282$, Audio-S1 $2.434$ vs.\ OmniVR $3.569$); gating lightweight cross-modal attention strictly when speech is confirmed is next.
\end{document}